\pdfoutput=1
\documentclass{article}
\usepackage{iclr2027_conference,times}

\usepackage{amsmath,amsfonts,bm}

\def\eqref#1{equation~\ref{#1}}

\def\floor#1{\lfloor #1 \rfloor}
\def\1{\bm{1}}

\DeclareMathAlphabet{\mathsfit}{\encodingdefault}{\sfdefault}{m}{sl}
\SetMathAlphabet{\mathsfit}{bold}{\encodingdefault}{\sfdefault}{bx}{n}

\usepackage{hyperref}
\usepackage{url}
\usepackage{amsmath,amssymb,graphicx}
\usepackage{algorithm,algpseudocode}
\usepackage{natbib}

\usepackage{booktabs,makecell,multirow}
\usepackage{xcolor,colortbl}
\usepackage{adjustbox}
\usepackage[table]{xcolor}

\usepackage[T1]{fontenc}
\usepackage[utf8]{inputenc}
\usepackage{mathtools}
\usepackage{microtype}

\providecommand{\fewstep}{DARC-FS}

\newcommand{\camreadycolor}{black}
\DeclareRobustCommand{\camready}[1]{\leavevmode{\color{\camreadycolor}#1}}

\usepackage{fontawesome5}
\definecolor{DarcURL}{RGB}{31,119,196}
\ifnum\pdfstrcmp{\camreadycolor}{black}=0
  \colorlet{DarcLink}{DarcURL}
\else
  \colorlet{DarcLink}{\camreadycolor}
\fi
\newcommand{\darcurl}[2]{{\hypersetup{pdfborder={0 0 0}}\href{#1}{\textcolor{DarcLink}{\fontfamily{lmtt}\selectfont #2}}}}

\definecolor{DarcTableModel}{RGB}{242,246,250}
\definecolor{DarcTableOurs}{HTML}{E7F3F5}
\definecolor{DarcTableMuted}{HTML}{667085}

\usepackage[skins]{tcolorbox}   
\usepackage{caption}
\usepackage{titlesec}

\definecolor{DarcTeal}{HTML}{0F766E}
\definecolor{DarcRing}{HTML}{2CC2AE}
\definecolor{DarcInk}{HTML}{121619}
\definecolor{DarcGrey}{HTML}{5B636B}
\definecolor{DarcPanel}{HTML}{F1F7F7}

\colorlet{DarcLink}{DarcTeal}
\hypersetup{colorlinks=true, linkcolor=DarcTeal, citecolor=DarcTeal, urlcolor=DarcTeal}

\colorlet{DarcTableModel}{DarcTeal!5}
\colorlet{DarcTableOurs}{DarcTeal!12}
\colorlet{DarcTableMuted}{DarcGrey}

\newcommand{\darcsans}{\fontfamily{plxSans-TLF}\selectfont}
\newcommand{\darcmono}{\fontfamily{plxMono-TLF}\selectfont}
\renewcommand{\darcurl}[2]{\href{#1}{\textcolor{DarcLink}{\darcmono #2}}}

\newcommand{\darcmark}[1][0.62]{%
  \begin{tikzpicture}[x=#1pt,y=#1pt,baseline={#1*16pt-0.36em}]
    \fill[DarcInk,rounded corners=#1*8pt] (1,1) rectangle (31,31);
    \fill[white] (9,16) circle (3.2);
    \draw[DarcRing,line width=#1*2pt] (16,16) circle (2.6);
    \fill[white] (23,16) circle (3.2);
  \end{tikzpicture}}

\titleformat{\section}{\large\scshape\color{DarcTeal}\raggedright}{\thesection}{0.8em}{}[\nobreak{\color{DarcTeal!35}\nobreak\titlerule[0.4pt]}]
\titleformat{\subsection}{\normalsize\scshape\bfseries\color{DarcTeal}\raggedright}{\thesubsection}{0.8em}{}
\titleformat{\subsubsection}{\normalsize\scshape\raggedright}{\thesubsubsection}{0.8em}{}
\titlespacing*{\section}{0pt}{2.0ex plus .5ex minus .2ex}{1.2ex plus .3ex minus .2ex}
\titlespacing*{\subsection}{0pt}{1.8ex plus .5ex minus .2ex}{0.8ex plus .2ex}
\titlespacing*{\subsubsection}{0pt}{1.5ex plus .5ex minus .2ex}{0.5ex plus .2ex}
\titlespacing*{\paragraph}{0pt}{1.5ex plus .5ex minus .2ex}{1em}

\DeclareCaptionFont{darcteal}{\color{DarcTeal}}
\fancypagestyle{darcbody}{\fancyhf{}%
  \fancyhead[L]{\darcmark[0.42]\hspace{4pt}{\darcsans\bfseries\small DARC}}%
  \fancyhead[R]{{\small\scshape\color{DarcGrey}Preprint}}%
  \fancyfoot[C]{\thepage}%
  \renewcommand{\headrulewidth}{0.4pt}%
  \renewcommand{\headrule}{{\vskip 3pt\color{DarcTeal!45}\hrule height 0.4pt width \headwidth\vskip-0.4pt}}}
\fancypagestyle{darcfirst}{\fancyhf{}\fancyfoot[C]{\thepage}\renewcommand{\headrulewidth}{0pt}\renewcommand{\headrule}{}}

\makeatletter
\newcommand{\DarcFigType}{\def\@captype{figure}\captionsetup{hypcap=false}}
\makeatother
\newcommand{\darcI}[1]{\textcolor{DarcTeal}{#1}}
\newcommand{\DarcMasthead}{\noindent\darcmark[0.62]\hspace{6pt}{\darcsans\bfseries\Large DARC}\hfill
  \raisebox{-7pt}{\includegraphics[height=25pt]{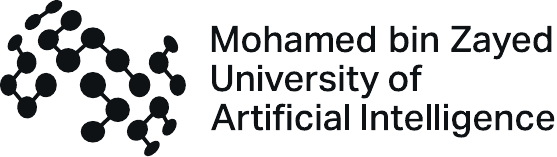}}\par}
\newcommand{\DarcShortRule}{{\centering\color{DarcTeal!45}\rule{0.32\textwidth}{0.5pt}\par}}
\newcommand{\DarcAbstractHead}{{\centering\color{DarcTeal}\rule[0.6ex]{5em}{0.4pt}\enspace{\scshape Abstract}\enspace\rule[0.6ex]{5em}{0.4pt}\par}}
\newtcolorbox{darcabstract}{enhanced, colback=DarcPanel, colframe=DarcTeal!75, boxrule=0.6pt, arc=10pt,
  left=8pt, right=8pt, top=2pt, bottom=4pt, before skip=0pt, after skip=4pt}

\iclrfinalcopy
\hypersetup{
  pdftitle={Accelerating Video World Models at the Edge via Defect-Adaptive Reanchoring},
  pdfauthor={Umair Nawaz, Ufaq Khan, Abdelrahman M Shaker, Muhammad Haris Khan, Salman Khan, Fahad Shahbaz Khan}}

\begin{document}
\pagestyle{darcbody}
\thispagestyle{darcfirst}

\vspace*{-48pt}
\DarcMasthead
\vspace{4pt}
{\color{DarcTeal}\hrule height 2pt}
\vspace{8pt}
{\centering\darcsans\bfseries\fontsize{18}{23}\selectfont\color{DarcInk}
  Accelerating Video World Models at the Edge\\
  via \darcI{D}efect-\darcI{A}daptive \darcI{R}eanchoring\par}
\vspace{3pt}
\DarcShortRule
\vspace{6pt}
{\centering
  {\darcsans
    \textbf{Umair Nawaz}\textsuperscript{1}\quad
    \textbf{Ufaq Khan}\textsuperscript{1}\quad
    \textbf{Abdelrahman M Shaker}\textsuperscript{1}\\[3pt]
    \textbf{Muhammad Haris Khan}\textsuperscript{1}\quad
    \textbf{Salman Khan}\textsuperscript{1}\quad
    \textbf{Fahad Shahbaz Khan}\textsuperscript{1,2}\\[5pt]
    {\small\color{DarcGrey}\textsuperscript{1}Mohamed bin Zayed University of Artificial Intelligence\qquad
     \textsuperscript{2}Link\"oping University}\par}
  \vspace{6pt}
  {\small{\color{DarcTeal}\faGlobeAmericas}\,\, \darcurl{https://umair1221.github.io/DARC-page/}{umair1221.github.io/DARC-page}%
   \hspace{2.2em}{\color{DarcTeal}\faGithub}\,\, \darcurl{https://github.com/umair1221/DARC}{github.com/umair1221/DARC}\par}\par}
\vspace{6pt plus 1fil}
\noindent\begin{minipage}{\linewidth}
  \DarcFigType\captionsetup{font=small}
  \includegraphics[width=\linewidth]{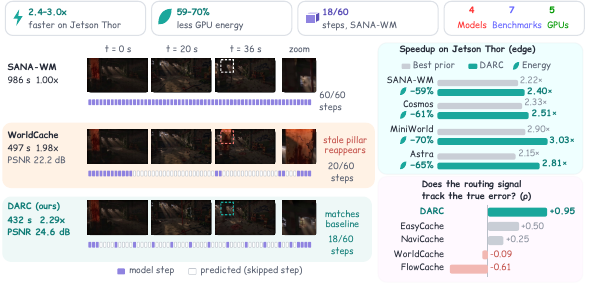}
  \par\vspace{-6pt}
  {\caption{\textbf{DARC decides when a video world model can predict instead of recompute.} \textbf{Left (H200):} The baseline SANA-WM~\citep{zhu2026sana} camera-controlled rollout on H200. The strips mark each denoising step as a full model call (filled) or a prediction (hollow). In this scene, WorldCache~\citep{nawaz2026worldcache} brings back a stale pillar at the revisit (red box), while DARC stays close to the baseline (PSNR 24.6 vs.\ 22.2\,dB) with fewer calls and lower latency (432 vs.\ 497\,s). \textbf{Top right (Jetson AGX Thor):} DARC gives consistent gains across world-model families, $2.4$-$3.0\times$ on SANA-WM, Cosmos~\citep{ali2025world}, MiniWorld~\citep{zhao2026miniworld} and Astra~\citep{zhu2026astra}, which is $5$-$31\%$ faster than the strongest prior cache while cutting energy by 59-70\%. \textbf{Bottom right (Cosmos):} DARC's routing signal tracks the error of its own reuse decisions (Spearman $\rho{=}0.95$), whereas the signals of EasyCache~\citep{zhou2025less}, WorldCache~\citep{nawaz2026worldcache}, FlowCache~\citep{ma2026flow} and NaviCache~\citep{lv2026navicache} track theirs far less ($\rho \le 0.50$; against a common error, $0.61$ versus at most $0.36$).}\label{fig:teaser}}
\end{minipage}
\vspace{3pt plus 1fil}
\begin{darcabstract}
  \DarcAbstractHead
  \vspace{3pt}
  {\small Video world models require many expensive neural evaluations along their sampling trajectories. Caching skips some of them, but each approximate output alters the subsequent trajectory, and its error is unobservable precisely when the evaluation is skipped. We introduce the \textbf{Defect-Adaptive Reanchoring Controller (DARC)}, a training-free method that uses every fresh evaluation twice: as an anchor for predicting complete model outputs, and as feedback on the forecast it replaces. DARC predicts outputs from recent anchors using latent-state and timestep geometry, calibrates this predictor from pre-call forecast errors, and reanchors once accumulated exposure indicates that further prediction is unreliable. It adds no neural evaluation on skipped steps and leaves the native schedule and solver unchanged. Its routing signal tracks the reuse error more closely than those of prior caches (Spearman $\rho{=}0.95$ against each method's own error, versus at most $0.50$, and $0.61$ against a common error, versus at most $0.36$). Across four world-model families and seven benchmarks, DARC is faster and more energy-efficient than prior caches on every family, reaching 2.4-3.0$\times$ end-to-end speedup with 59-70\% lower energy on the edge-class Jetson AGX Thor and up to 3.8$\times$ across five GPU platforms, with near-reference quality. When all caches are tuned to the same speed, DARC stays closest to the unaccelerated model on all seven benchmarks.\par}
\end{darcabstract}

\section{Introduction}
\label{sec:introduction}
Video world models generate visual futures conditioned on observations, text, camera motion, or actions \citep{zhu2026sana,ali2025world}. Their usefulness depends on whether these generated videos remain consistent with the input conditions, e.g., a camera trajectory should produce the requested viewpoint changes, and revisiting a location should reveal a consistent scene. However, generating these future videos is computationally expensive. Diffusion and flow models repeatedly evaluate a neural network to update a spatiotemporal latent \citep{ho2020denoising,lipman2023flow}, while autoregressive based models repeat the sampling process across successive video chunks~\citep{lv2026light}. A practical approach to accelerate such models must reduce this cost while preserving visual quality and fidelity to conditioning.

\begin{figure}[t]
    \centering
    \includegraphics[width=\linewidth]{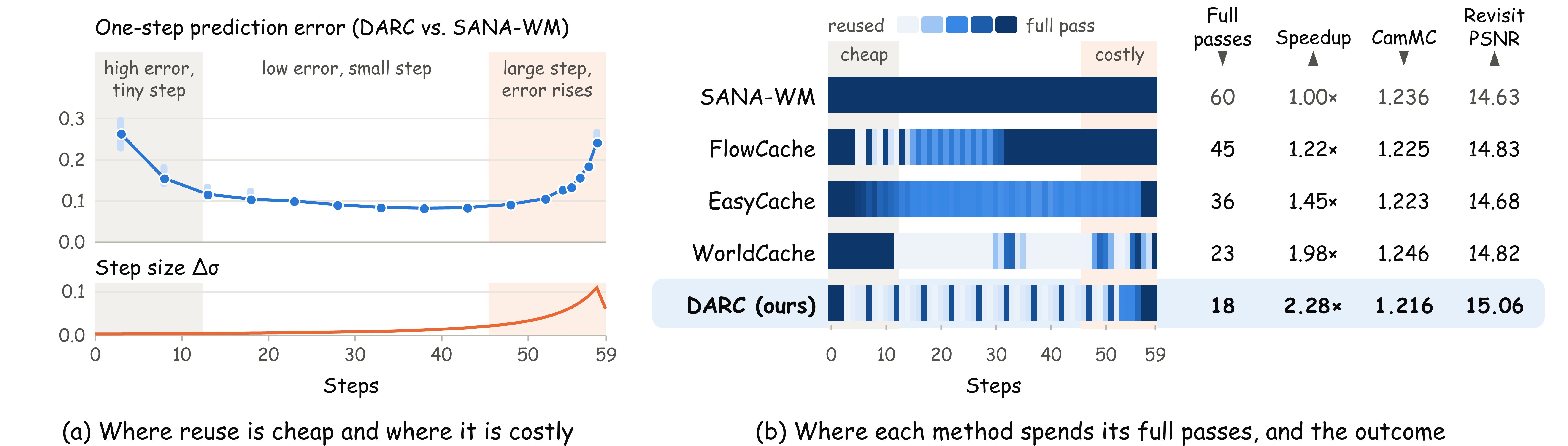}
    \caption{\textbf{When reuse happens matters as much as how often.}
    \textbf{(a)} shows DARC's one-step prediction error against Exact and the step size $\Delta\sigma$. The reuse is affordable early, where steps are tiny, and costly at the end, where both grow. \textbf{(b)} shows steps with a full transformer pass (dark). DARC places refreshes where reuse is costly, using the fewest full passes while achieving the highest speedup and the best CamMC and revisit PSNR.}

    \label{fig:reuse_placement_motivation}
\end{figure}

One approach to reducing this repeated computation is caching, which stores information from earlier sampling steps for reuse in later computations \citep{ma2026flow,zhou2025less,yu2025abcache}. In complete-output caching, previous model outputs are reused or extrapolated to replace selected neural evaluations, while the solver continues to perform every scheduled update. The resulting approximation can change the next latent state and therefore the inputs to subsequent model evaluations. A later fresh evaluation uses the state actually reached, so it does not generally restore the trajectory that would have been obtained by evaluating the model at every step. This dependence on earlier reuse decisions is visible in Figure~\ref{fig:reuse_placement_motivation}, where
we can observe that moving reuse between different portions of sampling produces
substantially different agreement with the fully evaluated reference, despite similar evaluation counts.
Effective caching therefore depends on both predicting skipped outputs accurately and deciding when a fresh evaluation is needed.

Therefore, both these decisions must be made without observing the current model output, since obtaining it would require the evaluation that reuse seeks to avoid. Recent methods guide reuse through online calibration, forecast disagreement, and accumulated risk estimates \citep{lv2026navicache,li2026disagree,chen2026worlddyncache}. For complete-output prediction, a fresh evaluation provides feedback relevant to both decisions. The observed output serves as a new prediction anchor and can be compared with the forecast constructed before the call. This comparison reveals how the preceding predictor performed at the reached state and provides information for subsequent predictions and refresh decisions. As sampling proceeds, however, the measured discrepancy describes an earlier state rather than the current one. We therefore investigate how this delayed feedback can be combined with inexpensive information about the current state to adapt the predictor and determine when another fresh evaluation is required.

For this purpose, we introduce the \textbf{Defect-Adaptive Reanchoring Controller (DARC)}, a training-free controller that combines current state information with feedback from fresh evaluations to adapt complete-output prediction and refresh decisions. DARC retains the two most recent fresh outputs and compact signatures of their input states, obtained by deterministic coordinate sampling. It uses the current state's displacement relative to these anchors, together with timestep progress, to extrapolate the change between the stored outputs. Furthermore, combining this secant forecast with the latest fresh output moderates the extrapolation. After initialization, DARC uses each fresh output to measure the error of the forecast saved before the call and fit a newly fused coefficient. In parallel, the calibration and error measurement are performed in the representation provided to the solver. The fitted coefficient and measured error then inform prediction and refresh decisions in the next anchor segment.

Now, to determine when this calibrated predictor should be refreshed, DARC combines the measured forecast error with current state geometry. It tracks the disagreement between state and timestep progress, together with deviation from the chord joining the anchor state signatures. These quantities determine an exposure score that accumulates within the current segment, weighted by native timestep gaps \camready{and by the signal left in the state}. DARC requests a fresh evaluation when this score reaches its budget or when the span limit is reached, and lifecycle safeguards require a refresh. The score serves as an empirical criterion for reanchoring and does not provide a certified trajectory-error bound. This control loop adapts the predictor and the timing of fresh evaluations without additional neural probes on transported steps, while at the same time preserving the pretrained checkpoint, native timestep grid, and solver update.

We evaluate DARC across four world-model families, SANA-WM~\citep{zhu2026sana}, Cosmos-Predict2.5~\citep{ali2025world}, MiniWorld~\citep{zhao2026miniworld}, and Astra~\citep{zhu2026astra}, covering camera-controlled, robot-action-conditioned, and text-conditioned generation settings. We further assess its practical efficiency across five GPU platforms, ranging from datacenter accelerators (H200) to edge devices (AGX Thor), by reporting latency as well as energy consumption under matched workloads and execution settings. Our key contributions are as follows:
\begin{itemize}
    \item \textbf{State-conditioned complete-output prediction.}
    We develop a predictor that combines state and schedule geometry with a hold-secant blend calibrated online in the solver-facing representation, while preserving all native solver updates.

    \item \textbf{Adaptive reanchoring through forecast feedback.}
    We combine measured pre-call forecast errors with current state geometry in a segment-local exposure criterion. The fresh evaluations thereby provide feedback for both predictor calibration and subsequent refresh decisions.

    \item \textbf{Evaluation across different models, tasks, and hardware.}
    We assess generation quality and task fidelity across four world-model families on seven benchmarks, compare all caches at matched speed, and measure inference efficiency across five GPU platforms, reporting realized latency, throughput, and energy alongside model evaluation counts.
\end{itemize}

\section{Related Work}
\label{sec:related_work}

\noindent \textbf{Caching for video and world models.}
Caching is harder in video world models because the predictability of intermediate representations varies with scene motion, spatial content, token type, and autoregressive context.
Content-aware WorldCache~\citep{nawaz2026worldcache} adapts reuse to scene dynamics through motion-dependent thresholds and saliency-weighted drift and improves reused features through blending and warping.
FlowCache~\citep{ma2026flow} considers variation across autoregressive video chunks by assigning each chunk an independent caching policy and combining this policy with KV-cache compression. These methods show that reuse policies must account for the structure and evolving content of world-model generation. They also leave a central question of how the reliability of a cached prediction should be assessed as the sampling trajectory progresses.

\noindent\textbf{Adaptive prediction and refresh.} As the error of a prediction cannot be observed at the step where it replaces an evaluation, controllers that combine prediction with refresh must decide from other signals when to recompute. RACER~\citep{li2026disagree} uses disagreement between forecasts to damp uncertain predictions and to reallocate refreshes under a fixed evaluation budget.
NaviCache~\citep{lv2026navicache} updates a recursive estimate of the ratio between input and output-feature changes at each fresh computation, and triggers refresh once the accumulated \textit{predicted} output variation grows large. DARC instead measures how wrong its forecast \textit{actually was}: at each fresh computation, it compares the saved pre-call forecast with the fresh output at the same state and uses this discrepancy to calibrate both its predictor and its subsequent refresh decisions. The distinction matters because expected change and realized error can diverge. A large but predictable change incurs little defect, whereas a small mispredicted one can incur a large defect. WorldDynCache~\citep{chen2026worlddyncache} also learns from defects at exact transitions, but uses them to calibrate risk for latent-state prediction, whereas DARC predicts only the model output and keeps every native solver update.

\begin{figure}[t]
    \centering
    \includegraphics[width=\textwidth]{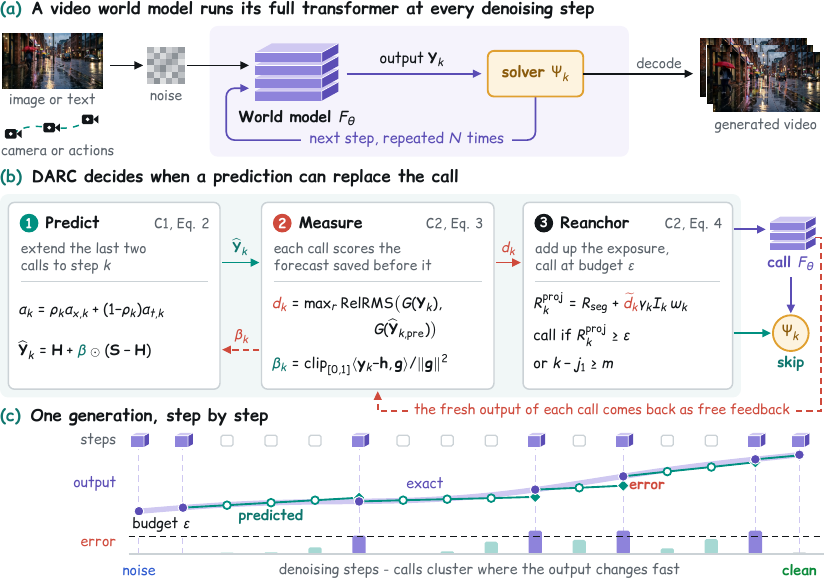}
    \caption{\textbf{Overview of DARC.} \textbf{(a)}~A video world model runs its diffusion transformer $F_\theta$ at each of ${\sim}60$ denoising steps, which dominates inference cost. \textbf{(b)}~DARC is a training-free plug-in, which either calls $F_\theta$ or predicts its output at each step, leaving the solver $\Psi$ unchanged. \textit{Predict} (C1) forecasts the full output from the last two calls, placed by the current state. \textit{Measure} and \textit{Reanchor} (C2) use each call as free feedback: the fresh output scores the preceding forecast, and the accumulated defect triggers the next call at budget $\varepsilon$ (or after $m$ predictions). \textbf{(c)} shows generation trajectory where filled steps call the model and empty steps predict (teal).}
    \label{fig:darc_main}
\end{figure}

\section{Method}
\label{sec:method}

Diffusion and flow-based world models generate a sample by repeatedly running a neural model along a prescribed numerical trajectory. At each node, the model processes the current spatiotemporal latent and conditioning, and its output drives the next solver update. Autoregressive world models on the other side repeat this trajectory across successive video chunks, making these neural evaluations the principal target for acceleration. Figure~\ref{fig:darc_main} shows our main method, named after Defect-Adaptive Reanchoring Controller (DARC), which operates at the boundary between the world model and its solver. It preserves the checkpoint, conditioning, timestep sequence, solver nodes, and native update, while selecting whether each node receives a fresh or predicted complete model output. DARC closes a prediction $\rightarrow$ measurement $\rightarrow$ reanchoring loop: two fresh evaluations define a local predictor, a later fresh evaluation measures the forecast saved before that call, and this causal feedback governs the next refresh.

\subsection{World-model generation and causal routing}
\label{sec:method_preliminaries}

\noindent\textit{\textbf{Core Question:} How should fresh evaluations be
allocated when the same-state transport defect is revealed only by performing
the call under consideration?}

Consider one descending pass with $N$ native solver nodes. Let $\mathbf{s}_k$ denote the complete numerical state at node $k$, including the current latent and any solver history, and let $\mathbf{x}_k=\pi_x(\mathbf{s}_k)$ be the corresponding model input. The world model $F_\theta$ produces a complete boundary output $\mathbf{Y}_k$ from $\mathbf{x}_k$, timestep $t_k$, and conditioning $\boldsymbol{\xi}$ (Camera or action based conditioning). A deterministic adapter $G$ converts this tensor to the solver-facing quantity, and the native update $\Psi_k$ advances the state. Supposing superscript $d$ denotes the trajectory reached by DARC, the controller chooses $a_k\in\{0,1\}$ before any possible model call and executes
\begin{align}
    \mathbf{x}^{d}_k
      &=\pi_x(\mathbf{s}^{d}_k),
    \nonumber\\
    \widetilde{\mathbf{Y}}_k
      &=\begin{cases}
        F_\theta(\mathbf{x}^{d}_k,t_k;\boldsymbol{\xi}),&a_k=1,\\
        \widehat{\mathbf{Y}}_k,&a_k=0,
      \end{cases}
    \nonumber\\
    \mathbf{s}^{d}_{k+1}
      &=\Psi_k\!\left(\mathbf{s}^{d}_k,
        G(\widetilde{\mathbf{Y}}_k)\right).
    \label{eq:main_routed_generation}
\end{align}
Thus, $a_k=1$ requests a fresh evaluation and $a_k=0$ supplies a transported prediction. Here, both choices execute the same solver update. The resulting count $N_{\mathrm{fresh}}=\sum_{k=0}^{N-1}a_k$ is thus input and trajectory-dependent. We use \textsc{Exact} for the matched discrete reference that evaluates $F_\theta$ at every native node, rather than an exact continuous-time solution.

Now, the ideal routing signal would compare $G(\widehat{\mathbf{Y}}_k)$ with the fresh output evaluated at the same reached state. That comparison is unavailable before routing because it requires the model call under consideration. Moreover, a transported output changes the next state and hence all subsequent model inputs. Hence, a later fresh call cannot restore the fully evaluated trajectory. DARC therefore uses delayed measurements from fresh calls together with current state geometry. The routing-signal analysis in Appendix~\ref{app:routing} supports this design.

\subsection{State-conditioned complete-output transport}
\label{sec:method_transport}

\noindent\textit{\textbf{Core Question:} How can DARC predict the complete
output from recent fresh evaluations and current state geometry without an
additional model call?}

The model output depends on both the timestep and the current latent state. Now, as earlier transported outputs can alter the state reached by the solver, the timestep progress alone may not capture how the output has evolved. DARC therefore combines timestep progress with current state geometry to predict the output from previous fresh evaluations.

For this purpose, DARC retains the two most recent fresh anchors $j_0<j_1$, with $\mathcal{A}_j=(j,t_j,\mathbf{z}_j,\mathbf{Y}_j)$ and $\mathbf{z}_j=P_x(\mathbf{x}^{d}_j)$. Each anchor stores its solver index, timestep, compact deterministic latent state signature, and complete model output, respectively. For a candidate node $k>j_1$, DARC estimates the progress beyond the latest anchor in two ways. The schedule coordinate $\alpha_{t,k}$ measures timestep progress relative to the anchor interval, while the state coordinate $\alpha_{x,k}^{(i)}$ measures the current signature displacement along the chord joining the two anchor signatures. A regularized axis-alignment score $\rho_k^{(i)}$ weights these estimates, where a strong alignment favors the state coordinate, while a weak alignment shifts weight toward the schedule coordinate.

The combined coordinate thus determines a secant prediction that extends the output change between the two anchors. To moderate this extrapolation, DARC integrates the secant prediction with a zero-order hold of the latest fresh output:
\begin{align}
    \alpha_k^{(i)}
      &=\rho_k^{(i)}\alpha_{x,k}^{(i)}
        +(1-\rho_k^{(i)})\alpha_{t,k},
    \nonumber\\
    \mathbf{H}_{k\mid j_1}
      &=\mathbf{Y}_{j_1},
    \qquad
    \mathbf{S}_{k\mid j_0,j_1}^{(i)}
      =\mathbf{Y}_{j_1}^{(i)}+
        \alpha_k^{(i)}
        \bigl(\mathbf{Y}_{j_1}^{(i)}-\mathbf{Y}_{j_0}^{(i)}\bigr),
    \nonumber\\
    \widehat{\mathbf{Y}}_k
      &=\mathbf{H}_{k\mid j_1}
       +\mathcal{E}_G(\boldsymbol{\beta}_{j_1})\odot
        \bigl(\mathbf{S}_{k\mid j_0,j_1}
        -\mathbf{H}_{k\mid j_1}\bigr).
    \label{eq:main_output_transport}
\end{align}
Here $i$ indexes state-batch elements and $\boldsymbol{\beta}_{j_1}\in[0,1]^{B_G}$ contains the carried fused coefficients for the $B_G$ solver-view samples. Thus, setting $\beta=0$ recovers the hold $(\mathbf{H}_{k\mid j_1})$, while $\beta=1$ recovers the secant prediction $(\mathbf{S}_{k\mid j_0,j_1})$, with intermediate values dampening the extrapolation. The operator $\mathcal{E}_G$ expands these coefficients to the adapter-output representation and $\odot$ denotes elementwise multiplication. The fresh evaluations calibrate the coefficients for subsequent predictions, as described in the next subsection.

Furthermore, the same state geometry provides a normalized chord-mismatch signal $r_{\mathrm{ch},k}^{(i)}$, which informs the refresh decision when the current displacement departs from the anchor-based prediction. Appendix~\ref{app:darc_additional} gives the exact geometric definitions, clipping rules, numerical floors, adapter compatibility condition, and secant-only variant.

\subsection{Fresh-anchor calibration and defect feedback}
\label{sec:method_feedback}

\noindent\textit{\textbf{Question:} How can a fresh evaluation assess the current predictor and calibrate the next anchor segment?}

When a node $k$ is selected for a fresh evaluation, DARC first saves the counterfactual prediction $\widehat{\mathbf{Y}}_{k,\mathrm{pre}}$ formed from the old anchors. After observing $\mathbf{Y}_k=F_\theta(\mathbf{x}^{d}_k,t_k;\boldsymbol{\xi})$, it uses that same output to calibrate the hold-secant mixture and measure the saved forecast. Let $\boldsymbol{\varphi}(\mathbf{Y})=P_y(G(\mathbf{Y}))$ be a compact, deterministic solver-view signature. For the solver-view sample $r$, we define $\mathbf{y}_k^{(r)}=\boldsymbol{\varphi}(\mathbf{Y}_k)^{(r)}$, $\mathbf{h}_k^{(r)}=\boldsymbol{\varphi}(\mathbf{H}_{k\mid j_1})^{(r)}$, and $\mathbf{g}_k^{(r)}= \boldsymbol{\varphi}(\mathbf{S}_{k\mid j_0,j_1})^{(r)}- \mathbf{h}_k^{(r)}$. Thus, DARC computes the following:
\begin{align}
    \beta_k^{(r)}
      &=\operatorname{clip}_{[0,1]}
        \frac{\langle\mathbf{y}_k^{(r)}-\mathbf{h}_k^{(r)},
          \mathbf{g}_k^{(r)}\rangle}
        {\max(\|\mathbf{g}_k^{(r)}\|_2^2,\eta_y)},
    \nonumber\\
    d_k
      &=\max_r\operatorname{RelRMS}\!\left(
        G(\mathbf{Y}_k)^{(r)},
        G(\widehat{\mathbf{Y}}_{k,\mathrm{pre}})^{(r)}\right).
    \label{eq:main_fresh_feedback}
\end{align}
Here, the first expression $(\beta_k^{(r)})$ is a stabilized, clipped scalar fit in the sampled solver view. The second measures the full solver-facing forecast defect, with $\operatorname{RelRMS}$ defined in the Appendix~\ref{app:darc_additional}. Both are computed before the anchors advance. The $\beta_k$ uses candidates from the old anchors, while $d_k$ scores the saved pre-call forecast at the state reached by DARC. It is not a discrepancy from an independently executed \textsc{Exact} trajectory. DARC then advances $(j_0,j_1)\leftarrow(j_1,k)$ and carries $\beta_k$ and $d_k$ into the next segment. The fresh output remains the output supplied at node $k$ and thus the calibration acts only prospectively.

\subsection{Defect-exposure control and adaptive reanchoring}
\label{sec:method_reanchoring}

\noindent\textit{\textbf{Core Question:} How can DARC combine the last
measured forecast defect with current trajectory geometry to decide when to
reanchor?}

The measured defect $d_{j_1}$ is grounded in a fresh output but becomes lagged as the transport continues. DARC complements it with the current state-time gap $q_k=\max_i|\alpha_{x,k}^{(i)}-\alpha_{t,k}|$, its capped value $\bar q_k=\min(q_k,q_{\max})$, the batch-reduced chord mismatch $r_{\mathrm{ch},k}=\max_i r_{\mathrm{ch},k}^{(i)}$, and the carried secant magnitude $\beta_{j_1}^{\max}=\max_r|\beta_{j_1}^{(r)}|$. Now, subject to the safeguards described below, the controller determines the transport action using the following scores, where \(R_{\mathrm{seg}}\) denotes the exposure committed since the most recent fresh call:
\begin{align}
    \widetilde d_k
      &=\max\!\left(d_{j_1},
        w_{\beta q}\beta_{j_1}^{\max}q_k\right),
    &I_k&=1+w_{\mathrm{ch}}r_{\mathrm{ch},k}+w_q\bar q_k,
    \nonumber\\
    \gamma_k&=\frac{|t_k-t_{k-1}|}{T_{\mathrm{norm}}},
    &\camready{\omega_k}&\camready{{}=\frac{1}{\max(1-\sigma_k,\,\eta_\sigma)},}
    \nonumber\\
    R_k^{\mathrm{proj}}
      &=R_{\mathrm{seg}}+\widetilde d_k\gamma_k I_k\camready{\,\omega_k},
    \nonumber\\
    a_k=0
      &\quad\Longleftrightarrow\quad
      R_k^{\mathrm{proj}}<\varepsilon
      \quad\text{and}\quad k-j_1<m.
    \label{eq:main_reanchoring}
\end{align}
Here $\varepsilon$ is the empirical segment budget, $m$ is the maximum anchor span, $q_{\max}$ caps the coordinate gap, $w_{\beta q},w_{\mathrm{ch}},w_q\geq0$ are fixed controller weights, and $T_{\mathrm{norm}}>0$ normalizes native timestep gaps. The observed defect supplies the baseline; the uncapped $\beta_{j_1}^{\max}q_k$ term raises the proxy when state and schedule progress disagree under an active secant contribution; and $I_k$ inflates exposure under current trajectory mismatch. The factor $\gamma_k$ weights this exposure by the native timestep gap. \camready{The signal weight $\omega_k$ measures the defect against the signal that is left in the state at the noise level $\sigma_k$ of node $k$. A flow-matching state carries the clean signal with weight $1-\sigma_k$, so a state error of size $\delta$ is an error of size $\delta/(1-\sigma_k)$ in the signal, and the same defect costs more while the state is still mostly noise. We use $\sigma_k=t_k/1000$ for timesteps on a $0$-$1000$ scale (Appendix~\ref{app:per-model} gives the MiniWorld case), and the floor $\eta_\sigma$ keeps $\omega_k$ finite at $\sigma_k=1$.} Transport commits $R_{\mathrm{seg}}\leftarrow R_k^{\mathrm{proj}}$; otherwise, DARC evaluates the model, measures the saved forecast, updates the anchors and calibration, and resets $R_{\mathrm{seg}}\leftarrow0$.

\section{Experiments and Results}
\label{sec:experiments}

\noindent \textbf{Models and Benchmarks.}
Our evaluation protocol spans four world-model families, five checkpoint configurations, and seven evaluation settings covering text, image, camera, and action-conditioned generation. We evaluate SANA-WM \citep{zhu2026sana} on SANA-Bench and VBench-I2V~\citep{huang2025vbench}, and Cosmos-Predict2.5-2B~\citep{ali2025world} on PAI-Bench-G~\citep{zhou2026pai} and VBench-T2V~\citep{huang2024vbench}. Furthermore, MiniWorld \citep{zhao2026miniworld} provides separate checkpoints for its two conditioning regimes. We evaluate MiniWorld-1B-DROID on DROID and MiniWorld-1B-RealEstate10K on RealEstate10K. We further evaluate Astra \citep{zhu2026astra} on a fixed held-out subset of the Sekai dataset \citep{li2026sekai}, using the Astra-Bench metric suite. Dataset splits, input construction, and generation settings are provided in the Appendix~\ref{app:protocol}.

\begingroup

\colorlet{DarcTableOurs}{DarcTeal!12}
\colorlet{DarcTableModel}{DarcTeal!5}
\colorlet{DarcTableMuted}{DarcGrey}

\newcommand{\DarcDelta}[2]{%
  \shortstack{#1\\[-1.5pt]{\tiny\color{DarcTableMuted}(#2)}}}
\newcommand{\DarcRevisit}[2]{%
  \shortstack{#1\\[-1.5pt]{\tiny\color{DarcTableMuted}(#2)}}}
\newcommand{\DarcLatency}[2]{%
  \shortstack{#1\\[-1.5pt]{\tiny\color{DarcTableMuted}(#2)}}}
\newcommand{\DarcEnergy}[2]{%
  \shortstack{#1\\[-1.5pt]{\tiny\color{DarcTableMuted}(#2)}}}
\newcommand{\DarcTBD}{\textcolor{DarcTableMuted}{\textit{TBD}}}
\newcommand{\DarcRunning}{\textcolor{DarcTableMuted}{\textit{running}}}
\newcommand{\DarcPending}{\textcolor{DarcTableMuted}{\textit{pending}}}

\begin{table*}[t]
  \centering
  \caption{\textbf{Quality and efficiency on H200 across four world models and seven benchmarks.} The first row of each model block is its unaccelerated baseline, and every method is compared only with the \textsc{baseline} row of the same benchmark. Small second-line values give the change, speedup, or energy saving relative to that row. Latency and energy are measured separately for each benchmark and are not compared across benchmarks. DARC is the shaded last row of each block; the grey values under an entry belong to the method of that row.
  Among accelerated methods, the best result in each column is in \textbf{bold} and the second best is \underline{underlined}.}
  \label{tab:h200-main-results}
  \setlength{\tabcolsep}{0.7pt}
  \renewcommand{\arraystretch}{0.5}
  \resizebox{\textwidth}{!}{%
  \begin{tabular}{@{}l*{8}{c}@{}}
    \toprule
          \rowcolor{DarcTableModel}
    \multirow{2}{*}{\textbf{Model / method}}
      & \multicolumn{4}{c}{\textbf{VBench-I2V}}
      & \multicolumn{4}{c}{\textbf{SANA-Bench}} \\
    \cmidrule(lr){2-5}\cmidrule(lr){6-9}
      & \makecell{I2V\\$\uparrow$}
      & \makecell{Total\\$\uparrow$}
      & \makecell{s/video / speedup \\$\downarrow/\uparrow$}
      & \makecell{Wh/video / saving \\$\downarrow/\uparrow$}
      & \makecell{CamMC$_{\rm rel}$\\$\downarrow$}
      & \makecell{Revisit P/S/L\\$\uparrow/\uparrow/\downarrow$}
      & \makecell{s/video / speedup \\$\downarrow/\uparrow$}
      & \makecell{Wh/video / saving \\$\downarrow/\uparrow$} \\
    \midrule
        \textbf{SANA-WM}
      & 97.7
      & 87.6
      & \DarcLatency{39.9}{1.0$\times$}
      & \DarcEnergy{6.2}{0.0\%}
      & 123.6
      & 14.6 / 31.1 / 44.1
      & \DarcLatency{986.2}{1.0$\times$}
      & \DarcEnergy{138.8}{0.0\%} \\
    + EasyCache
      & \DarcDelta{97.7}{$0.0$}
      & \DarcDelta{\underline{87.7}}{$0.0$}
      & \DarcLatency{22.5}{1.8$\times$}
      & \DarcEnergy{3.7}{40.2\%}
      & \DarcDelta{122.3}{$-1.3$}
      & \DarcRevisit{14.7 / 31.2 / 44.0}{$+0.05$/$+0.08$/$-0.12$}
      & \DarcLatency{679.8}{1.5$\times$}
      & \DarcEnergy{92.3}{33.5\%} \\
    + WorldCache
      & \DarcDelta{\textbf{98.4}}{$+0.7$}
      & \DarcDelta{\textbf{88.0}}{$+0.4$}
      & \DarcLatency{\underline{20.2}}{2.0$\times$}
      & \DarcEnergy{\underline{3.1}}{50.0\%}
      & \DarcDelta{124.6}{$+1.0$}
      & \DarcRevisit{14.8 / 31.2 / \underline{43.8}}{$+0.19$/$+0.07$/$-0.33$}
      & \DarcLatency{\underline{497.1}}{2.0$\times$}
      & \DarcEnergy{\underline{59.9}}{56.9\%} \\
    + FlowCache
      & \DarcDelta{\underline{97.7}}{$0.0$}
      & \DarcDelta{\underline{87.7}}{$0.0$}
      & \DarcLatency{30.2}{1.3$\times$}
      & \DarcEnergy{5.0}{19.3\%}
      & \DarcDelta{122.6}{$-1.1$}
      & \DarcRevisit{14.8 / 31.4 / 43.9}{$+0.20$/$+0.23$/$-0.21$}
      & \DarcLatency{810.2}{1.2$\times$}
      & \DarcEnergy{113.8}{18.0\%} \\
    + NaviCache
      & \DarcDelta{97.7}{$0.0$}
      & \DarcDelta{\underline{87.7}}{$0.0$}
      & \DarcLatency{29.9}{1.3$\times$}
      & \DarcEnergy{4.8}{23.1\%}
      & \DarcDelta{\underline{122.2}}{$-1.4$}
      & \DarcRevisit{\underline{14.9} / \underline{31.5} / 44.8}{$+0.27$/$+0.39$/$+0.69$}
      & \DarcLatency{815.0}{1.2$\times$}
      & \DarcEnergy{112.7}{18.9\%} \\
    \rowcolor{DarcTableOurs}
    \textbf{+ DARC (Ours)}
      & \DarcDelta{97.6}{$-0.1$}
      & \DarcDelta{87.4}{$-0.2$}
      & \DarcLatency{\textbf{11.9}}{3.3$\times$}
      & \DarcEnergy{\textbf{2.2}}{65.0\%}
      & \DarcDelta{\textbf{121.6}}{$-2.0$}
      & \DarcRevisit{\textbf{15.1} / \textbf{31.9} / \textbf{43.6}}{$+0.44$/$+0.80$/$-0.53$}
      & \DarcLatency{\textbf{431.7}}{2.3$\times$}
      & \DarcEnergy{\textbf{54.4}}{60.8\%} \\

      \midrule

      \addlinespace[3pt]
    \rowcolor{DarcTableModel}
    \multirow{2}{*}{\textbf{Model / method}}
      & \multicolumn{4}{c}{\textbf{VBench (T2V)}}
      & \multicolumn{4}{c}{\textbf{PAI-Bench-G (I2W)}} \\
    \cmidrule(lr){2-5}\cmidrule(lr){6-9}
      & \makecell{Quality\\$\uparrow$}
      & \makecell{Total\\$\uparrow$}
      & \makecell{s/video / speedup \\$\downarrow/\uparrow$}
      & \makecell{Wh/video / saving \\$\downarrow/\uparrow$}
      & \makecell{Quality score\\$\uparrow$}
      & \makecell{Domain score\\$\uparrow$}
      & \makecell{s/video / speedup \\$\downarrow/\uparrow$}
      & \makecell{Wh/video / saving \\$\downarrow/\uparrow$} \\
    \midrule

    \textbf{Cosmos-Predict2.5-2B}
      & 85.4
      & 84.1
      & \DarcLatency{289.6}{1.0$\times$}
      & \DarcEnergy{46.1}{0.0\%}
      & 76.1
      & 84.5
      & \DarcLatency{55.0}{1.0$\times$}
      & \DarcEnergy{8.7}{0.0\%} \\
    + EasyCache
      & \DarcDelta{\textbf{85.4}}{$0.0$}
      & \DarcDelta{\textbf{84.1}}{$-0.1$}
      & \DarcLatency{237.7}{1.2$\times$}
      & \DarcEnergy{37.9}{17.8\%}
      & \DarcDelta{75.5}{$-0.6$}
      & \DarcDelta{84.0}{$-0.5$}
      & \DarcLatency{40.3}{1.4$\times$}
      & \DarcEnergy{8.8}{-0.4\%} \\
    + WorldCache
      & \DarcDelta{85.0}{$-0.4$}
      & \DarcDelta{83.4}{$-0.7$}
      & \DarcLatency{\underline{129.5}}{2.2$\times$}
      & \DarcEnergy{\underline{23.1}}{49.8\%}
      & \DarcDelta{75.6}{$-0.5$}
      & \DarcDelta{84.0}{$-0.6$}
      & \DarcLatency{\underline{24.5}}{2.2$\times$}
      & \DarcEnergy{\underline{6.5}}{25.6\%} \\
    + FlowCache
      & \DarcDelta{84.8}{$-0.6$}
      & \DarcDelta{83.8}{$-0.3$}
      & \DarcLatency{252.3}{1.1$\times$}
      & \DarcEnergy{40.3}{12.7\%}
      & \DarcDelta{\underline{76.0}}{$-0.1$}
      & \DarcDelta{\textbf{84.7}}{$+0.2$}
      & \DarcLatency{53.6}{1.0$\times$}
      & \DarcEnergy{8.3}{4.7\%} \\
    + NaviCache
      & \DarcDelta{\underline{85.4}}{$-0.1$}
      & \DarcDelta{\underline{84.1}}{$-0.1$}
      & \DarcLatency{289.2}{1.0$\times$}
      & \DarcEnergy{46.6}{-0.9\%}
      & \DarcDelta{\textbf{76.0}}{$-0.1$}
      & \DarcDelta{\underline{84.4}}{$-0.1$}
      & \DarcLatency{54.6}{1.0$\times$}
      & \DarcEnergy{8.6}{1.2\%} \\
    \rowcolor{DarcTableOurs}
    \textbf{+ DARC (Ours)}
      & \DarcDelta{85.1}{$-0.3$}
      & \DarcDelta{83.9}{$-0.2$}
      & \DarcLatency{\textbf{104.3}}{2.8$\times$}
      & \DarcEnergy{\textbf{16.5}}{64.3\%}
      & \DarcDelta{76.0}{$-0.1$}
      & \DarcDelta{83.9}{$-0.6$}
      & \DarcLatency{\textbf{23.1}}{2.4$\times$}
      & \DarcEnergy{\textbf{5.9}}{32.0\%} \\
    \midrule

    \addlinespace[3pt]
    \rowcolor{DarcTableModel}
    \multirow{2}{*}{\textbf{Model / method}}
      & \multicolumn{4}{c}{\textbf{DROID-100}}
      & \multicolumn{4}{c}{\textbf{RealEstate10K}} \\
    \cmidrule(lr){2-5}\cmidrule(lr){6-9}
      & \makecell{FVD\\$\downarrow$}
      & \makecell{PSNR/SSIM/LPIPS\\$\uparrow/\uparrow/\downarrow$}
      & \makecell{s/video / speedup \\$\downarrow/\uparrow$}
      & \makecell{Wh/video / saving \\$\downarrow/\uparrow$}
      & \makecell{FVD\\$\downarrow$}
      & \makecell{PSNR/SSIM/LPIPS\\$\uparrow/\uparrow/\downarrow$}
      & \makecell{s/video / speedup \\$\downarrow/\uparrow$}
      & \makecell{Wh/video / saving \\$\downarrow/\uparrow$} \\
    \midrule
    \textbf{MiniWorld-1B}
      & 52.4
      & 23.7 / 83.9 / 6.6
      & \DarcLatency{71.0}{1.0$\times$}
      & \DarcEnergy{8.5}{0.0\%}
      & 203.7
      & 15.3 / 50.6 / 39.0
      & \DarcLatency{72.2}{1.0$\times$}
      & \DarcEnergy{9.1}{0.0\%} \\
    + EasyCache
      & \DarcDelta{61.5}{$+9.1$}
      & \DarcRevisit{23.4 / 82.9 / 6.8}{$-0.27$/$-1.03$/$+0.19$}
      & \DarcLatency{\underline{40.1}}{1.8$\times$}
      & \DarcEnergy{\underline{4.7}}{44.3\%}
      & \DarcDelta{207.2}{$+3.6$}
      & \DarcRevisit{15.0 / 50.4 / 39.8}{$-0.26$/$-0.25$/$+0.75$}
      & \DarcLatency{\underline{45.0}}{1.6$\times$}
      & \DarcEnergy{\underline{5.6}}{38.4\%} \\
    + WorldCache
      & \DarcDelta{53.1}{$+0.8$}
      & \DarcRevisit{\underline{23.7} / \underline{84.1} / \underline{6.5}}{$+0.04$/$+0.17$/$-0.04$}
      & \DarcLatency{47.6}{1.5$\times$}
      & \DarcEnergy{5.6}{33.5\%}
      & \DarcDelta{205.4}{$+1.7$}
      & \DarcRevisit{\textbf{15.3} / \underline{50.8} / \underline{39.1}}{$+0.02$/$+0.19$/$+0.12$}
      & \DarcLatency{48.2}{1.5$\times$}
      & \DarcEnergy{6.0}{33.7\%} \\
    + FlowCache
      & \DarcDelta{\textbf{52.6}}{$+0.3$}
      & \DarcRevisit{23.7 / 83.9 / 6.6}{$0.00$/$0.00$/$+0.01$}
      & \DarcLatency{68.6}{1.0$\times$}
      & \DarcEnergy{8.2}{3.6\%}
      & \DarcDelta{\textbf{204.5}}{$+0.9$}
      & \DarcRevisit{\textbf{15.3} / 50.7 / \textbf{39.0}}{$+0.02$/$+0.04$/$-0.07$}
      & \DarcLatency{69.6}{1.0$\times$}
      & \DarcEnergy{8.8}{3.6\%} \\
    + NaviCache
      & \DarcDelta{57.8}{$+5.5$}
      & \DarcRevisit{23.5 / 83.5 / 6.6}{$-0.15$/$-0.41$/$+0.07$}
      & \DarcLatency{48.4}{1.5$\times$}
      & \DarcEnergy{5.6}{34.6\%}
      & \DarcDelta{205.9}{$+2.2$}
      & \DarcRevisit{15.1 / 50.5 / 39.6}{$-0.20$/$-0.13$/$+0.56$}
      & \DarcLatency{48.9}{1.5$\times$}
      & \DarcEnergy{5.9}{35.6\%} \\
    \rowcolor{DarcTableOurs}
    \textbf{+ DARC (Ours)}
      & \DarcDelta{\underline{52.9}}{$+0.6$}
      & \DarcRevisit{\textbf{23.9} / \textbf{84.1} / \textbf{6.3}}{$+0.24$/$+0.18$/$-0.26$}
      & \DarcLatency{\textbf{31.4}}{2.3$\times$}
      & \DarcEnergy{\textbf{3.9}}{53.5\%}
      & \DarcDelta{\underline{204.5}}{$+0.9$}
      & \DarcRevisit{\underline{15.2} / \textbf{50.9} / 39.4}{$0.00$/$+0.29$/$+0.33$}
      & \DarcLatency{\textbf{30.7}}{2.4$\times$}
      & \DarcEnergy{\textbf{5.0}}{44.7\%} \\

    \midrule
    \addlinespace[3pt]
    \rowcolor{DarcTableModel}
    \multirow{2}{*}{\textbf{Model / method}}
      & \multicolumn{8}{c}{\textbf{Sekai}} \\
    \cmidrule(lr){2-9}
      & \multicolumn{2}{c}{\makecell{FVD\\$\downarrow$}}
      & \multicolumn{2}{c}{\makecell{PSNR/SSIM/LPIPS\\$\uparrow/\uparrow/\downarrow$}}
      & \multicolumn{2}{c}{\makecell{s/video / speedup \\$\downarrow/\uparrow$}}
      & \multicolumn{2}{c}{\makecell{Wh/video / saving \\$\downarrow/\uparrow$}} \\
    \midrule
    \textbf{Astra}
      & \multicolumn{2}{c}{213.1}
      & \multicolumn{2}{c}{17.6 / 57.9 / 49.9}
      & \multicolumn{2}{c}{\DarcLatency{70.0}{1.0$\times$}}
      & \multicolumn{2}{c}{\DarcEnergy{10.5}{0.0\%}} \\
    + EasyCache
      & \multicolumn{2}{c}{\DarcDelta{227.5}{$+14.5$}}
      & \multicolumn{2}{c}{\DarcRevisit{\underline{17.9} / \underline{58.8} / \textbf{49.6}}{$+0.28$/$+0.84$/$-0.28$}}
      & \multicolumn{2}{c}{\DarcLatency{\underline{39.0}}{1.8$\times$}}
      & \multicolumn{2}{c}{\DarcEnergy{5.7}{45.5\%}} \\
    + WorldCache
      & \multicolumn{2}{c}{\DarcDelta{221.8}{$+8.7$}}
      & \multicolumn{2}{c}{\DarcRevisit{17.7 / 58.0 / 49.9}{$+0.05$/$+0.09$/$-0.03$}}
      & \multicolumn{2}{c}{\DarcLatency{39.2}{1.8$\times$}}
      & \multicolumn{2}{c}{\DarcEnergy{\underline{5.7}}{46.1\%}} \\
    + FlowCache
      & \multicolumn{2}{c}{\DarcDelta{\textbf{215.3}}{$+2.2$}}
      & \multicolumn{2}{c}{\DarcRevisit{17.8 / 58.3 / \underline{49.7}}{$+0.13$/$+0.35$/$-0.19$}}
      & \multicolumn{2}{c}{\DarcLatency{62.5}{1.1$\times$}}
      & \multicolumn{2}{c}{\DarcEnergy{9.4}{10.8\%}} \\
    + NaviCache
      & \multicolumn{2}{c}{\DarcDelta{\underline{216.3}}{$+3.3$}}
      & \multicolumn{2}{c}{\DarcRevisit{17.7 / 58.1 / 49.9}{$+0.03$/$+0.13$/$-0.02$}}
      & \multicolumn{2}{c}{\DarcLatency{58.4}{1.2$\times$}}
      & \multicolumn{2}{c}{\DarcEnergy{8.7}{17.5\%}} \\
    \rowcolor{DarcTableOurs}
    \textbf{+ DARC (Ours)}
      & \multicolumn{2}{c}{\DarcDelta{223.2}{$+10.1$}}
      & \multicolumn{2}{c}{\DarcRevisit{\textbf{18.0} / \textbf{59.3} / 49.9}{$+0.38$/$+1.37$/$+0.03$}}
      & \multicolumn{2}{c}{\DarcLatency{\textbf{28.3}}{2.5$\times$}}
      & \multicolumn{2}{c}{\DarcEnergy{\textbf{4.0}}{61.8\%}} \\

      \bottomrule

  \end{tabular}%
  }
  \vspace{-0.27in}

\end{table*}

\endgroup

\noindent \textbf{Caching Methods.}
We compare DARC with EasyCache \citep{zhou2025less}, WorldCache \citep{nawaz2026worldcache}, FlowCache \citep{ma2026flow}, and NaviCache \citep{lv2026navicache}. For the comparison with vanilla model state, we use \textsc{Exact} as a reference which evaluates the model at every native evaluation node. Within each model-benchmark setting, all methods use the same checkpoint, conditioning, timestep schedule, solver, resolution, generation horizon, and downstream pipeline. All baselines use their released settings, except in the comparison at matched speed (Table~\ref{tab:matched-main}), where every baseline is tuned per benchmark to run at DARC's speed and RACER~\citep{li2026disagree} is added (Appendix~\ref{app:baselines}).

\noindent\textbf{Metrics.} Efficiency is end-to-end latency and accelerator energy per video, with speedup and energy saving computed against full generation on the same model, benchmark and hardware. Quality uses standard metrics: VBench-I2V (I2V, Total), VBench T2V (Quality, Total), PAI-Bench-G (Quality, Domain), SANA-Bench (CamMC$_{\mathrm{rel}}$, revisit PSNR/SSIM/LPIPS), and DROID-100, RealEstate10K and Sekai (FVD, paired PSNR/SSIM/LPIPS). At matched speed, PSNR/SSIM/LPIPS are paired to the output of the unaccelerated model for the same sample and seed, which isolates the error introduced by caching. More details are in Appendix~\ref{app:metrics}.

\subsection{Main Results}
Table~\ref{tab:h200-main-results} reports quality and H200 efficiency for four world models on seven benchmarks.

\textbf{Efficiency.} DARC is the fastest and most energy-efficient method on every benchmark. It achieves 2.26-3.35$\times$ end-to-end speedup and 32-65\% lower energy per video than \textsc{Exact}, while the fastest prior cache on each benchmark reaches 1.61-2.25$\times$. Moreover, for MiniWorld and Astra, where no prior cache exceeds 1.8$\times$, DARC reaches a gain of about 2.26-2.47$\times$.

\begingroup
\colorlet{DarcTableOurs}{DarcTeal!12}
\colorlet{DarcTableModel}{DarcTeal!5}
\colorlet{DarcTableMuted}{DarcGrey}
\newcommand{\DarcPrior}[2]{#1$^{\textcolor{DarcTableMuted}{\mathrm{#2}}}$}
\newcommand{\DarcGroupRule}{\arrayrulecolor{black!15}\specialrule{0.4pt}{0pt}{0pt}\arrayrulecolor{black}}
\begin{table}[t]
  \centering
  \caption{\textbf{Fidelity to the unaccelerated model at matched speed (H200).} Every baseline is tuned separately for each benchmark to run at DARC's speed. \emph{Best prior}: best value among EasyCache (E), WorldCache (W), FlowCache, NaviCache (N) and RACER (R) for each metric, with the method as superscript. PSNR (dB), SSIM and LPIPS are paired to the unaccelerated model's output for the same sample and seed; $\Delta$PSNR is DARC's gain over the best prior. Table~\ref{tab:matched-full} lists every method.}
  \label{tab:matched-main}
  \footnotesize
  \setlength{\tabcolsep}{3.4pt}
  \setlength{\aboverulesep}{0pt}
  \setlength{\belowrulesep}{0pt}
  \renewcommand{\arraystretch}{1.25}
  \begin{tabular}{@{}llcccc*{4}{>{\columncolor{DarcTableOurs}}c}@{}}
    \toprule
    \rowcolor{DarcTableModel}
     & & & \multicolumn{3}{c}{\textbf{Best prior}} & \multicolumn{4}{c@{}}{\cellcolor{DarcTableOurs}\textbf{DARC (Ours)}} \\
    \cmidrule(lr){4-6}\cmidrule(l){7-10}
    \rowcolor{DarcTableModel}
    \textbf{Model} & \textbf{Benchmark} & \textbf{Speed} & PSNR\,$\uparrow$ & SSIM\,$\uparrow$ & LPIPS\,$\downarrow$ & \cellcolor{DarcTableOurs}PSNR\,$\uparrow$ & \cellcolor{DarcTableOurs}SSIM\,$\uparrow$ & \cellcolor{DarcTableOurs}LPIPS\,$\downarrow$ & \cellcolor{DarcTableOurs}$\Delta$PSNR\,$\uparrow$ \\
    \midrule
    \multirow{2}{*}{\textbf{SANA-WM}} & VBench-I2V & 3.35$\times$ & \DarcPrior{27.40}{R} & \DarcPrior{0.876}{N} & \DarcPrior{0.060}{N} & \textbf{28.52} & \textbf{0.885} & \textbf{0.057} & $+1.12$ \\
     & SANA-Bench & 2.28$\times$ & \DarcPrior{20.79}{N} & \DarcPrior{0.699}{N} & \DarcPrior{0.159}{N} & \textbf{21.88} & \textbf{0.710} & \textbf{0.139} & $+1.09$ \\
    \DarcGroupRule
    \multirow{2}{*}{\textbf{Cosmos}} & VBench-T2V & 2.78$\times$ & \DarcPrior{18.11}{R} & \DarcPrior{0.601}{R} & \DarcPrior{0.300}{R} & \textbf{18.98} & \textbf{0.631} & \textbf{0.254} & $+0.87$ \\
     & PAI-Bench-G & 2.38$\times$ & \DarcPrior{18.88}{R} & \DarcPrior{0.621}{R} & \DarcPrior{0.237}{R} & \textbf{19.58} & \textbf{0.661} & \textbf{0.207} & $+0.70$ \\
    \DarcGroupRule
    \multirow{2}{*}{\textbf{MiniWorld}} & DROID-100 & 2.26$\times$ & \DarcPrior{38.69}{W} & \DarcPrior{0.985}{W} & \DarcPrior{0.0049}{W} & \textbf{39.99} & \textbf{0.991} & \textbf{0.0039} & $+1.30$ \\
     & RealEstate10K & 2.35$\times$ & \DarcPrior{29.91}{W} & \DarcPrior{0.909}{R} & \DarcPrior{0.066}{R} & \textbf{31.33} & \textbf{0.920} & \textbf{0.057} & $+1.42$ \\
    \DarcGroupRule
    \textbf{Astra} & Sekai & 2.47$\times$ & \DarcPrior{31.02}{R} & \DarcPrior{0.864}{R} & \DarcPrior{0.150}{E} & \textbf{32.35} & \textbf{0.885} & \textbf{0.109} & $+1.33$ \\
    \bottomrule
  \end{tabular}
  \vspace{-0.2in}
\end{table}
\endgroup

\textbf{Quality.} DARC's VBench and PAI-Bench-G scores stay within 0.7\% of \textsc{Exact}, and its FVD rises by at most 1.1\% on DROID-100 and RealEstate10K. On SANA-Bench it runs 2.29$\times$ faster and still gives the best camera accuracy (CamMC$_{\mathrm{rel}}$ $-0.020$) and the largest revisit gains of all methods.

\textbf{Comparison at matched speed.} Released settings leave every baseline at a different speed, so Table~\ref{tab:h200-main-results} alone cannot separate a better routing rule from a more aggressive operating point. We therefore tune every baseline, including RACER~\citep{li2026disagree}, separately for each benchmark to run at DARC's speed, and measure fidelity to the unaccelerated model's output for the same sample (Table~\ref{tab:matched-main}). DARC is the closest to the unaccelerated model on all seven benchmarks and all three metrics, exceeding the best prior PSNR by 0.7-1.4\,dB. Since all methods run at the same speed, the gain comes from which calls are skipped and how their outputs are predicted. Appendix~\ref{app:pareto} reports every method and shows that DARC is also closer to the unaccelerated model than the published results of WorldDynCache~\citep{chen2026worlddyncache} at the same share of model calls.

\textbf{Trade-off against prior caches.} Prior caches that approach DARC's speed often lose more quality. On Cosmos, WorldCache lowers VBench Quality by 0.45 at 2.23$\times$, against 0.35 for DARC at 2.77$\times$. On DROID-100, EasyCache raises FVD by 9.09 at 1.77$\times$, against 0.56 for DARC at 2.26$\times$. However, conservative methods such as FlowCache and NaviCache never exceed 1.5$\times$.

\begingroup

\colorlet{DarcTableOurs}{DarcTeal!12}
\colorlet{DarcTableModel}{DarcTeal!5}
\colorlet{DarcTableMuted}{DarcGrey}

\newcommand{\DarcEnergyCell}[2]{%
  \shortstack{#1\\[-1.5pt]{\tiny\color{DarcTableMuted}(#2)}}}
\newcommand{\DarcTBDTwo}{\textcolor{DarcTableMuted}{\textit{TBD}}}
\newcommand{\DarcOOM}{\textcolor{DarcTableMuted}{\textit{OOM}}}

\begin{table*}[t]
  \centering
  \caption{\textbf{Efficiency across four GPU platforms.} For each device, we report energy per video (with its change relative to \textsc{baseline} on the same device) and end-to-end speedup over \textsc{baseline}. OOM: out of memory. Methods are compared within a device, not across devices. Among accelerated methods, the best result in each column is in \textbf{bold} and the second best is \underline{underlined}.}
  \label{tab:cross-hardware-efficiency}

  \setlength{\tabcolsep}{8.4pt}
  \renewcommand{\arraystretch}{0.01}
  \scriptsize

  \resizebox{\textwidth}{!}{%
  \begin{tabular}{@{}l*{8}{c}@{}}
    \toprule
    \raisebox{-5.544pt}[0pt][0pt]{\textbf{Method}}
      & \multicolumn{2}{c}{\textbf{NVIDIA AGX Thor}}
      & \multicolumn{2}{c}{\textbf{GeForce RTX 3090Ti}}
      & \multicolumn{2}{c}{\textbf{NVIDIA RTX A6000}}
      & \multicolumn{2}{c}{\textbf{NVIDIA A100 PCIe 40 GB}} \\
    \cmidrule(lr){2-3}
    \cmidrule(lr){4-5}
    \cmidrule(lr){6-7}
    \cmidrule(lr){8-9}
      & \makecell{Energy\\(Wh/video) $\downarrow$}
      & \makecell{E2E\\speedup $\uparrow$}
      & \makecell{Energy\\(Wh/video) $\downarrow$}
      & \makecell{E2E\\speedup $\uparrow$}
      & \makecell{Energy\\(Wh/video) $\downarrow$}
      & \makecell{E2E\\speedup $\uparrow$}
      & \makecell{Energy\\(Wh/video) $\downarrow$}
      & \makecell{E2E\\speedup $\uparrow$} \\
    \midrule

    \rowcolor{DarcTableModel}
    \multicolumn{9}{c}{\textbf{SANA-WM}} \\
    Exact
      & \DarcEnergyCell{209.8}{0.0\%} & 1.0$\times$
      & \DarcEnergyCell{203.7}{0.0\%} & 1.0$\times$
      & \DarcEnergyCell{261.9}{0.0\%} & 1.0$\times$
      & \DarcEnergyCell{143.0}{0.0\%} & 1.0$\times$ \\
    + EasyCache
      & \DarcEnergyCell{131.0}{$-$37.6\%} & 1.6$\times$
      & \DarcOOM & \DarcOOM
      & \DarcEnergyCell{\underline{166.1}}{$-$36.6\%} & \underline{1.6$\times$}
      & \DarcOOM & \DarcOOM \\
    + WorldCache
      & \DarcEnergyCell{\underline{89.4}}{$-$57.4\%} & \underline{2.2$\times$}
      & \DarcOOM & \DarcOOM
      & \DarcOOM & \DarcOOM
      & \DarcOOM & \DarcOOM \\
    + FlowCache
      & \DarcEnergyCell{159.5}{$-$24.0\%} & 1.3$\times$
      & \DarcEnergyCell{152.1}{$-$25.3\%} & 1.3$\times$
      & \DarcEnergyCell{193.4}{$-$26.1\%} & 1.3$\times$
      & \DarcEnergyCell{105.9}{$-$25.9\%} & 1.4$\times$ \\

    + NaviCache
      & \DarcEnergyCell{112.1}{$-$46.6\%} & 1.9$\times$
      & \DarcEnergyCell{\underline{137.7}}{$-$32.4\%} & \underline{1.5$\times$}
      & \DarcEnergyCell{227.9}{$-$13.0\%} & 1.1$\times$
      & \DarcEnergyCell{\underline{89.2}}{$-$37.6\%} & \underline{1.6$\times$} \\
    \rowcolor{DarcTableOurs}
    \textbf{+ DARC (Ours)}
      & \DarcEnergyCell{\textbf{86.1}}{$-$59.0\%} & \textbf{2.4$\times$}
      & \DarcEnergyCell{\textbf{78.2}}{$-$61.6\%} & \textbf{2.6$\times$}
      & \DarcEnergyCell{\textbf{95.6}}{$-$63.5\%} & \textbf{2.7$\times$}
      & \DarcEnergyCell{\textbf{53.9}}{$-$62.3\%} & \textbf{2.7$\times$} \\

    \addlinespace[2pt]
    \rowcolor{DarcTableModel}
    \multicolumn{9}{c}{\textbf{Cosmos-Predict2.5-2B}} \\
    Exact
      & \DarcEnergyCell{93.3}{0.0\%} & 1.0$\times$
      & \DarcEnergyCell{90.1}{0.0\%} & 1.0$\times$
      & \DarcEnergyCell{116.1}{0.0\%} & 1.0$\times$
      & \DarcEnergyCell{64.2}{0.0\%} & 1.0$\times$ \\
    + EasyCache
      & \DarcEnergyCell{91.8}{$-$1.7\%} & 1.0$\times$
      & \DarcEnergyCell{86.9}{$-$3.6\%} & 1.0$\times$
      & \DarcEnergyCell{114.1}{$-$1.7\%} & 1.0$\times$
      & \DarcEnergyCell{59.7}{$-$7.0\%} & 1.1$\times$ \\
    + WorldCache
      & \DarcEnergyCell{\underline{38.8}}{$-$58.5\%} & \underline{2.3$\times$}
      & \DarcEnergyCell{\underline{45.1}}{$-$50.0\%} & \underline{2.0$\times$}
      & \DarcEnergyCell{\underline{58.3}}{$-$49.8\%} & \underline{1.9$\times$}
      & \DarcEnergyCell{\underline{31.8}}{$-$50.4\%} & \underline{2.0$\times$} \\
    + FlowCache
      & \DarcEnergyCell{84.0}{$-$10.0\%} & 1.1$\times$
      & \DarcEnergyCell{81.4}{$-$9.7\%} & 1.1$\times$
      & \DarcEnergyCell{106.1}{$-$8.5\%} & 1.1$\times$
      & \DarcEnergyCell{56.6}{$-$11.8\%} & 1.2$\times$ \\

    + NaviCache
      & \DarcEnergyCell{93.3}{0.0\%} & 1.0$\times$
      & \DarcEnergyCell{93.0}{$+$3.2\%} & 1.0$\times$
      & \DarcEnergyCell{117.7}{$+$1.4\%} & 1.0$\times$
      & \DarcEnergyCell{68.0}{$+$6.0\%} & 1.0$\times$ \\

    \rowcolor{DarcTableOurs}
    \textbf{+ DARC (Ours)}
      & \DarcEnergyCell{\textbf{36.0}}{$-$61.5\%} & \textbf{2.5$\times$}
      & \DarcEnergyCell{\textbf{32.2}}{$-$64.3\%} & \textbf{2.9$\times$}
      & \DarcEnergyCell{\textbf{43.8}}{$-$62.2\%} & \textbf{2.6$\times$}
      & \DarcEnergyCell{\textbf{20.5}}{$-$68.1\%} & \textbf{3.2$\times$} \\

    \addlinespace[2pt]
    \rowcolor{DarcTableModel}
    \multicolumn{9}{c}{\textbf{MiniWorld-1B}} \\
    Exact
      & \DarcEnergyCell{2.1}{0.0\%} & 1.0$\times$
      & \DarcEnergyCell{12.5}{0.0\%} & 1.0$\times$
      & \DarcEnergyCell{16.6}{0.0\%} & 1.0$\times$
      & \DarcEnergyCell{8.4}{0.0\%} & 1.0$\times$ \\
    + EasyCache
      & \DarcEnergyCell{1.0}{$-$53.0\%} & 2.0$\times$
      & \DarcEnergyCell{\underline{5.5}}{$-$56.1\%} & \underline{2.4$\times$}
      & \DarcEnergyCell{7.9}{$-$52.4\%} & 2.1$\times$
      & \DarcEnergyCell{\underline{3.1}}{$-$63.4\%} & \textbf{2.7$\times$} \\
    + WorldCache
      & \DarcEnergyCell{0.8}{$-$62.1\%} & 2.4$\times$
      & \DarcEnergyCell{5.9}{$-$52.5\%} & 2.0$\times$
      & \DarcEnergyCell{\underline{6.4}}{$-$61.7\%} & \underline{2.5$\times$}
      & \DarcEnergyCell{5.5}{$-$34.2\%} & 1.5$\times$ \\
    + FlowCache
      & \DarcEnergyCell{1.7}{$-$19.3\%} & 1.3$\times$
      & \DarcEnergyCell{10.2}{$-$18.2\%} & 1.4$\times$
      & \DarcEnergyCell{15.9}{$-$4.3\%} & 1.0$\times$
      & \DarcEnergyCell{4.5}{$-$46.1\%} & 1.8$\times$ \\

    + NaviCache
      & \DarcEnergyCell{\underline{0.7}}{$-$68.2\%} & \underline{2.9$\times$}
      & \DarcEnergyCell{7.3}{$-$41.6\%} & 2.1$\times$
      & \DarcEnergyCell{9.9}{$-$40.4\%} & 1.7$\times$
      & \DarcEnergyCell{5.3}{$-$37.1\%} & 1.7$\times$ \\
    \rowcolor{DarcTableOurs}
    \textbf{+ DARC (Ours)}
      & \DarcEnergyCell{\textbf{0.6}}{$-$69.5\%} & \textbf{3.0$\times$}
      & \DarcEnergyCell{\textbf{3.7}}{$-$70.2\%} & \textbf{3.2$\times$}
      & \DarcEnergyCell{\textbf{4.4}}{$-$73.5\%} & \textbf{3.6$\times$}
      & \DarcEnergyCell{\textbf{3.0}}{$-$63.6\%} & \textbf{2.7$\times$} \\

      \addlinespace[2pt]
    \rowcolor{DarcTableModel}
    \multicolumn{9}{c}{\textbf{AstraWorld}} \\
    Exact
      & \DarcEnergyCell{14.0}{0.0\%} & 1.0$\times$
      & \DarcEnergyCell{14.2}{0.0\%} & 1.0$\times$
      & \DarcEnergyCell{19.1}{0.0\%} & 1.0$\times$
      & \DarcEnergyCell{9.5}{0.0\%} & 1.0$\times$ \\
    + EasyCache
      & \DarcEnergyCell{8.2}{$-$41.4\%} & 1.7$\times$
      & \DarcEnergyCell{7.5}{$-$47.4\%} & \underline{2.3$\times$}
      & \DarcEnergyCell{11.4}{$-$40.3\%} & 1.7$\times$
      & \DarcEnergyCell{\underline{2.8}}{$-$70.6\%} & \underline{3.6$\times$} \\
    + WorldCache
      & \DarcEnergyCell{6.8}{$-$51.1\%} & 2.0$\times$
      & \DarcEnergyCell{\underline{6.4}}{$-$55.1\%} & 2.2$\times$
      & \DarcEnergyCell{\underline{8.6}}{$-$55.2\%} & \underline{1.9$\times$}
      & \DarcEnergyCell{3.7}{$-$60.9\%} & 2.6$\times$ \\
    + FlowCache
      & \DarcEnergyCell{10.9}{$-$22.3\%} & 1.3$\times$
      & \DarcEnergyCell{11.4}{$-$19.6\%} & 1.2$\times$
      & \DarcEnergyCell{15.0}{$-$21.7\%} & 1.3$\times$
      & \DarcEnergyCell{8.4}{$-$11.7\%} & 1.1$\times$ \\
    + NaviCache
      & \DarcEnergyCell{\underline{6.5}}{$-$53.8\%} & \underline{2.1$\times$}
      & \DarcEnergyCell{8.1}{$-$43.2\%} & 1.8$\times$
      & \DarcEnergyCell{12.6}{$-$34.4\%} & 1.5$\times$
      & \DarcEnergyCell{5.2}{$-$45.4\%} & 1.8$\times$ \\
    \rowcolor{DarcTableOurs}
    \textbf{+ DARC (Ours)}
      & \DarcEnergyCell{\textbf{5.0}}{$-$64.6\%} & \textbf{2.8$\times$}
      & \DarcEnergyCell{\textbf{5.0}}{$-$65.1\%} & \textbf{3.1$\times$}
      & \DarcEnergyCell{\textbf{7.2}}{$-$62.6\%} & \textbf{2.6$\times$}
      & \DarcEnergyCell{\textbf{2.8}}{$-$71.0\%} & \textbf{3.8$\times$} \\

    \bottomrule

  \end{tabular}%
  }
\vspace{-0.15in}
\end{table*}

\endgroup

\subsection{Cross-Hardware Efficiency}
\label{sec:cross-hardware}

A training-free accelerator is useful only if its savings withstand the transition from a data-center GPU to the hardware on which world models are deployed. Table~\ref{tab:cross-hardware-efficiency} evaluates four models on edge (AGX Thor), consumer (RTX 3090Ti), workstation (RTX A6000) and data-center (A100) hardware.

\textbf{DARC is the most efficient method on every device.} DARC is the most energy-efficient method in all 16 model-device settings and the fastest in 15. It provides 2.4-3.8$\times$ speedup and cuts energy by 59-74\%, including 2.4-3.0$\times$ and 59-70\% on the edge Thor. Its energy savings closely follow its speedups (e.g., 3.6$\times$ and $-$73.5\% for MiniWorld on the A6000). Appendix~\ref{app:energy-analysis} shows why: a fresh call costs the same energy with or without DARC, so the savings come from skipped calls.

\textbf{Prior caches do not transfer reliably across hardware.} No prior method is consistently strongest: on MiniWorld, the best baseline is NaviCache on Thor, EasyCache on the RTX 3090Ti and A100, and WorldCache on the A6000. Gains can also collapse, as WorldCache falls from 2.5$\times$ on the A6000 to 1.5$\times$ on the A100, or fail outright: WorldCache (RTX 3090Ti, A6000, A100) and EasyCache (RTX 3090Ti, A100) run out of memory on SANA-WM with the same pipeline and offloading as all other methods (Appendix~\ref{app:limitations}), and NaviCache gives no speedup on Cosmos on any device. DARC runs in every setting, matching EasyCache's speed on MiniWorld on the A100 (2.7$\times$) at lower energy.%

\begin{figure}[hbtp]
    \centering
    \includegraphics[width=\linewidth]{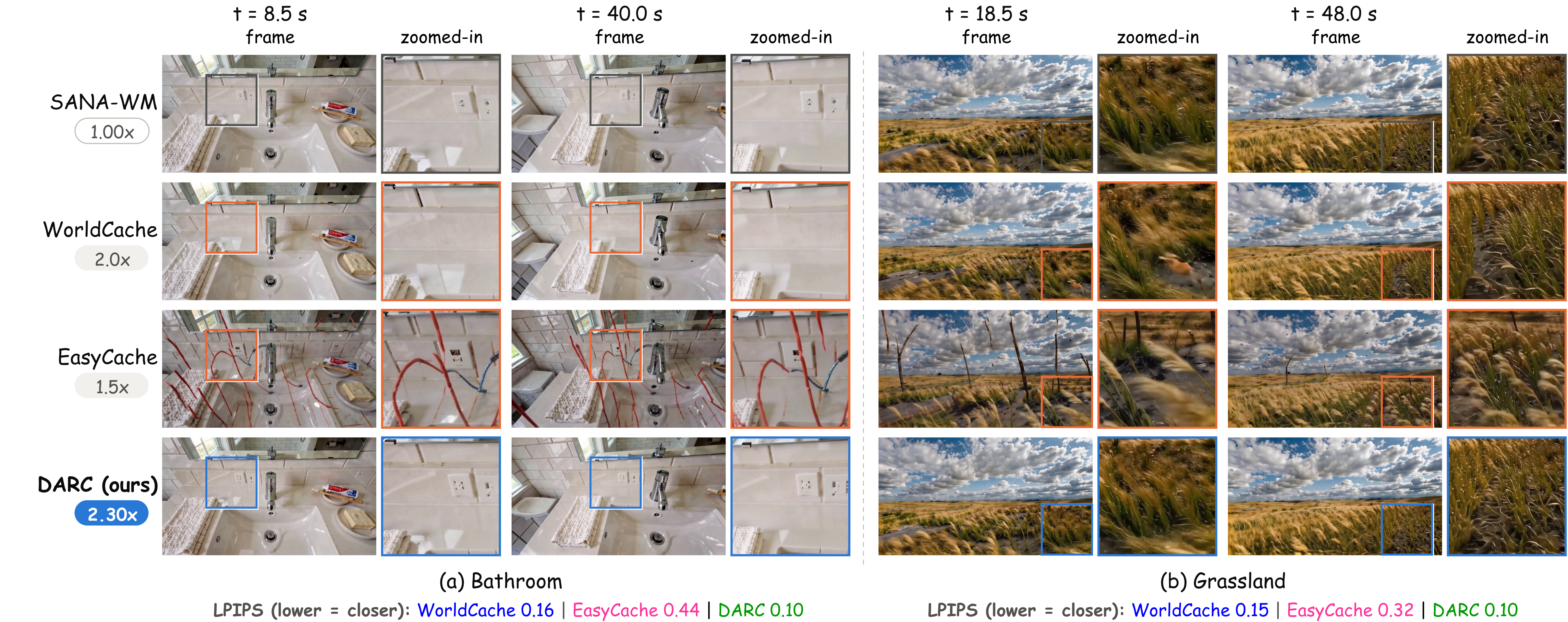}
    \vspace{-0.2in}
    \caption{\textbf{Qualitative comparison.} WorldCache loses fine detail (the wall outlet in (a)), and EasyCache adds artifacts (red streaks in (a), bare trees in (b)). DARC stays closest to the unaccelerated reference while running fastest (LPIPS 0.10 in both scenes).}
    \label{fig:qualitative}
\end{figure}

\begin{table}[t]
  \centering
  \caption{\textbf{Cumulative ablation of DARC on SANA-WM.} Components are added one at a time at a matched budget of ${\sim}$21.5 model calls. }
  \label{tab:darc_component_ablation}
  \setlength{\tabcolsep}{3.2pt}
  \renewcommand{\arraystretch}{1.08}
  \footnotesize
  \resizebox{0.8\linewidth}{!}{%
  \begin{tabular}{lccccccccc}
    \toprule
      & \multicolumn{4}{c}{\textbf{DARC components}}
      & \multicolumn{1}{c}{\textbf{Work}}
      & \multicolumn{4}{c}{\textbf{Comparison with \textsc{SANA-WM}}} \\
    \cmidrule(lr){2-5}\cmidrule(lr){6-6}\cmidrule(lr){7-10}
    \textbf{Variant}
      & \shortstack{\textbf{Output}\\\textbf{transport}}
      & \shortstack{\textbf{Online}\\\textbf{calibration}}
      & \shortstack{\textbf{Defect}\\\textbf{routing}}
      & \shortstack{\textbf{Geometry}\\\textbf{risk}}
      & \shortstack{\textbf{Fresh}\\\textbf{evals.} $\downarrow$}
      & \shortstack{\textbf{CamMC}\\\textbf{error} $\downarrow$}
      & \shortstack{\textbf{PSNR}\\\textbf{(dB)} $\uparrow$}
      & \textbf{SSIM} $\uparrow$
      & \textbf{LPIPS} $\downarrow$ \\
    \midrule
    \textsc{SANA-WM}
      & -- & -- & -- & -- & 60.0
      & \multicolumn{4}{c}{reference} \\
    Periodic hold
      & \checkmark & -- & -- & -- & 21.6
      & 0.021 & 19.52 & 0.698 & 0.254 \\
    $+$ State-conditioned secant
      & \checkmark & -- & -- & -- & 21.6
      & 0.015 & 20.14 & 0.768 & 0.189 \\
    $+$ Online calibrated blend
      & \checkmark & \checkmark & -- & -- & 21.6
      & 0.014 & 22.15 & 0.778 & 0.168 \\
    $+$ Accumulated defect exposure
      & \checkmark & \checkmark & \checkmark & -- & 21.5
      & 0.013 & 22.67 & 0.789 & 0.168 \\
    \midrule
    \rowcolor{DarcTableOurs}
    \textbf{Full DARC}
      & \checkmark & \checkmark & \checkmark & \checkmark & 21.5
      & \textbf{0.012} & \textbf{23.18}
      & \textbf{0.792} & \textbf{0.162} \\
    \bottomrule
  \end{tabular}%
  }
\end{table}

\subsection{Ablation Study}
\label{sec:ablation}
Table~\ref{tab:darc_component_ablation} adds DARC's components one at a time on SANA-WM at a fixed budget of about 21.5 of 60 calls, so every gain comes from using the same calls better. In \textbf{(C1)}, the complete-output secant cuts LPIPS from 0.254 to 0.189 and calibration adds 2.0\,dB, while \textbf{(C2)} adds 1.0\,dB more and is best on all four metrics. Overall, DARC improves PSNR by 3.7\,dB and cuts LPIPS by 36\% over the periodic hold, with no metric degrading at any stage. Routing also matters beyond this cumulative table: on the SANA-Bench ablation subset, DARC is closer to the unaccelerated model than the best of three fixed refresh schedules that use slightly more calls. The controller is also robust: the matched-speed experiments share one configuration across all model families, with the budget $\varepsilon$ as the only per-benchmark setting, and changing the span cap or any exposure weight over a wide range never causes a failure (Table~\ref{tab:abl-sensitivity-models}). Extrapolating through three or four anchors instead of two gives no significant gain (Table~\ref{tab:abl-higher-order}). The routing signal tracks the reuse error with Spearman $\rho{=}0.95$ against each method's own error and $0.61$ against a common error, versus at most $0.50$ and $0.36$ for prior caches (Appendix~\ref{app:routing}). Along the rollout, DARC has the lowest deviation from the unaccelerated model at both the start and the end of the video on SANA-WM, MiniWorld and Astra, and it stays the closest over MiniWorld rollouts of up to 1{,}021 frames, four times the length used in Table~\ref{tab:h200-main-results} (Appendix~\ref{app:ablations}, which also covers budget, span and sampler-length sensitivity). DARC also extends to distilled samplers: on four-step SANA-WM it preserves the exact output rather than guessing, and its training-free companion \fewstep{} applies the same predict $\rightarrow$ bound $\rightarrow $ fall-back principle to chunks and refiner calls, giving $1.45\times$ end-to-end and 35.9\% energy savings on Jetson AGX Thor (Appendix~\ref{app:fewstep}).

\section{Conclusion}
\label{sec:conclusion}
We introduced DARC, a training-free controller that accelerates video world models by predicting model outputs in place of selected evaluations, leaving the model and solver unchanged. Each fresh evaluation serves twice, as an anchor for prediction and as feedback that calibrates the predictor and decides when to reanchor. Across four models, seven benchmarks and five GPUs, DARC achieves up to 3.8$\times$ speedup and 74\% lower energy with near-reference quality, and it stays the closest to the unaccelerated model when all caches run at the same speed.

\section*{Acknowledgment}
The computations were enabled by Berzelius resource provided by the Knut and Alice Wallenberg Foundation at the NSC.

\bibliography{iclr2027_conference}
\bibliographystyle{iclr2027_conference}

\newpage

\providecommand{\fewstep}{DARC-FS}

\clearpage
\appendix
\section*{Appendix}
\begin{center}\Large\textbf{Accelerating Video World Models at the Edge via Defect-Adaptive Reanchoring}\end{center}
\vspace{0.5em}

\begin{table}[h]\centering\renewcommand{\arraystretch}{1.25}\small
\begin{tabular}{@{}lp{10.2cm}@{}}
\toprule
\S\ref{app:protocol}        & Experimental protocol: models, benchmarks, settings, hardware, timing, energy analysis, metrics and benchmark characteristics \\
\S\ref{app:baselines}       & Baseline configurations and matched-speed protocol \\
\S\ref{app:hparams}         & DARC hyperparameters, shared constants and tuning protocol \\
\S\ref{app:pareto}          & Comparison at matched speed: full benchmarks, SANA-Bench sweep and WorldDynCache \\
\S\ref{app:stats}           & Statistical reliability and evaluation subsets \\
\S\ref{app:routing}         & Routing-signal alignment under each method's own target and a common target \\
\S\ref{app:ablations}       & Additional ablations: sensitivity, safeguards, operating regimes, routing, predictor order and long rollouts \\
\S\ref{app:fewstep}         & Few-step and distilled samplers \\
\S\ref{app:limitations}     & Discussion, failure modes and limitations \\
\S\ref{app:darc_additional} & DARC: complete definitions and per-model implementation \\
\S\ref{app:qualitative}     & Additional qualitative results \\
\S\ref{app:algorithm}             & DARC Pseudo algorithm \\
\bottomrule
\end{tabular}
\end{table}

\noindent\textbf{Conventions.} \textsc{Exact} denotes the unaccelerated model with its native sampler executed in vanilla mode. Every change, speedup and saving in this appendix is relative to \textsc{Exact} on the same model, samples and hardware. Fresh NFE counts complete model evaluations (Sec.~\ref{app:protocol}). Appendix tables report SSIM, LPIPS and CamMC$_{\rm rel}$ on their native 0-1 scale, whereas Table~\ref{tab:h200-main-results} multiplies them by 100.

\section{Experimental Protocol}
\label{app:protocol}

\subsection{Models and benchmarks}
We evaluate four world models that differ in architecture, conditioning and generation mode, each on the benchmarks that match its intended use (Table~\ref{tab:h200-main-results}).

\noindent\textbf{SANA-WM~\citep{zhu2026sana}} is a camera-controlled video world model from the SANA diffusion-transformer family. It generates minute-long videos in two stages: a 60-step Stage-1 DiT sampler followed by a refiner. \textit{SANA-Bench} evaluates whether generated videos follow prescribed camera paths and stay consistent when the camera returns to a previously seen pose. We use all 160 videos (80 simple, 80 hard), each with 961 frames at 16\,fps and $1280{\times}704$, CFG $w{=}5$ and seed 42. \textit{VBench-I2V} is the standard image-to-video benchmark, which scores visual quality and consistency with the conditioning image. We compute all nine official dimensions with the official weights: Video-Image Subject Consistency, Video-Image Background Consistency and Camera Motion for the I2V score, and Subject Consistency, Background Consistency, Motion Smoothness, Dynamic Degree, Aesthetic Quality and Imaging Quality for the Quality score (Total $=$ (Quality $+$ I2V)/2, camera-motion weight 0.1).

\noindent\textbf{Cosmos-Predict2.5-2B~\citep{ali2025world}} is a 2B-parameter world foundation model for physical AI that generates future video from text, image or video conditioning with a flow-based sampler. \textit{VBench (T2V)} is the standard text-to-video benchmark, which scores visual quality and semantic alignment with the prompt. We use the official benchmark samples, 93 frames at $704{\times}1280$, 36 realized FlowUniPC steps and guidance 7. \textit{PAI-Bench-G} (Image2World) evaluates world generation in physical-AI domains such as robotics and driving and reports a general quality score and a domain score. We use all 1{,}044 samples, 93 frames at $768{\times}432$, seed 0 and guidance 7.

\noindent\textbf{MiniWorld-1B~\citep{zhao2026miniworld}} is a 1B-parameter autoregressive video world model that generates long videos chunk by chunk with streaming diffusion forcing, in which one denoising window slides over the chunks being generated. We evaluate it on two real-world video datasets: \textit{DROID-100}, which contains robot-manipulation videos, and \textit{RealEstate10K}, which contains camera walkthroughs of indoor and outdoor scenes.
We generate 253 frames per video (32 autoregressive chunks) with 100 outer steps (8 in-flight chunks, one sink chunk), CFG 2.0, and initial noise shared across methods.

\noindent\textbf{Astra~\citep{zhu2026astra}} is an autoregressive, camera-controllable world model that generates video in sliding windows, each denoised as an independent trajectory. We evaluate it on \textit{Sekai}, a world-exploration video dataset with camera annotations, using 36 game-drone clips (four from each of nine games, covering all 15 source videos). Each clip is conditioned on its first frame and real camera poses and generated in three windows of 8 latents with 50 steps each, giving 96 frames at $832{\times}480$ and 15\,fps. These clips come from Astra's training distribution, so we use them to measure efficiency and fidelity relative to \textsc{Exact}, not generalization.

\subsection{Shared generation settings}
Within a benchmark, all methods share the checkpoint, conditioning, samples, seeds, timestep schedule, solver, resolution, horizon and post-processing. They differ only in which denoiser evaluations are skipped. On SANA-Bench, every method, including \textsc{Exact} and DARC, uses the same three-call exact refiner.

\subsection{Hardware, timing and energy}
\noindent\textbf{Devices.} We measure efficiency on five platforms that span the settings in which world models are deployed: a data-center H200 NVL (141\,GB), which also produces all quality results in Table~\ref{tab:h200-main-results}; a data-center A100 PCIe (40\,GB); a workstation RTX A6000 (48\,GB); a consumer system with two GeForce RTX 3090 Ti GPUs (24\,GB each); and the Jetson AGX Thor, a power-constrained edge module for robotics and embodied AI.

\noindent\textbf{Timing.} We report end-to-end generation time per video, from ingesting the conditioning inputs to the final latent video, excluding model loading and VAE decoding, which no method changes.

\noindent\textbf{Energy.} Energy is the accelerator energy consumed to generate one video. We sample board power with \texttt{nvidia-smi} at 10\,Hz (module input power via \texttt{tegrastats} at 1\,Hz on Thor), integrate it over each video's generation window, and report Wh per video without subtracting idle power, so the numbers reflect what a deployment actually draws. Workloads, memory offloading and telemetry boundaries differ between devices, so only ratios within a device are meaningful. Energy is measured, not derived from the speedup. As a reference, a method that left average power unchanged would save $1-1/\text{speedup}$, and measured savings depart from this value whenever a method changes how much power each stage draws. We do not read differences of less than one percentage point between methods as a ranking.

\noindent\textbf{Work accounting.} Fresh NFE counts complete DiT evaluations, the unit of work that caching removes. A classifier-free-guidance pair counts as one guided evaluation on SANA-WM and Cosmos, and partial block execution (WorldCache probes) is counted fractionally.

\noindent\textbf{Energy analysis.}\label{app:energy-analysis} To examine what the energy saving follows, we ran a dedicated analysis on the Jetson AGX Thor (SANA-WM: ten 60-second scenes; MiniWorld-1B: two inputs). These runs are separate from the evaluation sets of Tables~\ref{tab:h200-main-results} and~\ref{tab:cross-hardware-efficiency}, so their absolute values differ slightly from those tables. Table~\ref{tab:energy-calls} shows that energy follows the number of model calls. The measured saving is larger than the constant-power reference $1-1/\text{speedup}$ on both models (56.4\% against 52.6\% on SANA-WM, and 69.5\% against 67.0\% on MiniWorld-1B), so energy carries information that the speedup does not. A fresh model call costs nearly the same energy with and without DARC (11.13 against 11.14\,kJ on SANA-WM), because a predicted step adds a little time at low power and almost no energy. DARC therefore saves energy by making fewer calls: the share of \textsc{Exact} energy spent in model calls, multiplied by the fraction of calls that DARC removes, predicts the measured saving to within one percentage point on both models (57.1\% predicted against 56.4\% measured on SANA-WM, 70.4\% against 69.5\% on MiniWorld-1B). The same product gives a first estimate of the saving on other hardware. The measurements also expose overheads that latency hides: NaviCache gives no speedup on Cosmos, yet uses up to 6.0\% more energy (Table~\ref{tab:cross-hardware-efficiency}).

\begin{table}[t]
\centering
\caption{\textbf{Energy of \textsc{Exact} and DARC on the Jetson AGX Thor.} From the per-rail \texttt{tegrastats} logs of the energy-analysis runs. \emph{Energy saving}: measured, relative to \textsc{Exact}. \emph{Share of the saved energy}: \textsc{Exact} minus DARC, split by power rail; losses are unmonitored supplies and conversion losses. $^\dagger$The 21.5\,W idle power times the time saved; it is contained in the four rail columns, not added to them.}
\label{tab:energy-calls}
\footnotesize
\setlength{\tabcolsep}{4pt}
\begin{tabular}{@{}lccc@{\hskip 12pt}c@{\hskip 12pt}ccccc@{}}
\toprule
 & \multicolumn{3}{c}{Calls and speed} & & \multicolumn{5}{c}{Share of the saved energy} \\
\cmidrule(r{6pt}){2-4}\cmidrule{6-10}
Method & \shortstack{Fresh\\calls $\downarrow$} & \shortstack{Energy\\per call} & Speed $\uparrow$ & \shortstack{Energy\\saving $\uparrow$} & \shortstack{GPU\\rail} & \shortstack{CPU, SoC,\\memory} & \shortstack{5\,V\\rail} & Losses & \shortstack{Idle\\floor$^\dagger$} \\
\midrule
\multicolumn{10}{@{}l}{\emph{SANA-WM}} \\
\textsc{Exact} & 60 & 11.13\,kJ & 1.00$\times$ & - & - & - & - & - & - \\
DARC & 21.2 & 11.14\,kJ & 2.11$\times$ & 56.4\% & 55.6\% & 16.2\% & 16.5\% & 11.7\% & 22.1\% \\
\midrule
\multicolumn{10}{@{}l}{\emph{MiniWorld-1B}} \\
\textsc{Exact} & 230 & 31.1\,J & 1.00$\times$ & - & - & - & - & - & - \\
DARC & 58 & 32.1\,J & 3.03$\times$ & 69.5\% & 46.6\% & 22.5\% & 18.7\% & 12.1\% & 29.0\% \\
\bottomrule
\end{tabular}
\end{table}

\noindent\textbf{Where the saved energy goes.} Table~\ref{tab:energy-calls} also splits the saved energy by power rail, and Table~\ref{tab:energy-power} breaks down the power of one model call on the H200 and on the Thor. Model loading, the refiner and decoding are unchanged, so the saving comes from the model calls that DARC skips. The largest part is GPU compute (about half of the saved energy on the Thor), about a quarter is idle power that the shorter run no longer pays, and memory accounts for a small share on both devices.

\begin{table}[t]
\centering
\caption{\textbf{Where the power of a model call goes.} From the energy-analysis runs. H200: GPU board power with hardware counters; compute is the SM and tensor cores, and memory is memory traffic. Jetson AGX Thor: module input power split by the rails that \texttt{tegrastats} reports, above a measured 21.5\,W idle floor; compute is the GPU rail. The Thor has no per-unit counters, and its memory subsystem shares a rail with the CPU and SoC, so its memory entry is an upper bound on memory power. Shares are relative to the power of one model call, except the last column, which is relative to the full model's energy per video.}
\label{tab:energy-power}
\footnotesize
\setlength{\tabcolsep}{5pt}
\begin{tabular}{@{}lc@{\hskip 12pt}cccc@{\hskip 12pt}c@{}}
\toprule
 & & \multicolumn{4}{c}{Share of the power of one model call} & \\
\cmidrule(r{6pt}){3-6}
Device & \shortstack{Power per\\model call} & Compute & \shortstack{Idle\\floor} & Memory & \shortstack{5\,V rail and\\conversion losses} & \shortstack{Unchanged\\stages} \\
\midrule
H200 & 422-590\,W & 64-79\% & 17-24\% & $\leq$\,4-16\% & - & 2-29\% \\
Jetson AGX Thor & 74-97\,W & 43-65\% & 22-29\% & $\leq$\,5-14\% & 8-15\% & 2-12\% \\
\bottomrule
\end{tabular}
\end{table}

\subsection{Metrics}
\label{app:metrics}
Arrows in the tables give the direction of improvement.

\noindent\textbf{Camera control.} CamMC$_{\rm rel}$ ($\downarrow$) measures how closely the generated video follows the conditioning camera path. We estimate camera poses from every fourth generated frame with Pi3 and compute their trajectory error relative to the prescribed path.

\noindent\textbf{Revisit consistency.} Revisit PSNR/SSIM ($\uparrow$) and LPIPS ($\downarrow$) compare the frames generated when the camera returns to a previously seen pose, using the five same-pose pairs per scene that SANA-Bench prescribes within a 10-second window. Two frames also agree more when both lose fine detail, so we read revisit scores together with paired fidelity (Sec.~\ref{app:pareto}).

\noindent\textbf{Paired fidelity.} Paired PSNR/SSIM ($\uparrow$) and LPIPS ($\downarrow$) compare each generated frame with a reference frame at the same time step, excluding the conditioning frame 0. In Table~\ref{tab:h200-main-results}, the reference is the ground-truth video (DROID-100, RealEstate10K and Sekai). In the matched-speed comparisons (Tables~\ref{tab:matched-main} and~\ref{tab:matched-full}), the ablations and the rollout analyses, it is the \textsc{Exact} output of the same sample and seed. This isolates the error introduced by caching and does not reward blur, since a loss of detail also moves a video away from this reference.

\noindent\textbf{Distribution-level quality.} FVD ($\downarrow$) compares the feature distributions of generated and real videos, capturing realism and temporal coherence rather than frame-by-frame agreement. We compute it on 16-frame clips with StyleGAN-V I3D features.

\noindent\textbf{Perceptual quality.} VBench scores ($\uparrow$) aggregate dimensions such as consistency, motion smoothness, aesthetic and imaging quality (and, for image-to-video, agreement with the conditioning image), computed with the released implementation and official weights.

\subsection{Benchmark characteristics}
\label{app:benchmarks}
The seven benchmarks stress a cache in different ways. Table~\ref{tab:benchmark-characteristics} summarizes how much each benchmark moves, how much of each frame is static and whether the camera returns to a view that it has already seen, measured on the videos of the unaccelerated model.

\begin{table}[t]
\centering
\caption{\textbf{What distinguishes the benchmarks.} Measured on the unaccelerated model's videos (median over videos). Motion: mean change of a frame over 0.5\,s, in grey levels. Static pixels: share of pixels that change by less than 4 grey levels over 0.5\,s. Revisit: the camera returns to an earlier view after at least 2\,s (from camera poses).}
\label{tab:benchmark-characteristics}
\footnotesize
\setlength{\tabcolsep}{6pt}
\begin{tabular}{@{}lccll@{}}
\toprule
Benchmark & Motion & \makecell{Static\\pixels} & Camera & \makecell[l]{Videos with\\a revisit} \\
\midrule
SANA-Bench & 22.0 & 28\% & moves and returns & 153 of 160 \\
VBench-I2V & 3.8 & 78\% & static in 44 of 50 & 0 of 50 \\
VBench-T2V & 11.9 & 53\% & not controlled & no poses \\
PAI-Bench-G & 21.2 & 35\% & not controlled & no poses \\
DROID-100 & 7.2 & 83\% & fixed & fixed camera \\
RealEstate10K & 14.1 & 47\% & one direction & 0 of 32 \\
Sekai & 10.0 & 42\% & one direction & 0 of 36 \\
\bottomrule
\end{tabular}
\end{table}

\noindent\textbf{Sensitivity to caching.} Motion is the main factor. Within every benchmark and for every method, videos with more motion deviate further from the unaccelerated model. Benchmarks with strong camera or scene motion, such as SANA-Bench and PAI-Bench-G, are therefore the most demanding, and SANA-Bench additionally exposes accumulated error when the camera returns to a scene. DARC spends more fresh calls on videos with more motion, which is the behavior that defect routing is designed to produce.

\noindent\textbf{Scores above the unaccelerated model.} In Table~\ref{tab:h200-main-results}, two caches score above the unaccelerated model, for different reasons. On VBench-I2V, the gain of WorldCache ($+0.7$ I2V, $+0.4$ Total) comes almost entirely from Camera Motion, a pass/fail dimension evaluated on only a few videos, where a single static-camera video flips from fail to pass without a measurable change in its motion. Without the pass/fail dimensions, no cache improves on the unaccelerated model. On SANA-Bench, the gains of DARC appear in revisit consistency, which measures how well two views of the same place agree when the camera returns to it, not how close the video is to the unaccelerated model. Nearly all SANA-Bench videos contain such a revisit (153 of 160), so this benchmark directly rewards consistency over time. DARC predicts each skipped output from recent measured anchors, which keeps the scene stable between fresh calls, and we attribute its revisit gains to this stability. The gain does not come at the expense of fidelity: at matched speed, DARC is also the closest of all methods to the unaccelerated model on SANA-Bench (Table~\ref{tab:matched-full}).

\noindent\textbf{FVD on DROID-100.} DROID-100 has a fixed camera and most of each frame is static, so the caching error concentrates on the moving robot arm. A cache that reuses outputs for too long distorts this motion, and FVD, which captures temporal dynamics, responds strongly to it. Since the FVD of the unaccelerated model on DROID-100 is already low, even a small distortion appears as a large relative increase ($+9.09$ for EasyCache). DARC keeps the motion of the arm close to the unaccelerated model and changes FVD by $0.56$.

\section{Baseline Configurations}
\label{app:baselines}

\noindent\textbf{Released settings.} All baselines use their released defaults, without per-benchmark tuning: EasyCache $\tau{=}0.10$ on SANA-WM and $0.05$ elsewhere (3-5 warm-up steps); WorldCache base threshold $0.08$, retention 0.2, probe depth 2; FlowCache relative-L1 threshold $0.010$ with 5 warm-up steps; NaviCache $\tau{=}0.05$, $N_{\rm align}{=}20\%$ of steps, $Q{=}R{=}0.05$, $P_0{=}1$. Every number in Tables~\ref{tab:h200-main-results} and~\ref{tab:cross-hardware-efficiency} uses these settings.

\noindent\textbf{Matched-speed settings.} Released settings leave every baseline at a different speed, which confounds the quality of a routing rule with the amount of work it skips.
For the comparison at matched speed (Tables~\ref{tab:matched-main} and~\ref{tab:matched-full}), we keep the released configuration of every baseline and sweep only its own speed knob (the caching threshold $\tau$ of EasyCache, WorldCache, FlowCache and NaviCache; the threshold scale $\alpha$ of RACER, with its official calibration rule) on calibration samples disjoint from the evaluation set, and take the settings that bracket DARC's speed on each benchmark. The knob is therefore fixed by the speed target rather than by quality.

Every baseline thus receives the same per-benchmark treatment as DARC, whose budget $\varepsilon$ is also set per benchmark. Setting a threshold per model is standard practice for training-free caches. In the literature, NaviCache~\citep{lv2026navicache}, for example, reports separate settings for each base model. RACER~\citep{li2026disagree} is evaluated in this comparison only.

\noindent\textbf{Threshold sweep on the SANA-Bench subset.} The earlier sweep of Sec.~\ref{app:sweep} instead raises the threshold of each baseline until its fresh-NFE count approaches DARC's ($\approx$19 of 60 on SANA-WM): EasyCache 0.35, NaviCache 0.40, WorldCache 0.20 and FlowCache 0.080.

\section{DARC Hyperparameters and Tuning Protocol}
\label{app:hparams}

\begin{table}[t]
\centering
\caption{\textbf{DARC hyperparameters.} Only the budget $\varepsilon$ and the span cap $m$ are set per setting; the number of native nodes $N$ and the solver view $G$ are fixed by each model's sampler. The lower block lists the constants shared by all settings.}
\label{tab:darc-hparams}
\scriptsize
\begin{tabular}{@{}lcccccc@{}}
\toprule
 & SANA-WM & SANA-WM & Cosmos & Cosmos & MiniWorld & Astra \\
 & SANA-Bench & VBench-I2V & VBench-T2V & PAI-Bench-G & DROID / RE10K & Sekai \\
\midrule
Budget $\varepsilon$ & 0.012 & 0.024 & 0.006 & 0.012 & 0.024 & 0.006 \\
Span cap $m$ & 5 & 8 & 5 & 5 & 5 & 5 \\
Native nodes $N$ & 60 & 60 & 36 & 36 & 100 (outer) & 50 per window \\
Solver view $G$ & CFG ($w{=}5$) & CFG ($w{=}5$) & post-CFG ($w{=}7$) & post-CFG ($w{=}7$) & post-CFG ($w{=}2$) & no CFG \\
\midrule
\multicolumn{7}{@{}l}{\textit{Shared by all settings}} \\
\multicolumn{7}{@{}l}{Signature length $p{=}8192$;\ exposure weights $w_{\beta q}{=}w_{\rm ch}{=}w_q{=}1$;\ gap cap $q_{\max}{=}1$;\ predictor: calibrated blend.} \\
\multicolumn{7}{@{}l}{Coordinate clip $[\alpha_{\min},\alpha_{\max}]{=}[-0.25,\,2]$;\ $T_{\rm norm}$: span of the native timestep scale ($1000$ for timesteps on a $0$-$1000$ scale).} \\
\multicolumn{7}{@{}l}{Numerical floors: $\eta_r{=}10^{-6}$;\ $\eta_t{=}\eta_x{=}\eta_y{=}10^{-8}$;\ \camready{$\eta_\sigma{=}10^{-3}$};\ trajectory-reset tolerance $10^{-4}$.} \\
\bottomrule
\end{tabular}
\end{table}

\noindent\textbf{Shared constants.} The constants in the lower block of Table~\ref{tab:darc-hparams} were fixed once and reused unchanged for every model and benchmark. The three exposure weights and $q_{\max}$ are set to one, so the geometry terms enter the exposure score (Eq.~(\ref{eq:projected_risk})) unweighted. The coordinate clip bounds how far the secant may extrapolate, and the floors only prevent division by zero.

\noindent\textbf{Parameter selection.} All controller weights, clipping limits and floors in Table~\ref{tab:darc-hparams} were fixed once and reused for every model and benchmark. Only $\varepsilon$ and $m$ were chosen per setting, from small sweeps: SANA-Bench ($\varepsilon\in\{0.003, 0.006, 0.012\}$, $m\in\{3,5\}$; Table~\ref{tab:pareto-sanabench}), VBench-I2V ($\varepsilon\in\{0.012, 0.024, 0.048\}$, $m\in\{5,8\}$), MiniWorld ($\varepsilon\in\{0.006, 0.012, 0.024\}$) and PAI-Bench-G ($\varepsilon\in\{0.006, 0.012\}$). The budget plays the same role as the threshold of a baseline cache: it selects the operating point on the speed-quality trade-off.

\noindent\textbf{Configuration of the matched-speed and analysis experiments.} The matched-speed comparison (Tables~\ref{tab:matched-main} and~\ref{tab:matched-full}), the rollout analyses (Tables~\ref{tab:rollout-error} and~\ref{tab:long-rollouts}) and the sensitivity, forecast and predictor studies (Tables~\ref{tab:abl-sensitivity-models}, \ref{tab:abl-forecast-robustness} and~\ref{tab:abl-higher-order}) are new runs that share one configuration across all model families: span cap $m{=}10$, unit exposure weights and $q_{\max}{=}1$. The budget $\varepsilon$ is the only per-model setting and is chosen so that DARC runs at its speed in Table~\ref{tab:h200-main-results}. Table~\ref{tab:abl-sensitivity-models} shows that loosening $m$ or $q_{\max}$ leaves the results unchanged and that the weights shift the operating point smoothly, in the same direction as the budget, so adapting DARC to a new model amounts to choosing $\varepsilon$ for the desired speed.

\section{Comparison at Matched Speed}
\label{app:pareto}

Released thresholds leave every baseline at a different speed, so they cannot show whether the quality of a method comes from a better routing rule or from doing more work. This section compares the methods at equal speed: on the full benchmarks of Table~\ref{tab:h200-main-results} (Sec.~\ref{app:matched-full}), in a threshold sweep on a SANA-Bench subset (Sec.~\ref{app:sweep}) and against the published results of WorldDynCache (Sec.~\ref{app:worlddyncache}).

\subsection{Full benchmarks}
\label{app:matched-full}

\begin{table}[hbtp]
\centering
\caption{\textbf{Comparison at matched speed on the full benchmarks (H200).} Every accelerated method is tuned separately for each benchmark to run at DARC's end-to-end speed, given in parentheses. PSNR (dB), SSIM and LPIPS are paired to the unaccelerated model's output for the same sample and seed, not to the ground-truth video as in Table~\ref{tab:h200-main-results}. The best result in each column is in \textbf{bold} and the second best is \underline{underlined}.}
\label{tab:matched-full}
\setlength{\tabcolsep}{7pt}
\renewcommand{\arraystretch}{1.0}
\resizebox{0.95\linewidth}{!}{%
\begin{tabular}{@{}l*{2}{c}@{}}
\toprule
\rowcolor{DarcTableModel}
\multirow{2}{*}{\textbf{Model / method}} & \textbf{VBench-I2V} (target 3.35$\times$) & \textbf{SANA-Bench} (target 2.28$\times$) \\
\cmidrule(lr){2-2}\cmidrule(lr){3-3}
      & PSNR / SSIM / LPIPS $\uparrow/\uparrow/\downarrow$ & PSNR / SSIM / LPIPS $\uparrow/\uparrow/\downarrow$ \\
\midrule
\textbf{SANA-WM} & - & - \\
+ EasyCache & 26.09 / 0.851 / 0.069 & 20.10 / 0.623 / 0.182 \\
+ WorldCache & 20.54 / 0.666 / 0.153 & 17.79 / 0.473 / 0.258 \\
+ FlowCache & 19.19 / 0.607 / 0.266 & 15.42 / 0.294 / 0.393 \\
+ NaviCache & 27.15 / \underline{0.876} / \underline{0.060} & \underline{20.79} / \underline{0.699} / \underline{0.159} \\
+ RACER & \underline{27.40} / 0.844 / 0.069 & 20.60 / 0.663 / 0.174 \\
\rowcolor{DarcTableOurs}
\textbf{+ DARC} & \textbf{28.52} / \textbf{0.885} / \textbf{0.057} & \textbf{21.88} / \textbf{0.710} / \textbf{0.139} \\
\midrule
\rowcolor{DarcTableModel}
\multirow{2}{*}{\textbf{Model / method}} & \textbf{VBench (T2V)} (target 2.78$\times$) & \textbf{PAI-Bench-G (I2W)} (target 2.38$\times$) \\
\cmidrule(lr){2-2}\cmidrule(lr){3-3}
      & PSNR / SSIM / LPIPS $\uparrow/\uparrow/\downarrow$ & PSNR / SSIM / LPIPS $\uparrow/\uparrow/\downarrow$ \\
\midrule
\textbf{Cosmos-Predict2.5-2B} & - & - \\
+ EasyCache & 17.62 / 0.559 / 0.361 & 18.03 / 0.585 / 0.286 \\
+ WorldCache & 14.35 / 0.457 / 0.527 & 16.02 / 0.528 / 0.380 \\
+ FlowCache & 14.41 / 0.315 / 0.675 & 14.93 / 0.389 / 0.567 \\
+ NaviCache & 12.90 / 0.263 / 0.645 & 11.93 / 0.270 / 0.654 \\
+ RACER & \underline{18.11} / \underline{0.601} / \underline{0.300} & \underline{18.88} / \underline{0.621} / \underline{0.237} \\
\rowcolor{DarcTableOurs}
+ \textbf{DARC} & \textbf{18.98} / \textbf{0.631} / \textbf{0.254} & \textbf{19.58} / \textbf{0.661} / \textbf{0.207} \\
\midrule
\rowcolor{DarcTableModel}
\multirow{2}{*}{\textbf{Model / method}} & \textbf{DROID} (target 2.26$\times$) & \textbf{RealEstate10K} (target 2.35$\times$) \\
\cmidrule(lr){2-2}\cmidrule(lr){3-3}
      & PSNR / SSIM / LPIPS $\uparrow/\uparrow/\downarrow$ & PSNR / SSIM / LPIPS $\uparrow/\uparrow/\downarrow$ \\
\midrule
\textbf{MiniWorld-1B} & - & - \\
+ EasyCache & 33.35 / 0.964 / 0.0115 & 23.68 / 0.800 / 0.132 \\
+ WorldCache & \underline{38.69} / \underline{0.985} / \underline{0.0049} & \underline{29.91} / 0.896 / 0.071 \\
+ FlowCache & 28.74 / 0.922 / 0.0277 & 22.83 / 0.817 / 0.149 \\
+ NaviCache & 33.25 / 0.963 / 0.0119 & 24.62 / 0.824 / 0.117 \\
+ RACER & 38.14 / 0.983 / 0.0050 & 29.70 / \underline{0.909} / \underline{0.066} \\
\rowcolor{DarcTableOurs}
\textbf{+ DARC} & \textbf{39.99} / \textbf{0.991} / \textbf{0.0039} & \textbf{31.33} / \textbf{0.920} / \textbf{0.057} \\
\midrule
\rowcolor{DarcTableModel}
\multirow{2}{*}{\textbf{Model / method}} & \multicolumn{2}{c@{}}{\textbf{Sekai} (target 2.47$\times$)} \\
\cmidrule(lr){2-3}
      & \multicolumn{2}{c@{}}{PSNR / SSIM / LPIPS $\uparrow/\uparrow/\downarrow$} \\
\midrule
\textbf{Astra} & \multicolumn{2}{c@{}}{-} \\
+ EasyCache & \multicolumn{2}{c@{}}{28.80 / 0.833 / \underline{0.150}} \\
+ WorldCache & \multicolumn{2}{c@{}}{26.97 / 0.785 / 0.215} \\
+ FlowCache & \multicolumn{2}{c@{}}{19.50 / 0.503 / 0.545} \\
+ NaviCache & \multicolumn{2}{c@{}}{30.05 / 0.854 / 0.171} \\
+ RACER & \multicolumn{2}{c@{}}{\underline{31.02} / \underline{0.864} / 0.165} \\
\rowcolor{DarcTableOurs}
\textbf{+ DARC} & \multicolumn{2}{c@{}}{\textbf{32.35} / \textbf{0.885} / \textbf{0.109}} \\
\bottomrule
\end{tabular}}
\end{table}
\noindent\textbf{Protocol.} We re-ran every baseline and DARC under one protocol on the full benchmarks of Table~\ref{tab:h200-main-results} and added RACER~\citep{li2026disagree} as a further baseline. For each benchmark, every baseline is tuned to run at DARC's end-to-end speed on the H200 (Sec.~\ref{app:baselines}), so all methods spend the same compute. Quality is the paired PSNR, SSIM and LPIPS against the unaccelerated model's output for the same sample and seed, not against the ground-truth video as in Table~\ref{tab:h200-main-results}. This isolates the error introduced by caching and does not reward blur, since a loss of detail also moves a video away from this reference.

\noindent\textbf{Results.} DARC attains the best PSNR, SSIM and LPIPS on all seven benchmarks (Table~\ref{tab:matched-full}). Its PSNR exceeds the best baseline by 0.7-1.4\,dB and RACER, the strongest baseline on four of the seven benchmarks, by 0.7-1.9\,dB. The margin over RACER is largest on MiniWorld (1.6-1.9\,dB), an autoregressive model in which a prediction error carries over into later chunks. No baseline is consistently second: it is RACER on the two Cosmos benchmarks, NaviCache on SANA-Bench and WorldCache on DROID-100. WorldCache, the fastest prior cache on SANA-WM and Cosmos at its released setting, falls 3.6-8.0\,dB behind DARC on these four benchmarks once it is tuned to the same speed, so tuning the baselines does not close the gap. Because every method spends the same compute, the differences come from which calls are skipped and how their outputs are predicted, that is, from the routing and prediction rules themselves.

\subsection{Budget and threshold sweep on a SANA-Bench subset}
\label{app:sweep}

\begin{table}[t]\centering\scriptsize
\caption{\textbf{Speed-quality trade-off on a SANA-Bench subset (SANA-WM, H200, eight scenes).} Speedup is end-to-end. Paired LPIPS is the distance from \textsc{Exact} on the same scene and seed. $\Delta$Revisit is the change in the benchmark's revisit PSNR relative to \textsc{Exact} on the same scenes. The matched-speed block raises each baseline's threshold until its work matches DARC's.}
\label{tab:pareto-sanabench}
\setlength{\tabcolsep}{5pt}
\begin{tabular}{@{}llrrrr@{}}
\toprule
Method & Setting & Speedup $\uparrow$ & Fresh NFE $\downarrow$ & Paired LPIPS $\downarrow$ & $\Delta$Revisit PSNR (dB) \\
\midrule
\textsc{Exact} & 60 steps & 1.00$\times$ & 60.0 & ref. & $+0.00$ \\
\midrule
\multicolumn{6}{@{}l}{\emph{DARC budget and span sweep}} \\
DARC & $\varepsilon{=}0.003$, $m{=}5$ & 1.71$\times$ & 28.9 & 0.186 & $+0.36$ \\
DARC & $\varepsilon{=}0.006$, $m{=}3$ & 1.81$\times$ & 26.5 & 0.192 & $+0.29$ \\
DARC & $\varepsilon{=}0.012$, $m{=}3$ & 1.92$\times$ & 24.1 & 0.206 & $+0.34$ \\
DARC & $\varepsilon{=}0.006$, $m{=}5$ & 2.04$\times$ & 21.8 & 0.215 & $+0.57$ \\
DARC & $\varepsilon{=}0.012$, $m{=}5$ & 2.27$\times$ & 18.4 & 0.242 & $+0.56$ \\
\midrule
\multicolumn{6}{@{}l}{\emph{Baselines at released thresholds}} \\
EasyCache & $\tau{=}0.10$ & 1.46$\times$ & 35.9 & 0.076 & $+0.04$ \\
WorldCache & $\tau{=}0.08$ & 1.98$\times$ & 23.3 & 0.193 & $+0.15$ \\
FlowCache & $\tau{=}0.010$ & 1.22$\times$ & 44.5 & 0.159 & $+0.31$ \\
\midrule
\multicolumn{6}{@{}l}{\emph{Baselines at DARC's speed (matched thresholds)}} \\
EasyCache & $\tau{=}0.35$ & 2.12$\times$ & 19.6 & 0.241 & $+0.32$ \\
NaviCache & $\tau{=}0.40$ & 2.10$\times$ & 19.9 & 0.248 & $+0.22$ \\
WorldCache & $\tau{=}0.20$ & 2.19$\times$ & 19.5 & 0.243 & $+0.24$ \\
FlowCache & $\tau{=}0.080$ & 2.25$\times$ & 18.8 & 0.470 & $-0.11$ \\
\bottomrule
\end{tabular}
\end{table}

Table~\ref{tab:pareto-sanabench} is an ablation on the eight SANA-Bench scenes that we use for the ablations of this section, with DARC at the settings of Table~\ref{tab:darc-hparams}. It sweeps DARC's budget and span cap and raises the threshold of each baseline until its work approaches DARC's (18.8-19.9 fresh evaluations against DARC's 18.4).
It differs from Table~\ref{tab:matched-full} in two ways: it covers eight scenes instead of the full benchmark, and the baselines are matched to DARC's number of fresh calls rather than to its exact speed.

The sweep shows how each method behaves as it is pushed to a higher speed, whereas the comparison between methods rests on the full benchmarks of Table~\ref{tab:matched-full}.

\noindent\textbf{Paired fidelity.} In this sweep, the matched baselines do not quite reach DARC's operating point: DARC remains the fastest method of the group ($2.27\times$ against $2.10$-$2.25\times$) and uses the fewest fresh evaluations. EasyCache, DARC, WorldCache and NaviCache lie within 0.007 LPIPS of one another (0.241, 0.242, 0.243 and 0.248), a difference too small to separate the methods on eight scenes, while FlowCache falls far behind (0.470, up from 0.159 at its released threshold). Tightening the budget moves DARC towards the reference (0.186 at $\varepsilon{=}0.003$, $1.71\times$). On the full benchmarks, where every method runs at DARC's speed, DARC has the best paired fidelity of all methods (Table~\ref{tab:matched-full}).

\noindent\textbf{Revisit consistency.} DARC has the largest revisit gain in this sweep ($+0.56$\,dB, against $+0.32$ for EasyCache, $+0.24$ for WorldCache, $+0.22$ for NaviCache and $-0.11$ for FlowCache). Revisit gains tend to grow as a method moves away from \textsc{Exact}: raising EasyCache's or WorldCache's threshold increases both, and so does loosening DARC's budget ($+0.36$ at $\varepsilon{=}0.003$, $+0.56$ at $0.012$).
Reduced fine detail, which makes frames agree more, could in principle contribute to revisit PSNR, so we tested it in two ways. First, on the full SANA-Bench at matched speed, DARC has the best paired PSNR, SSIM and LPIPS of all methods (Table~\ref{tab:matched-full}), on the benchmark on which Table~\ref{tab:h200-main-results} reports its largest revisit gain; a loss of detail would instead move it away from the reference. Second, we measured sharpness directly in ablation analysis runs on SANA-Bench (Table~\ref{tab:sharpness}). DARC keeps 97.4\% of the unaccelerated model's sharpness, and blurring the unaccelerated videos to DARC's sharpness accounts for less than 5\% of DARC's revisit gain. Its revisit consistency therefore does not come from lost detail. We continue to read revisit scores together with paired fidelity.

\begin{table}[t]
\centering
\caption{\textbf{Does DARC blur?} Sharpness: variance of the Laplacian of luminance (a standard focus measure), per video, relative to the unaccelerated model. Blur control: the unaccelerated output is blurred, video by video, to DARC's sharpness, and revisit PSNR is recomputed on the benchmark's frame pairs. From ablation analysis runs on SANA-Bench, separate from the evaluation runs of Tables~\ref{tab:h200-main-results} and~\ref{tab:matched-full}. 95\% bootstrap intervals over videos.}
\label{tab:sharpness}
\footnotesize
\begin{tabular}{@{}lc@{}}
\toprule
 & SANA-Bench \\
\midrule
Sharpness kept by DARC & 97.4\% [96.7, 98.1] \\
Revisit PSNR gain of DARC & $+0.20$\,dB [$+0.17$, $+0.24$] \\
Revisit PSNR gain from blur alone & $+0.009$\,dB [$+0.007$, $+0.011$] \\
\addlinespace[2pt]
\midrule
\multicolumn{2}{@{}l}{\emph{86 videos where DARC keeps $\geq$ 98\% of the sharpness}} \\
Revisit PSNR gain of DARC & $+0.16$\,dB \\
Revisit PSNR gain from blur alone & $+0.0005$\,dB \\
\bottomrule
\end{tabular}
\end{table}

\subsection{Comparison with WorldDynCache}
\label{app:worlddyncache}
WorldDynCache~\citep{chen2026worlddyncache} is among the methods closest to DARC. Its code has not been released, so we could not run it on our benchmarks. We instead evaluated DARC on Aether-5B~\citep{zhu2025aether} with WorldScore~\citep{duan2025worldscore}, in the configuration of the WorldDynCache paper, and compare with its published values (Table~\ref{tab:worlddyncache}). We tuned DARC to WorldDynCache's operating point: its share of model calls and its speedup over the unaccelerated Aether-5B, measured on our hardware. At this matched point, DARC is closer to the unaccelerated model on all three metrics. Both methods learn from the error observed at exact steps but use it differently: WorldDynCache calibrates a risk estimator and replaces the latent transition itself with a surrogate, whereas DARC predicts only the model output and keeps every native solver update.

\begin{table}[t]
\centering
\caption{\textbf{DARC on Aether-5B with WorldScore} ($480{\times}720$, 41 frames, 50 steps). PSNR, SSIM and LPIPS are measured against the unaccelerated Aether-5B output. Rows above the last rule are the values published by WorldDynCache~\citep{chen2026worlddyncache} for EasyCache~\citep{zhou2025less}, TeaCache~\citep{liu2025timestep}, DuCa~\citep{zou2024duca}, WorldCache~\citep{feng2026worldcache} and itself; the DARC row is our run at the same share of model calls. Ratio: share of model calls relative to the full model.}
\label{tab:worlddyncache}
\small
\setlength{\tabcolsep}{8pt}
\begin{tabular}{@{}lccccc@{}}
\toprule
Method & Ratio $\downarrow$ & Speedup $\uparrow$ & PSNR (dB) $\uparrow$ & SSIM $\uparrow$ & LPIPS $\downarrow$ \\
\midrule
EasyCache  & 0.671 & 1.49$\times$ & 22.84 & 0.720 & 0.186 \\
TeaCache   & 0.637 & 1.57$\times$ & 26.60 & 0.843 & 0.138 \\
DuCa       & 0.613 & 1.63$\times$ & 26.68 & 0.838 & 0.151 \\
WorldCache & 0.595 & 1.68$\times$ & 31.87 & 0.924 & 0.066 \\
WorldDynCache & 0.465 & 2.15$\times$ & 33.21 & 0.955 & 0.061 \\
\midrule
\rowcolor{DarcTableOurs}
DARC (matched ratio) & 0.465 & 2.15$\times$ & \textbf{35.10} & \textbf{0.966} & \textbf{0.035} \\
\bottomrule
\end{tabular}
\end{table}

\section{Statistical Reliability}
\label{app:stats}

\begin{table}[t]
\centering
\caption{\textbf{Uncertainty of SANA-Bench quality changes.} Mean change relative to \textsc{Exact} over the 160 videos, with paired-bootstrap 95\% confidence intervals (10{,}000 resamples). Revisit PSNR and LPIPS improve significantly for every method shown, and DARC's PSNR and SSIM gains are the largest, with intervals that do not overlap those of the other methods.
}
\label{tab:sanabench-ci}
\scriptsize
\resizebox{\textwidth}{!}{%
\begin{tabular}{@{}lcccc@{}}
\toprule
Method & $\Delta$CamMC$_{\rm rel}$ & $\Delta$Revisit PSNR (dB) & $\Delta$Revisit SSIM & $\Delta$Revisit LPIPS \\
\midrule
EasyCache  & $-0.013$ $[-0.039, +0.011]$ & $+0.05$ $[+0.04, +0.07]$ & $+0.0008$ $[-0.0001, +0.0016]$ & $-0.0012$ $[-0.0019, -0.0004]$ \\
WorldCache & $+0.010$ $[-0.034, +0.052]$ & $+0.19$ $[+0.15, +0.24]$ & $+0.0007$ $[-0.0015, +0.0029]$ & $-0.0033$ $[-0.0052, -0.0013]$ \\
FlowCache  & $-0.011$ $[-0.082, +0.050]$ & $+0.20$ $[+0.17, +0.23]$ & $+0.0023$ $[+0.0008, +0.0038]$ & $-0.0021$ $[-0.0036, -0.0005]$ \\
\midrule
\rowcolor{DarcTableOurs}
DARC       & $-0.020$ $[-0.123, +0.059]$ & $+0.44$ $[+0.37, +0.50]$ & $+0.0080$ $[+0.0046, +0.0111]$ & $-0.0053$ $[-0.0084, -0.0021]$ \\
\bottomrule
\end{tabular}
}
\end{table}

\noindent\textbf{Confidence intervals.} DARC's revisit gain over \textsc{Exact} is not noise: $+0.44$\,dB with a 95\% interval of $[+0.37, +0.50]$, above the interval of every other method in Table~\ref{tab:sanabench-ci}. As discussed in Sec.~\ref{app:pareto}, this establishes a benchmark-level effect, not its cause.

\noindent\textbf{Scope.} Confidence intervals are available for SANA-Bench only; the other benchmarks in Table~\ref{tab:h200-main-results} report point estimates. FVD estimated from 36 (Sekai) or 100 (DROID-100) videos has high sampling variance, so we do not rank methods by FVD differences of a few percent.

\noindent\textbf{Evaluation subsets for cross-hardware results.} The efficiency measurements of Table~\ref{tab:cross-hardware-efficiency} use a fixed subset of 50 samples per benchmark, model and device, and every method, including \textsc{Exact}, runs on exactly the same subset. Speedups and energy savings are therefore computed on identical workloads within each device.

\section{Routing-Signal Alignment}
\label{app:routing}

\begin{figure}[t]
    \centering
    \includegraphics[width=\linewidth]{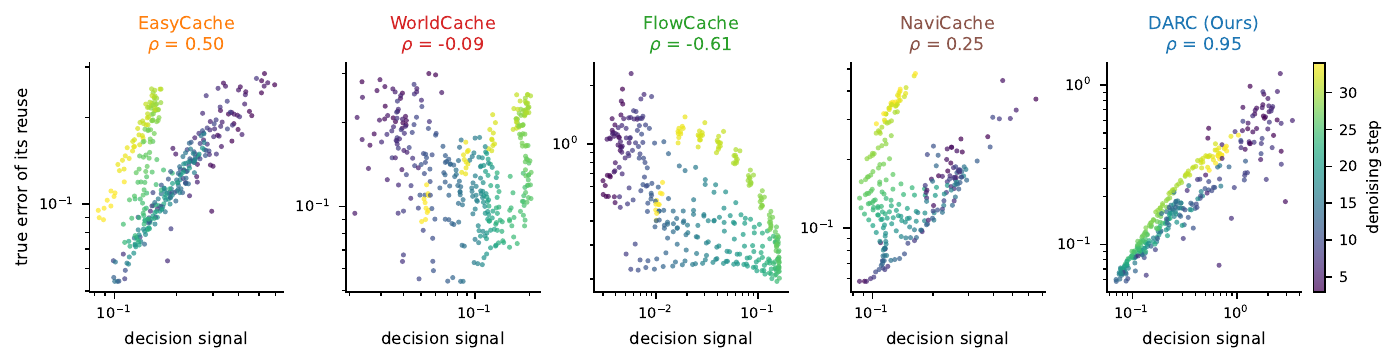}
    \caption{\textbf{Alignment between routing signals and each method's own reuse error (Cosmos-Predict2.5-2B, 10 prompts).} Fully evaluated observers for EasyCache, WorldCache, FlowCache, NaviCache and DARC pair each method's routing signal, available before evaluation, with the error of the output that the method would have reused or predicted, measured against a fresh output at the same reached state. Color denotes the denoising node; each panel pools about 320-350 node-prompt observations, and $\rho$ is the pooled Spearman correlation. Table~\ref{tab:routing-within-step} repeats the analysis under a common target.}
    \label{fig:signal_vs_true_error}
\end{figure}

Fig.~\ref{fig:signal_vs_true_error} correlates each method's routing signal with the error of that method's own reuse decisions. It is the quantity each signal is designed to predict. This is the analysis behind the main-paper value $\rho{=}0.95$. Pooled correlations of this kind have three weaknesses: a shared trend across denoising steps can inflate them, each method is scored against a different target, and DARC's signal is built from past errors of the same kind of forecast it is scored against. We therefore add a passive observer on SANA-WM that evaluates every node exactly and scores all routing signals against one common target, the same-state error of the complete-output forecast (6 SANA-Bench videos, 282 node observations).

\begin{table}[h]
\centering\scriptsize
\caption{\textbf{Routing alignment under a common target} (SANA-WM observer, 6 videos, 282 node observations). Within-step $\rho$ uses ranks normalized within each node. Step-partialled $\rho$ correlates rank residuals after regressing both ranks on the node index.}
\label{tab:routing-within-step}
\begin{tabular}{@{}lccc@{}}
\toprule
Routing signal & Pooled $\rho$ & Step-partialled $\rho$ & Within-step $\rho$ \\
\midrule
DARC       & $+0.61$ & $+0.88$ & $+0.68$ \\
EasyCache  & $+0.36$ & $+0.35$ & $+0.34$ \\
WorldCache & $+0.03$ & $+0.10$ & $-0.00$ \\
FlowCache  & $-0.09$ & $+0.19$ & $+0.10$ \\
\bottomrule
\end{tabular}
\end{table}

Under the common target, DARC's pooled correlation is $0.61$, which we regard as the conservative estimate. The denoising step alone is only weakly related to the target (Spearman $-0.19$), and after the step trend is removed, DARC's signal remains strongly aligned (step-partialled $\rho{=}0.88$, within-step $\rho{=}0.68$), EasyCache's remains moderate ($0.35$, $0.34$), and WorldCache's and FlowCache's stay near zero (Table~\ref{tab:routing-within-step}). The ordering of Fig.~\ref{fig:signal_vs_true_error} is therefore preserved under a shared target and within individual steps. However, two caveats still remain. The common target is the error that a complete-output cache must control, so it naturally suits a signal built around it, which is why we report it alongside, rather than instead of, the own-error analysis. In addition, both analyses measure local same-state error, not the final deviation of the video from \textsc{Exact}.

\section{Additional Ablations}
\label{app:ablations}

\subsection{Set-up}
\label{app:abl-setup}
Unless stated otherwise, the ablations use five SANA-Bench scenes on H200, the ablation default ($\varepsilon=0.006$ and $m=5$, i.e.\ 21.6 of 60 fresh Stage-1 evaluations) and the three-call exact refiner. They report paired PSNR/SSIM/LPIPS to the \textsc{Exact} output of the same scene, and a VBench quality score on the same five scenes. Speedups are Stage-1 ratios against \textsc{Exact} measured in the same run. We do not compare absolute times with Table~\ref{tab:h200-main-results}. Differences carry paired-bootstrap 95\% intervals over the five scenes, which indicate the direction of an effect rather than its precise size.

\subsection{Sensitivity and safeguards}

\begin{table}[t]\centering\small
\caption{\textbf{Sensitivity and safeguards (five scenes).} One setting is changed at a time from the ablation default ($\varepsilon{=}0.006$, $m{=}5$). Speedup is Stage-1; PSNR and LPIPS are paired to \textsc{Exact}.}
\label{tab:abl-sensitivity}
\resizebox{\textwidth}{!}{%
\begin{tabular}{lcccccc}
\toprule
Variant & Fresh NFE & Speedup & VBench $\uparrow$ & PSNR $\uparrow$ & LPIPS $\downarrow$ & $\Delta$LPIPS vs.\ default [95\% CI] \\
\midrule
$\varepsilon=0.003$ & 28.4 & 2.11$\times$ & 79.74 & 23.70 & 0.1289 & $-0.0386$ [$-0.0695, -0.0136$] \\
$\varepsilon=0.006$ (default) & 21.6 & 2.77$\times$ & 79.53 & 22.18 & 0.1675 & - \\
$\varepsilon=0.009$ & 19.4 & 3.08$\times$ & 79.47 & 21.90 & 0.1736 & $+0.0061$ [$+0.0009, +0.0143$] \\
$\varepsilon=0.012$ & 18.2 & 3.28$\times$ & 79.38 & 21.46 & 0.1830 & $+0.0155$ [$+0.0018, +0.0336$] \\
\midrule
$m=2$ & 34.0 & 1.76$\times$ & 79.77 & 26.83 & 0.0827 & $-0.0848$ [$-0.1050, -0.0615$] \\
$m=3$ & 26.2 & 2.28$\times$ & 79.60 & 23.47 & 0.1352 & $-0.0323$ [$-0.0503, -0.0116$] \\
$m=5$ (default) & 21.6 & 2.77$\times$ & 79.53 & 22.18 & 0.1675 & - \\
$m=7$ & 21.0 & 2.84$\times$ & 79.54 & 21.53 & 0.1850 & $+0.0175$ [$+0.0027, +0.0326$] \\
$m=\infty$ & 21.0 & 2.84$\times$ & 79.56 & 21.17 & 0.1940 & $+0.0265$ [$+0.0027, +0.0555$] \\
\midrule
$p=2048$ & 21.4 & 2.79$\times$ & 79.54 & 22.24 & 0.1667 & $-0.0008$ [$-0.0020, +0.0004$] \\
$p=8192$ (default) & 21.6 & 2.77$\times$ & 79.53 & 22.18 & 0.1675 & - \\
$p=32768$ & 21.6 & 2.77$\times$ & 79.55 & 22.16 & 0.1681 & $+0.0006$ [$+0.0000, +0.0012$] \\
\midrule
remove $r_{\rm ch}$ & 20.4 & 2.93$\times$ & 79.44 & 21.71 & 0.1764 & $+0.0089$ [$+0.0003, +0.0180$] \\
remove $r_{\rm ch}$ and $q_k$ & 20.4 & 2.93$\times$ & 79.45 & 21.49 & 0.1812 & $+0.0137$ [$+0.0003, +0.0319$] \\
keep both & 21.6 & 2.77$\times$ & 79.53 & 22.18 & 0.1675 & - \\
\bottomrule
\end{tabular}}
\end{table}

\noindent\textbf{The budget and the span cap set the operating point.} Both move the operating point monotonically, as tightening either buys fidelity with fresh evaluations, and loosening either buys speed (Table~\ref{tab:abl-sensitivity}). The span cap is the stronger of the two (paired LPIPS 0.083 at $m{=}2$ and 0.194 at $m{=}\infty$). Fresh NFE saturates as the budget grows (28.4, 21.6, 19.4 and 18.2 for $\varepsilon{=}0.003$ to $0.012$) because the span cap and the protected calls bound the skip pattern, so larger budgets buy little additional speed.

\noindent\textbf{The cap and the exposure score are complementary.} At $m{=}7$ and $m{=}\infty$, DARC makes the same 21.0 fresh evaluations, yet the cap lowers LPIPS by $0.009$. It does not add more computation, but instead it moves fresh evaluations into long transported stretches that the exposure score alone would let continue. The exposure score is therefore not sufficient on its own, and the cap bounds how long any prediction runs without measured feedback.

\noindent\textbf{Components with little or no effect.} The signature length $p$ changes LPIPS by less than $0.001$. Of the two geometry terms in the exposure score, removing the chord residual saves 1.2 fresh evaluations and costs $+0.009$ LPIPS, a trade-off similar to raising the budget from 0.006 to 0.009 (2.2 fewer evaluations, $+0.006$). Both terms can only add fresh evaluations, never remove them, so we keep them as inexpensive safeguards.

\subsection{Operating regimes}
\begin{table}[t]\centering\small
\caption{\textbf{Operating regimes (five scenes).} Each row is compared with \textsc{Exact} \textit{at the same setting}. At 4 and 8 sampler steps, DARC evaluates every node fresh and returns \textsc{Exact}'s output. Lower block: the 60-step controller on videos of increasing length. SANA-WM denoises all frames of a video jointly, so these rows are video lengths, not autoregressive steps.}
\label{tab:abl-regimes}
\begin{tabular}{lcccc}
\toprule
Setting & Fresh NFE & Speedup & SSIM $\uparrow$ & LPIPS $\downarrow$ \\
\midrule
4 steps & 4.0 & 1.00$\times$ & 1.0000 & 0.0000 \\
8 steps & 8.0 & 1.00$\times$ & 1.0000 & 0.0000 \\
12 steps & 11.4 & 1.05$\times$ & 0.9557 & 0.0399 \\
36 steps & 18.0 & 1.99$\times$ & 0.8225 & 0.1573 \\
60 steps (default) & 21.6 & 2.77$\times$ & 0.7798 & 0.1675 \\
\midrule
121 frames (7.5\,s) & 21.6 & 2.68$\times$ & 0.9126 & 0.0535 \\
241 frames (15\,s) & 21.6 & 2.73$\times$ & 0.8245 & 0.1129 \\
481 frames (30\,s) & 21.6 & 2.76$\times$ & 0.8449 & 0.1105 \\
961 frames (60\,s, default) & 21.6 & 2.77$\times$ & 0.7798 & 0.1675 \\
\bottomrule
\end{tabular}
\end{table}

\noindent\textbf{Sampler length.} DARC's benefit grows with the number of native nodes (Table~\ref{tab:abl-regimes}): $1.05\times$ at 12 steps, $1.99\times$ at 36 and $2.77\times$ at 60. At 4 and 8 steps, the protected calls (two bootstrap anchors, the calibration call, and the terminal call) take up half or all of the trajectory, and no remaining node passes the transport rule, so DARC returns \textsc{Exact}'s output with no speedup and no quality loss. Sec.~\ref{app:fewstep} analyses this regime.

\noindent\textbf{Video length.} SANA-WM denoises all frames of a video jointly, so the lower block of Table~\ref{tab:abl-regimes} varies the length of the video, not the number of autoregressive steps. The speedup is stable across lengths ($2.68$-$2.77\times$), while paired fidelity to \textsc{Exact} decreases with length (LPIPS $0.054$ at 121 frames and $0.168$ at 961), because a longer video gives the accelerated and the unaccelerated trajectory more room to separate. On long videos, paired fidelity therefore measures trajectory divergence as well as per-step caching error. Sec.~\ref{app:long-rollouts} follows this deviation along the rollout, including autoregressive generation.

\subsection{Sensitivity across model families}
\label{app:abl-models}
Table~\ref{tab:abl-sensitivity} studies the budget and the span cap on SANA-WM. Table~\ref{tab:abl-sensitivity-models} repeats this study on three model families and extends it to every term of the exposure score, changing one parameter at a time from the shared configuration of Sec.~\ref{app:hparams}.

\begin{table}[t]
\centering
\caption{\textbf{Sensitivity of DARC across model families, one parameter changed at a time.} All other settings follow the shared configuration of Sec.~\ref{app:hparams} ($m{=}10$, unit weights, $q_{\max}{=}1$). $\varepsilon$ is given as a multiple of each model's default. Calls: share of native model calls that are evaluated fresh. Speed: relative to the unaccelerated model. PSNR: paired to the unaccelerated model (dB). Five samples per model.}
\label{tab:abl-sensitivity-models}
\footnotesize
\setlength{\tabcolsep}{2.5pt}
\begin{tabular}{@{}llrrr@{\hskip 12pt}rrr@{\hskip 12pt}rrr@{}}
\toprule
 & & \multicolumn{3}{c}{\makecell{SANA-WM\\(VBench-I2V)}} & \multicolumn{3}{c}{\makecell{MiniWorld\\(DROID)}} & \multicolumn{3}{c}{\makecell{Astra\\(Sekai)}} \\
\cmidrule(l{3pt}r{3pt}){3-5}\cmidrule(l{3pt}r{3pt}){6-8}\cmidrule(l{3pt}r{3pt}){9-11}
Parameter & Value & Calls $\downarrow$ & Speed $\uparrow$ & PSNR $\uparrow$ & Calls $\downarrow$ & Speed $\uparrow$ & PSNR $\uparrow$ & Calls $\downarrow$ & Speed $\uparrow$ & PSNR $\uparrow$ \\
\midrule
$\varepsilon$ & $\times$1/8 & 68\% & 1.48$\times$ & 36.31 & 65\% & 1.54$\times$ & 44.18 & 74\% & 1.31$\times$ & 42.75 \\
 & $\times$1/4 & 47\% & 2.03$\times$ & 34.65 & 62\% & 1.63$\times$ & 43.03 & 57\% & 1.60$\times$ & 35.38 \\
 & $\times$1 (default) & 24\% & 3.30$\times$ & 29.73 & 43\% & 2.25$\times$ & 39.37 & 33\% & 2.43$\times$ & 33.97 \\
 & $\times$4 & 16\% & 4.33$\times$ & 27.07 & 37\% & 2.47$\times$ & 39.17 & 19\% & 3.46$\times$ & 28.35 \\
 & $\times$16 & 15\% & 4.39$\times$ & 26.21 & 35\% & 2.56$\times$ & 38.69 & 16\% & 3.85$\times$ & 26.54 \\
\addlinespace[2pt]
$m$ & 3 & 39\% & 2.31$\times$ & 30.45 & 60\% & 1.64$\times$ & 42.83 & 41\% & 2.09$\times$ & 35.33 \\
 & 5 & 28\% & 2.95$\times$ & 30.07 & 43\% & 2.25$\times$ & 39.37 & 34\% & 2.42$\times$ & 34.13 \\
  & 10 (default) & 24\% & 3.30$\times$ & 29.73 & 43\% & 2.25$\times$ & 39.37 & 33\% & 2.43$\times$ & 33.97 \\
 & 20 & 24\% & 3.32$\times$ & 29.75 & 43\% & 2.25$\times$ & 39.37 & 33\% & 2.43$\times$ & 33.97 \\
 & none & 24\% & 3.39$\times$ & 29.75 & 43\% & 2.25$\times$ & 39.37 & 33\% & 2.42$\times$ & 33.97 \\
\addlinespace[2pt]
$w_{\beta q}$ & 0 & 24\% & 3.44$\times$ & 29.73 & 43\% & 2.25$\times$ & 39.37 & 29\% & 2.62$\times$ & 33.16 \\
 & 0.25 & 24\% & 3.42$\times$ & 29.73 & 43\% & 2.25$\times$ & 39.37 & 29\% & 2.66$\times$ & 33.15 \\
 & 4 & 24\% & 3.30$\times$ & 29.73 & 44\% & 2.23$\times$ & 39.44 & 48\% & 1.84$\times$ & 34.87 \\
 & 16 & 24\% & 3.42$\times$ & 30.61 & 57\% & 1.76$\times$ & 42.57 & 60\% & 1.56$\times$ & 35.12 \\
\addlinespace[2pt]
$w_{\mathrm{ch}}$ & 0 & 21\% & 3.52$\times$ & 28.95 & 42\% & 2.28$\times$ & 39.49 & 32\% & 2.53$\times$ & 32.39 \\
 & 0.25 & 22\% & 3.47$\times$ & 28.94 & 43\% & 2.27$\times$ & 39.51 & 33\% & 2.48$\times$ & 31.89 \\
 & 4 & 30\% & 2.86$\times$ & 31.76 & 51\% & 1.93$\times$ & 40.59 & 37\% & 2.24$\times$ & 33.99 \\
 & 16 & 46\% & 2.12$\times$ & 34.87 & 62\% & 1.62$\times$ & 43.52 & 47\% & 1.87$\times$ & 35.10 \\
\addlinespace[2pt]
$w_q$ & 0 & 23\% & 3.38$\times$ & 29.69 & 43\% & 2.26$\times$ & 39.42 & 32\% & 2.48$\times$ & 33.46 \\
 & 0.25 & 23\% & 3.39$\times$ & 29.70 & 43\% & 2.26$\times$ & 39.42 & 33\% & 2.47$\times$ & 33.52 \\
 & 4 & 25\% & 3.27$\times$ & 30.79 & 44\% & 2.22$\times$ & 39.56 & 36\% & 2.29$\times$ & 34.59 \\
 & 16 & 29\% & 2.97$\times$ & 30.38 & 53\% & 1.88$\times$ & 40.47 & 43\% & 2.03$\times$ & 34.65 \\
\addlinespace[2pt]
$q_{\max}$ & 0.25 & 24\% & 3.36$\times$ & 29.73 & 43\% & 2.25$\times$ & 39.37 & 33\% & 2.43$\times$ & 33.97 \\
 & 0.5 & 24\% & 3.35$\times$ & 29.73 & 43\% & 2.25$\times$ & 39.37 & 33\% & 2.42$\times$ & 33.97 \\
  & 1 (default) & 24\% & 3.30$\times$ & 29.73 & 43\% & 2.25$\times$ & 39.37 & 33\% & 2.43$\times$ & 33.97 \\
 & none & 24\% & 3.48$\times$ & 29.73 & 43\% & 2.25$\times$ & 39.37 & 33\% & 2.43$\times$ & 33.97 \\
\bottomrule
\end{tabular}
\end{table}

\noindent\textbf{The budget behaves predictably at both extremes.} As $\varepsilon$ decreases, DARC evaluates more steps and approaches the unaccelerated model (36-44\,dB at one eighth of the default). As $\varepsilon$ increases, the speed rises and then levels off, because the protected calls and the span cap bound how many calls can be skipped. DARC therefore degrades gradually rather than collapsing, even at sixteen times the default budget.

\noindent\textbf{The span cap and $q_{\max}$ need no tuning.} Consistent with Table~\ref{tab:abl-sensitivity}, a small span cap is active and trades calls for fidelity. From $m{=}10$ on, the exposure score ends nearly every span before the cap is reached, so loosening the cap or removing it leaves calls and fidelity essentially unchanged on all three models. The same holds for $q_{\max}$.

\noindent\textbf{The weights act consistently.} Each weight shifts the operating point in the same direction as the budget: a larger weight never leads to fewer calls, and a smaller one never to more. Across a 64-fold range of values, and with each term removed, no setting causes a failure.

\noindent\textbf{$T_{\mathrm{norm}}$ is not a separate parameter.} It only rescales the quantity that is compared with $\varepsilon$ (Eq.~(\ref{eq:projected_risk})), so changing it is equivalent to changing $\varepsilon$, which the budget rows cover.

Together, these results show that one shared configuration transfers across model families and that adapting DARC to a new model amounts to choosing $\varepsilon$ for the desired speed.

\subsection{Robustness to forecast error}
\label{app:abl-forecast}
The exposure score is a control signal, not a certified bound (Sec.~\ref{app:limitations}), so DARC relies on three safeguards to limit a wrong forecast. The span cap allows at most $m-1$ consecutive predicted steps. Every fresh call measures the error of the forecast that it replaces, and a large error shortens the next span. The first two steps, the first calibration step and the final step are always evaluated fresh, and no state is carried between trajectories.

\noindent\textbf{The measured error acts as a fallback.} Over 2{,}109 fresh calls on SANA-Bench, a larger measured error is followed by a shorter span. After the largest 10\% of measured errors, the next fresh call comes 1.4 steps later on average, so nearly every step is evaluated, whereas after a below-median error it comes 6.0 steps later.

\noindent\textbf{A weaker predictor.} To test the controller when its predictor is less accurate, we replaced DARC's forecast with raw extrapolation, without the calibrated blend, and left the controller unchanged (Table~\ref{tab:abl-forecast-robustness}). Where the raw forecast is less accurate, DARC responds with more fresh calls (up to 43\%, 55\% and 41\% of the steps on the three models), PSNR stays within 4\,dB of the default, and no run diverges.

\begin{table}[t]
\centering
\caption{\textbf{DARC with a weaker forecast.} Share of fresh model calls ($\downarrow$) / paired PSNR in dB ($\uparrow$) when the calibrated blend is replaced by raw extrapolation through two or three anchors, with the controller unchanged. Same settings and samples as Table~\ref{tab:abl-sensitivity-models}.}
\label{tab:abl-forecast-robustness}
\small
\begin{tabular}{@{}lccc@{}}
\toprule
Forecast (calls $\downarrow$ / PSNR in dB $\uparrow$) & SANA-WM & MiniWorld & Astra \\
\midrule
DARC & 24\% / 29.73 & 43\% / 39.37 & 33\% / 33.97 \\
Raw two-anchor extrapolation & 31\% / 28.92 & 46\% / 38.01 & 33\% / 33.37 \\
Raw three-anchor extrapolation & 43\% / 31.29 & 55\% / 35.38 & 41\% / 31.91 \\
\bottomrule
\end{tabular}
\end{table}

\subsection{Higher-order predictors}
\label{app:abl-order}
DARC extrapolates through its two most recent anchors. To test whether more anchors help, we replaced this extrapolation with a polynomial through the latest three or four fresh outputs and kept the calibrated blend and the controller unchanged (Table~\ref{tab:abl-higher-order}). To compare predictors fairly, each variant is compared with the default at the same number of model calls.

\begin{table}[t]
\centering
\caption{\textbf{Higher-order predictors inside DARC.} DARC at its matched-speed setting on each model, evaluated on an ablation subset. Default: two anchors with the calibrated blend. Three and four anchors: polynomial extrapolation through the latest three or four fresh outputs replaces the two-anchor extrapolation inside the calibrated blend; the controller is unchanged. Calls: share of native model calls. PSNR: paired to the unaccelerated model (dB). $\Delta$: paired PSNR difference to the default at the same number of calls (per video, the default's PSNR is interpolated over its budgets), with 95\% CI; bold when the CI excludes zero.}
\label{tab:abl-higher-order}
\footnotesize
\setlength{\tabcolsep}{4pt}
\begin{tabular}{@{}llrrrl@{}}
\toprule
Model (benchmark) & Predictor & Calls $\downarrow$ & Speed $\uparrow$ & PSNR $\uparrow$ & $\Delta$ $\uparrow$ [95\% CI] \\
\midrule
SANA-WM (VBench-I2V) & Default (two anchors) & 23\% & 3.16$\times$ & 27.47 & ref. \\
 & Three anchors & 23\% & 3.09$\times$ & 27.27 & $\mathbf{-0.21}$ [$-0.42$, $-0.01$] \\
 & Four anchors & 24\% & 3.22$\times$ & 27.09 & $\mathbf{-0.39}$ [$-0.83$, $-0.004$] \\
\addlinespace[3pt]
MiniWorld (DROID) & Default (two anchors) & 42\% & 2.29$\times$ & 39.92 & ref. \\
 & Three anchors & 43\% & 2.27$\times$ & 39.88 & $-0.07$ [$-0.18$, $+0.05$] \\
 & Four anchors & 43\% & 2.27$\times$ & 39.94 & $-0.02$ [$-0.13$, $+0.11$] \\
\addlinespace[3pt]
Astra (Sekai) & Default (two anchors) & 32\% & 2.48$\times$ & 32.33 & ref. \\
 & Three anchors & 29\% & 2.70$\times$ & 31.36 & $+0.33$ [$-0.25$, $+0.94$] \\
 & Four anchors & 29\% & 2.69$\times$ & 30.78 & $-0.31$ [$-0.83$, $+0.26$] \\
\bottomrule
\end{tabular}
\end{table}

\noindent\textbf{More anchors do not improve quality.} No higher-order variant yields a significant gain on any model. On SANA-WM, both variants are significantly worse than the default. On MiniWorld, they are statistically indistinguishable from it, and on Astra the differences are mixed and not significant.

\noindent\textbf{Recency matters more than order.} DARC evaluates only a fraction of the steps fresh, so the third and fourth anchors lie several steps further back, where the model output has already changed considerably. Fitting a higher-order curve through these older outputs adds curvature that no longer reflects the current trajectory and amplifies its errors. The same effect appears without the calibrated blend: raw three-anchor extrapolation needs more fresh calls than raw two-anchor extrapolation on all three models (Table~\ref{tab:abl-forecast-robustness}). The most informative signal is therefore the most recent measurement, which DARC already uses through calibration. A learned predictor would require training for each model, which DARC is designed to avoid; its adaptive component is the calibrated blend, which is fitted online from the errors measured at fresh calls.

\subsection{Long rollouts}
\label{app:long-rollouts}
Any cache alters the sampling trajectory, so its deviation from the unaccelerated model can grow along a rollout. We examine this in two ways, with every method at its matched-speed setting (Sec.~\ref{app:matched-full}).

\noindent\textbf{Start and end of the video.} Table~\ref{tab:rollout-error} compares the deviation at the start and at the end of each video, on 60-second SANA-WM videos and on autoregressive generation with MiniWorld and Astra. The deviation grows along the rollout for every method, as expected once a cache alters the trajectory. DARC has the lowest deviation at both ends on all three models, and also the smallest increase from start to end.

\begin{table}[t]
\centering
\caption{\textbf{Deviation from the unaccelerated model along the rollout.} Paired LPIPS ($\downarrow$) to the unaccelerated output at the start and at the end of each video, with every method at its matched-speed setting (Table~\ref{tab:matched-full}). MiniWorld and Astra generate autoregressively (AR). The lowest value in each column is in \textbf{bold}.}
\label{tab:rollout-error}
\footnotesize
\setlength{\tabcolsep}{6pt}
\begin{tabular}{@{}lcccccc@{}}
\toprule
 & \multicolumn{2}{c}{SANA-Bench (60\,s)} & \multicolumn{2}{c}{MiniWorld (253 frames, AR)} & \multicolumn{2}{c}{Astra (3 AR windows)} \\
\cmidrule(lr){2-3}\cmidrule(lr){4-5}\cmidrule(l){6-7}
Method & first 7.5\,s $\downarrow$ & last 7.5\,s $\downarrow$ & first 1/8 $\downarrow$ & last 1/8 $\downarrow$ & window 1 $\downarrow$ & window 3 $\downarrow$ \\
\midrule
EasyCache & 0.111 & 0.164 & 0.0037 & 0.0160 & 0.072 & 0.223 \\
WorldCache & 0.162 & 0.240 & 0.0008 & 0.0074 & 0.081 & 0.260 \\
FlowCache & 0.266 & 0.373 & 0.0059 & 0.0731 & 0.309 & 0.668 \\
NaviCache & 0.098 & 0.134 & 0.0034 & 0.0171 & 0.073 & 0.240 \\
RACER & 0.094 & 0.136 & 0.0009 & 0.0149 & 0.070 & 0.235 \\
\midrule
\rowcolor{DarcTableOurs}
DARC (Ours) & \textbf{0.090} & \textbf{0.119} & \textbf{0.0003} & \textbf{0.0056} & \textbf{0.041} & \textbf{0.171} \\
\bottomrule
\end{tabular}
\end{table}

\noindent\textbf{Longer autoregressive rollouts.} We extended the MiniWorld rollouts on DROID to 509 and 1{,}021 frames (64 and 128 autoregressive chunks; 15 and 5 clips), two and four times the length used in Table~\ref{tab:h200-main-results}, for EasyCache, WorldCache, RACER and DARC (Table~\ref{tab:long-rollouts}). Fidelity decreases smoothly with length, with no sudden breakdown for any method. DARC has the highest PSNR in every stretch of both rollouts. WorldCache stays close to it, within 0.6\,dB at 509 frames and level on LPIPS at 1{,}021 frames, while RACER and EasyCache fall further behind. Within the longest horizon that we tested, we observe no catastrophic accumulation of error.

\begin{table}[t]
\centering
\caption{\textbf{Long autoregressive rollouts (MiniWorld-1B, DROID).} Paired PSNR (dB) to the unaccelerated model's rollout of the same clip and seed, averaged over the frames of each stretch of the rollout (four stretches of equal length; the time is the end of the stretch at 15\,fps). Each method runs at its matched-speed setting (Table~\ref{tab:matched-full}). LPIPS: paired, last stretch. The best value in each column is in \textbf{bold}.}
\label{tab:long-rollouts}
\footnotesize
\setlength{\tabcolsep}{9pt}
\begin{tabular}{@{}lrrrrr@{}}
\toprule
\multicolumn{6}{@{}l}{\emph{509 frames (34 s, 64 autoregressive chunks), 15 clips}} \\
Method & to 8 s $\uparrow$ & to 17 s $\uparrow$ & to 25 s $\uparrow$ & to 34 s $\uparrow$ & LPIPS $\downarrow$ \\
\midrule
EasyCache  & 35.09 & 30.91 & 28.39 & 26.33 & 0.0363 \\
WorldCache & 42.50 & 38.42 & 36.68 & 34.14 & 0.0103 \\
RACER      & 40.80 & 36.77 & 34.77 & 31.09 & 0.0145 \\
\midrule
\rowcolor{DarcTableOurs}
DARC (Ours)      & \textbf{42.59} & \textbf{38.51} & \textbf{36.90} & \textbf{34.68} & \textbf{0.0092} \\
\midrule
\multicolumn{6}{@{}l}{\emph{1021 frames (68 s, 128 autoregressive chunks), 5 clips}} \\
Method & to 17 s $\uparrow$ & to 34 s $\uparrow$ & to 51 s $\uparrow$ & to 68 s $\uparrow$ & LPIPS $\downarrow$ \\
\midrule
EasyCache  & 33.29 & 27.95 & 24.33 & 22.17 & 0.0880 \\
WorldCache & 41.15 & 37.08 & 33.12 & 30.21 & 0.0153 \\
RACER      & 39.34 & 34.35 & 30.65 & 29.03 & 0.0218 \\
\midrule
\rowcolor{DarcTableOurs}
DARC (Ours)      & \textbf{42.44} & \textbf{37.30} & \textbf{33.46} & \textbf{31.39} & \textbf{0.0151} \\
\bottomrule
\end{tabular}
\end{table}

\section{Few-Step and Distilled Samplers}
\label{app:fewstep}
Step distillation is a common way to deploy world models on constrained hardware: a distilled checkpoint replaces a long denoising chain with a handful of steps. This section asks what DARC contributes in that regime. We first show that DARC, by design, stops acting on very short samplers, then locate the work that a four-step streaming pipeline still repeats, and finally evaluate a training-free companion that applies DARC's principles to that work.

\noindent\textbf{DARC's boundary: protected calls leave nothing to transport.} DARC reserves fresh evaluations for three purposes: \textit{(i)} two anchors that bootstrap its predictor, \textit{(ii)} a calibration call that measures the first pre-call forecast defect, and \textit{(iii)} the terminal node. These protected calls are a fixed cost per trajectory, so the part of the trajectory that DARC can transport shrinks as the sampler gets shorter. With $N_{\mathrm{fresh}}(K)$ the evaluations DARC makes on a $K$-step sampler, the realized transport opportunity $\eta_K = 1 - N_{\mathrm{fresh}}(K)/K$ falls from 64\% at $K{=}60$ and 50\% at $K{=}36$ to 5\% at $K{=}12$ and exactly 0\% at $K{=}8$ and $K{=}4$ (Table~\ref{tab:abl-regimes}). On the official distilled four-step SANA-WM checkpoint, DARC therefore evaluates the model at every node and returns the exact solver's output. In a 60-second evaluation, it made all 160 of 160 Stage-1 evaluations. Thus, transporting within a four-call trajectory would require skipping a bootstrap anchor or the terminal call, that is, predicting without measured feedback, and DARC's contract is to fall back to \textsc{Exact} rather than guess.

\noindent\textbf{Where a four-step pipeline still repeats work.} In streaming SANA-WM, every chunk passes through three stages: four Stage-1 evaluations, a refiner with three exact calls per block, and a clean-history forward that writes the causal K/V cache for the next chunk. Once Stage-1 has only four steps, the refiner and the history forward account for much of the runtime, so reducing Stage-1 evaluations alone is Amdahl-limited: halving them yields only $1.15\times$ end-to-end (Table~\ref{tab:fewstep_thor}). The remaining redundancy lies between neighboring evaluations on a chunk's Stage-1 grid and between successive refiner calls.

\subsection{\fewstep{}: DARC's principles on the chunk and refiner axes}
We therefore keep DARC unchanged for multi-step samplers and, when the native sampler is too short for it to act, we can opt for a training-free companion, \fewstep{}, with two parts: ACE-2 for Stage-1 and AERO-CB for the refiner. Both follow the three principles of DARC: \textit{(i)} predict an evaluation from fresh ones rather than recomputing it, \textit{(ii)} bound the prediction with an explicit error measure, and \textit{(iii)} fall back to an exact evaluation whenever that bound is exceeded. \fewstep{} is not a distilled DARC and does not use DARC's denoising-axis transport rule. It applies the same $predict \rightarrow bound \rightarrow fall-back$ loop, where a four-step pipeline still repeats work.

\noindent\textbf{ACE-2: bounded Stage-1 prediction on the native four-step grid.} The distilled sampler visits four timesteps, $t = 1000 \to 960 \to 889 \to 727$, before producing the clean output at $t{=}0$. ACE-2 evaluates the model at only two of them, $t{=}1000$ and $t{=}889$, predicts the model output at the other two, and still runs every Euler update of the solver. At $t{=}960$ only one fresh output exists, so ACE-2 reuses it unchanged (a zero-order hold). At $t{=}727$ two fresh outputs exist, so ACE-2 extends the change between them (a secant) but limits how far this extrapolation may move:
\begin{equation}
\begin{aligned}
  \widehat v_{727} &= v_{889} + s\,\Delta v, \qquad
  \Delta v = \tfrac{889-727}{1000-889}\,(v_{889}-v_{1000}) \approx 1.46\,(v_{889}-v_{1000}),\\
  s &= \min\!\Big(1,\ \tfrac{\kappa}{\operatorname{RMS}(\Delta v)+\epsilon}\Big).
\end{aligned}
\label{eq:ace_secant}
\end{equation}
Here $\Delta v$ is the change predicted by the secant, which is obtained by scaling the change between the two fresh outputs by the ratio of the timestep gaps, and $s$ shrinks that change whenever its size exceeds a trust radius $\kappa$:
\begin{equation}
  \kappa = \frac{(0.12 + 0.13\,c_{\mathrm{cam}})\,\operatorname{RMS}(v_{889})}{1 + 2\,\delta_x}.
  \label{eq:ace_trust}
\end{equation}
In words, the prediction may move by at most 12–25\% of the magnitude of the last fresh output. It is allowed the full 25\% only when the camera is steady: $c_{\mathrm{cam}} = \operatorname{clip}(1 - r_c/0.85,\,0,\,1)$ equals 1 for a static camera and falls to 0 as the chunk's normalised camera-motion score $r_c$ approaches the threshold 0.85. The radius shrinks further when the latent has already moved far from the last anchor, measured by $\delta_x = \operatorname{RMS}(x_{727}-x_{889})/(\operatorname{RMS}(x_{889})+\epsilon)$. Now, three cases always stay exact: \textit{(i)} the first chunk, which has no history to predict from, \textit{(ii)} chunks whose camera motion exceeds the threshold ($r_c > 0.85$), and \textit{(iii)} the clean-history forward of every chunk. A 40-chunk video therefore needs four fresh Stage-1 evaluations for its first chunk and two for each of the other 39, i.e.\ $(4 + 39\cdot 2)/40 = 2.05$ per chunk on average.

\noindent\textbf{AERO-CB: online refiner completion under a causal budget.} The refiner makes three exact calls per block, and the third output is largely predictable from the first two. A wrong prediction, however, does not stay local as it is written into the K/V history that every later chunk reads. AERO-CB therefore predicts the third call only while the accumulated prediction error stays within a causal budget and otherwise runs the refiner exactly.

\textbf{\textit{What is predicted?}} AERO-CB predicts the third output $p^{(2)}_b$ of block $b$ as the second output plus a learned correction:
\begin{equation}
  \widehat p^{(2)}_b = p^{(1)}_b + \phi_b\,\theta, \qquad
  \phi_b = \big[\,p^{(1)}_b - p^{(0)}_b,\ \ z_b - p^{(1)}_b,\ \ a^{(2)}_b - p^{(1)}_b\,\big],
  \label{eq:aero_completion}
\end{equation}
where $\phi_b$ collects three differences that are available before the third call: the change between the first two outputs, and the offsets of $z_b$ and $a^{(2)}_b$ from the second output. Here $z_b$ is the clean input of block $b$, i.e.\ the Stage-1 latent frames that the refiner is refining, and $a^{(2)}_b$ is the refiner's latent state immediately before the third prediction, i.e.\ after its first two updates. The coefficients $\theta$ are fitted online per channel by ridge regression (strength $10^{-3}$) on exact blocks only and clipped to $[-4, 4]$. If the implied correction exceeds 75\% of the block's own update, the block falls back to the exact step generation.

\textbf{\textit{When is the prediction trusted?}} A debt tracks how much unverified error has accumulated:
\begin{equation}
  D_b = \lambda_D\, D_{b-1} + \ell_b\, w_b, \qquad \lambda_D = 0.75,
  \label{eq:aero_debt}
\end{equation}
where $\ell_b$ is the completion error validated on exact blocks and $w_b$ weights it by the remaining horizon, since an early error is inherited by more chunks, and by camera motion. Older debt decays by a factor of 0.75 per block. Once the debt exceeds the budget of 0.45, the next block runs the exact refiner, and every exact block resets the debt to zero. The debt thus plays the role of DARC's exposure as it accumulates error between exact evaluations and forces a fresh one when the budget is spent.

\noindent\textbf{Safeguards.} Besides the debt trigger, the exact refiner is used for the first two (warm-up) blocks at scheduled calibration anchors under high camera motion, whenever eight blocks have passed since the last exact one, and whenever the completion stops paying off. The last condition is checked at every exact block, before the fit is updated, with the validation-error ratio:
\begin{equation}
  e_b = \frac{\lVert \widehat p^{(2)}_b - p^{(2)}_b \rVert_2}{\lVert p^{(2)}_b - p^{(1)}_b \rVert_2},
  \label{eq:aero_validation}
\end{equation}
which compares the completion's error with the error of simply reusing the second output. A value $e_b > 1.02$ means that the completion is no better than this reuse, so AERO-CB returns to the exact refiner. Finally, once the refiner has converged, its final prediction supplies the chunk's K/V history directly, saving the separate clean-history forward. Convergence is measured by:
\begin{equation}
  \rho_b = \frac{\operatorname{RMS}\big(p^{(1)}_b - p^{(0)}_b\big)}{\operatorname{RMS}\big(p^{(1)}_b - z_b\big) + \epsilon},
  \label{eq:aero_convergence}
\end{equation}
which is the change between the first two outputs relative to the second output's distance from the clean input $z_b$. The shortcut is taken when $\rho_b \le 0.42$, after the two warm-up blocks. AERO-CB uses no learned router, offline fitting, checkpoint change, or quantization.

\begingroup
\providecolor{FsMuted}{RGB}{105,105,105}
\newcommand{\FsCell}[2]{\makecell{#1\\[-2pt]{\tiny\color{FsMuted}#2}}}
\begin{table}[t]
  \centering
  \caption{\textbf{Few-step companion on the distilled four-step SANA-WM (NVIDIA AGX Thor).}
    \textit{Setup.} Ten fixed 60-second scenes (five simple, five hard; 961 frames at $1280{\times}704$) with fixed seeds. Every method is compared with a fresh \textsc{Exact} run of the same scene.
    \textit{Rows.} DARC is our multi-step controller applied unchanged. Phase~A adds ACE-2, which predicts two of the four Stage-1 evaluations per chunk. Phase~B, \fewstep{}, adds AERO-CB, which also predicts refiner calls.
    \textit{Columns.} Fresh NFE is the number of Stage-1 model evaluations per chunk (the clean-history forward is not counted). \textit{Full} time is the complete request, including model loading and final muxing. \textit{Stream} time excludes both. VBench is a nine-dimension score, Revisit is PSNR\,/\,SSIM\,/\,LPIPS over five same-pose pairs, and energy is module-input power integrated over the request. The grey line under each value gives the speedup (time columns) or the change from \textsc{Exact} (quality and energy columns). Speedups are geometric means of per-scene ratios, while all other values are arithmetic means.}
  \label{tab:fewstep_thor}
  \scriptsize\setlength{\tabcolsep}{4pt}\renewcommand{\arraystretch}{1.05}
  \resizebox{\textwidth}{!}{%
  \begin{tabular}{@{}lccccccc@{}}
    \toprule
    Method
      & \makecell{Fresh NFE\\/ chunk $\downarrow$}
      & \makecell{Full time $\downarrow$\\{\tiny speedup $\uparrow$}}
      & \makecell{Stream time $\downarrow$\\{\tiny speedup $\uparrow$}}
      & \makecell{Stage-1\\speedup $\uparrow$}
      & \makecell{VBench diag.\\quality / total $\uparrow$}
      & \makecell{Revisit\\P $\uparrow$ / S $\uparrow$ / L $\downarrow$}
      & \makecell{Energy\\Wh/video $\downarrow$} \\
    \midrule
    \textsc{Exact} four-step
      & 4.00
      & \FsCell{13m55s}{1.00$\times$}
      & \FsCell{10m45s}{1.00$\times$}
      & 1.00$\times$
      & \FsCell{78.90 / 0.679}{$+0.00$ / $+0.000$}
      & \FsCell{15.10 / 0.310 / 0.550}{$+0.00$ / $+0.000$ / $+0.000$}
      & \FsCell{16.80}{$+0.0\%$} \\
    DARC (multi-step controller)
      & 4.00
      & \FsCell{-}{1.00$\times$}
      & \FsCell{-}{1.00$\times$}
      & 1.00$\times$
      & \multicolumn{2}{c}{\makecell{no transport\\[-2pt]{\tiny\color{FsMuted}within exact run-to-run variation}}}
      & - \\
    \addlinespace[2pt]
    ACE-2 + exact refiner {\tiny[Phase A]}
      & 2.05
      & \FsCell{12m08s}{1.15$\times$}
      & \FsCell{8m56s}{1.20$\times$}
      & 1.51$\times$
      & \FsCell{78.76 / 0.678}{$-0.15$ / $-0.001$}
      & \FsCell{14.74 / 0.313 / 0.552}{$-0.36$ / $+0.003$ / $+0.003$}
      & \FsCell{14.80}{$-11.9\%$} \\
      \midrule
      \rowcolor{DarcTableOurs}
    \textbf{\fewstep{} (ACE-2 + AERO-CB)} {\tiny[Phase B]}
      & \textbf{2.05}
      & \FsCell{\textbf{9m35s}}{\textbf{1.45$\times$}}
      & \FsCell{\textbf{6m24s}}{\textbf{1.68$\times$}}
      & \textbf{1.52$\times$}
      & \FsCell{\textbf{79.62 / 0.686}}{$+0.72$ / $+0.007$}
      & \FsCell{14.48 / 0.299 / 0.584}{$-0.62$ / $-0.010$ / $+0.034$}
      & \FsCell{\textbf{10.77}}{$-35.9\%$} \\
    \bottomrule
  \end{tabular}}
\end{table}
\endgroup

\begin{figure}[hbtp]
    \centering
    \includegraphics[width=\linewidth]{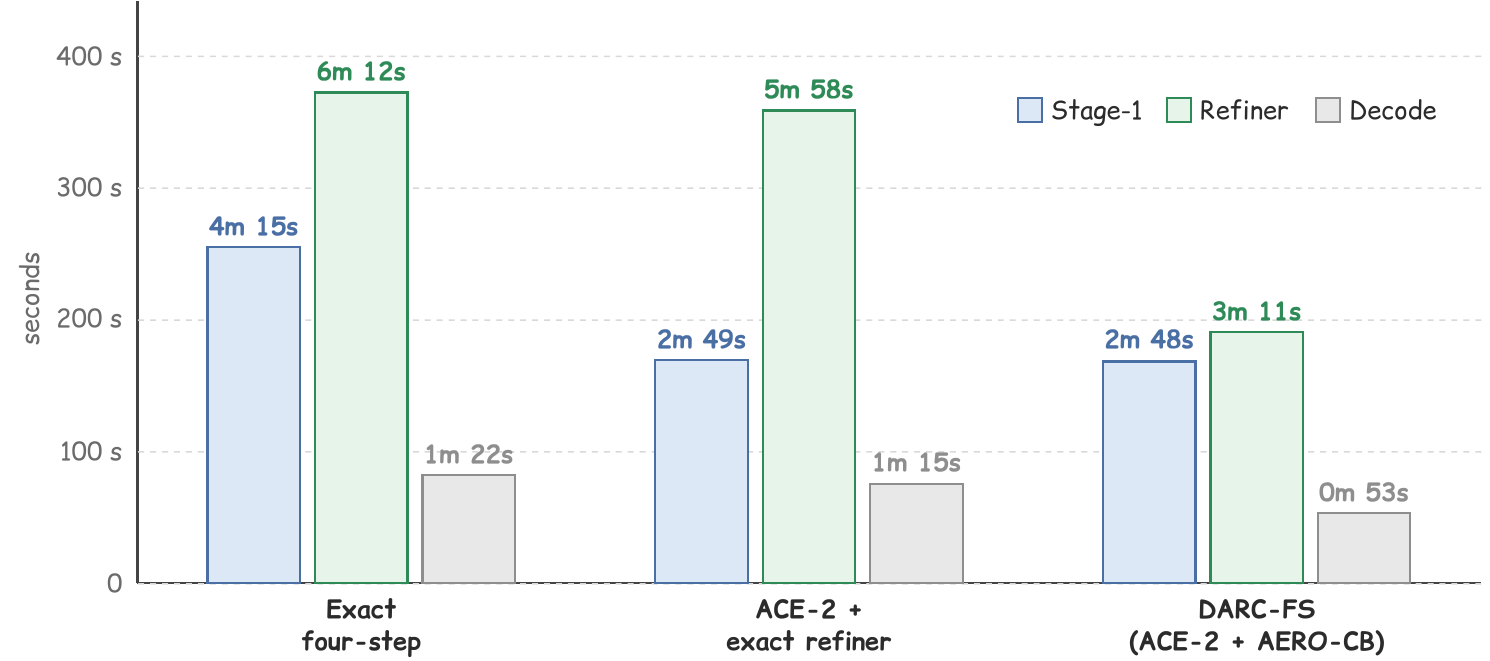}
     \caption{\textbf{Where the time goes in four-step SANA-WM on Jetson AGX Thor.} Mean time per stage and video. ACE-2 cuts Stage-1 from 4m15s to 2m49s, but the exact refiner stays the largest cost (5m58s). \fewstep{} adds AERO-CB, which predicts refiner calls and nearly halves refiner time to 3m11s ($1.95\times$), leaving Stage-1 unchanged.}

    \label{fig:bottleneck}
\end{figure}

\noindent\textbf{Results: the refiner, not Stage-1, is the bottleneck.} Table~\ref{tab:fewstep_thor} adds the two parts one at a time. ACE-2 alone (Phase~A) halves the fresh Stage-1 evaluations (from 4.00 to 2.05 per chunk) and makes Stage-1 $1.51\times$ faster, but the full pipeline gains only $1.15\times$, because the refiner and the history forward still run exactly. Figure~\ref{fig:bottleneck} illustrates that the refiner takes more time than Stage-1. Adding AERO-CB (Phase~B, \fewstep{}) leaves Stage-1 unchanged yet runs the exact refiner on only 17.5\% of refiner blocks on average. This halves refiner time relative to \textsc{Exact} (6m12s $\to$ 3m11s, $1.95\times$) and raises the end-to-end speedup to $1.45\times$ ($1.68\times$ in stream time), while cutting module energy by 35.9\%. Relative to ACE-2 alone, it adds a further $1.27\times$ speedup and a 27.3\% energy saving. As the Amdahl analysis predicts, once the sampler has only four steps, efficiency is recovered by predicting across refiner calls rather than by removing more denoising evaluations.

\noindent\textbf{Quality and validation.} ACE-2 leaves quality nearly unchanged. The full \fewstep{} slightly raises the VBench scores ($+0.72$ quality, $+0.007$ total) but lowers revisit consistency. The loss enters with the refiner completion and is concentrated in two scenes with close or repeated geometry, \texttt{indoor\_009} (LPIPS $+0.151$) and \texttt{outdoor\_city\_020} ($+0.108$). On the hard split the largest change is $+0.037$, and two scenes improve. All constants of ACE-2 and AERO-CB were fixed on two calibration scenes before the remaining eight scenes were generated and were not changed afterwards. \fewstep{} is therefore a quality-efficiency operating point for the four-step regime, not lossless acceleration.

\noindent\textbf{Caching and distillation.} Where a distilled checkpoint of adequate quality exists, distillation is the larger lever at the edge. On Thor, the four-step \textsc{Exact} pipeline uses 16.8\,Wh per video, several times less than 60-step DARC on SANA-WM in Table~\ref{tab:cross-hardware-efficiency}. The two answer different situations. Distillation trains a separate checkpoint for each model, whereas DARC applies to any released multi-step checkpoint without training, and \fewstep{} carries the same principle into the distilled regime.

\noindent\textbf{Scope.} The few-step results complement DARC's main claims rather than change them. On multi-step samplers, DARC's measured-defect control applies unchanged. On four-step distilled samplers, its contract leaves nothing to transport, so it returns the exact output by design, and \fewstep{} instead recovers efficiency across chunks and refiner blocks. \fewstep{} has so far been validated on one model family (SANA-WM), one device (AGX Thor) and ten scenes. Extending it to the other world models of Table~\ref{tab:h200-main-results}, and merging its refiner completion into DARC's exposure accounting so that a single budget governs both are open to future work.

\section{Discussion and Limitations}
\label{app:limitations}

DARC is based on a simple objective: to predict model outputs between fresh evaluations and to let each fresh evaluation measure how good the last prediction was. This section discusses what DARC does and does not promise, where it applies, and two practical clarifications about its use.

\subsection{Scope and limitations}

\noindent\textbf{Empirical control.} DARC's exposure score is calibrated online from measured forecast defects, which makes it adaptive to each trajectory without offline fitting. It is an empirical criterion rather than a formal bound on the final video's error, and deriving such a guarantee is a natural extension.

\noindent\textbf{Fidelity to the reference rollout.} Like any cache, DARC trades a small amount of per-frame agreement with the \textsc{Exact} rollout for speed. Over long horizons, this agreement naturally decreases as rollouts diverge (Table~\ref{tab:abl-regimes}), while benchmark-level quality stays close to \textsc{Exact} (Table~\ref{tab:h200-main-results}). The budget $\varepsilon$ gives a direct option towards higher fidelity when an application requires it (Sec.~\ref{app:pareto}).

\noindent\textbf{Regime of applicability.} DARC acts where a trajectory has enough native steps to amortize its protected calls, and its benefit grows with the number of steps, from $1.05\times$ at 12 steps to $2.77\times$ at 60 (Table~\ref{tab:abl-regimes}). On very short samplers, it returns the exact output by design, and for distilled few-step models, the same \textit{predict}\,$\rightarrow$\,\textit{bound}\,$\rightarrow$\,\textit{fall back} principle carries over to the chunk and refiner axes (Sec.~\ref{app:fewstep}).

\noindent\textbf{Failure modes.} Two situations could in principle break a predictive cache: a predictor that diverges and an abrupt change of the scene. DARC handles both through measurement. When the predictor is wrong, the next fresh call measures a large error, which immediately shortens the following span, so DARC falls back to near-full evaluation (Sec.~\ref{app:abl-forecast}). Rapid transitions are caught even earlier: the exposure score contains two geometry terms that are computed from the current state before each call (Eq.~(\ref{eq:projected_risk})). When the scene changes abruptly, the state leaves the path assumed by the secant, both terms rise, and DARC requests a fresh evaluation before the outdated forecast is used. In autoregressive models, every new chunk also starts from fresh evaluations. In our experiments, the remaining failure mode is therefore gradual drift from the unaccelerated rollout rather than collapse (Sec.~\ref{app:long-rollouts}), and the budget $\varepsilon$ controls how much drift is accepted.

\noindent\textbf{Rapid transitions, measured.} The benchmarks contain no hard scene cuts, so we tested the closest case: the frames on which the unaccelerated video itself changes fastest (Table~\ref{tab:rapid}). On these frames, DARC has the highest PSNR on all three autoregressive benchmarks, with a clear margin on Sekai and RealEstate10K and a smaller, non-significant lead on DROID, and its lead is no smaller than over the whole video of the same clips.

\begin{table}[t]
\centering
\caption{\textbf{Rapid transitions.} Ablation runs on subsets of each benchmark, separate from the evaluation runs of Table~\ref{tab:matched-full}, with every method at its matched-speed setting. PSNR (dB) to the unaccelerated model on the frames where the unaccelerated video changes fastest (top 10\% of frame-to-frame change: 87 frames in 13 Sekai clips, 252 in 25 DROID clips, 202 in 18 RealEstate10K clips). Lead: DARC minus the closest baseline, paired over clips, with 95\% bootstrap interval. Whole video: the same difference over all frames of the same clips.}
\label{tab:rapid}
\footnotesize
\setlength{\tabcolsep}{8pt}
\begin{tabular}{@{}lccc@{}}
\toprule
Method & Sekai $\uparrow$ & DROID $\uparrow$ & RealEstate10K $\uparrow$ \\
\midrule
EasyCache & 23.08 & 32.30 & 25.08 \\
WorldCache & 21.74 & 37.52 & 30.57 \\
FlowCache & 17.43 & 28.40 & 23.41 \\
NaviCache & 23.07 & 32.23 & 25.94 \\
RACER & 23.90 & 36.88 & 30.32 \\
\midrule
DARC & \textbf{25.33} & \textbf{38.05} & \textbf{32.48} \\
\midrule
Lead, rapid frames & $+$1.43 [$+$0.45, $+$2.47] & $+$0.54 [$-$0.16, $+$1.27] & $+$1.91 [$+$0.89, $+$3.02] \\
Lead, whole video & $+$1.32 & $+$0.30 & $+$1.42 \\
\bottomrule
\end{tabular}
\end{table}

\subsection{Practical considerations}

\noindent\textbf{Autoregressive chunks.} Many world models generate long videos chunk by chunk, which raises the question of whether DARC's anchors and calibration can safely span several chunks. DARC follows one rule: its state never outlives the trajectory on which it was measured, because a defect measured on one trajectory says nothing about another. Astra denoises each window as a separate 50-step trajectory, so DARC resets its state at the start of every window. MiniWorld instead uses streaming diffusion forcing, in which one denoising window slides over the chunks. DARC then attaches its two anchors to the window, re-indexing them by global frame index as the window moves. Every chunk that enters the window is evaluated fresh at its first and final step, so new frames start from measured rather than predicted outputs, and all state belonging to a chunk is discarded once the chunk leaves the window. In both cases, DARC keeps the native timestep grid, the solver update and the conditioning of every chunk unchanged, and changes only which steps receive a fresh model output.

\noindent\textbf{Memory.} Long videos already strain device memory, so a cache must keep its state small. DARC stores the two most recent complete model outputs, which serve as its anchors, two state signatures of $p{=}8192$ values each, and one blend coefficient per solver-view sample. With $M$ the size of one model output, this is about $2M$ scalars, the size of two model outputs. WorldCache instead stores block-level hidden-state residuals and probes for both guidance branches over the full token sequence. We did not profile peak memory separately. Since the offloading configuration is fixed per device and identical for all methods, an OOM entry within a device reflects the method's own memory demand.

\noindent\textbf{Out-of-memory entries.} Each OOM entry of Table~\ref{tab:cross-hardware-efficiency} is a run that stopped with a CUDA out-of-memory error and produced no output, so no speed or energy can be reported for it. On each device, every method runs with the same pipeline and offloading configuration as \textsc{Exact} and DARC, and the offloading configuration differs only between devices, not between methods. An OOM entry therefore reflects the memory demand of the method itself under identical conditions. The pattern follows the memory available on each device: on the Jetson AGX Thor (128\,GB of unified memory) all methods run, on the RTX A6000 (48\,GB) EasyCache fits and WorldCache does not, and on the A100 (40\,GB) and the RTX 3090 Ti (24\,GB per GPU) both run out of memory.

\section{DARC: Complete Definitions and Per-Model Implementation}
\label{app:darc_additional}

This section gives the complete definitions behind Sec.~3, including clipping rules, numerical floors and the adapter condition, followed by the per-model interface used in our experiments. Notation follows Sec.~3.

\subsection{Model-solver interface}
\label{sec:problem_setup}
Consider one descending pass with $N$ native solver nodes and a non-increasing sequence of scalar timesteps $t_0,\ldots,t_{N-1}$. We express one native step at an adapter-defined model-solver boundary as
\begin{equation}
    \mathbf{Y}_k=F_\theta(\mathbf{x}_k,t_k;\boldsymbol{\xi}),
    \qquad
    \mathbf{V}_k=G(\mathbf{Y}_k),
    \qquad
    \mathbf{s}_{k+1}=\Psi_k(\mathbf{s}_k,\mathbf{V}_k).
    \label{eq:native_interface}
\end{equation}
Here $\mathbf{s}_k$ is the complete numerical state at node $k$, including the current latent and any history the solver needs, and $\mathbf{x}_k=\pi_x(\mathbf{s}_k)$ is the model input. The timestep $t_k$ identifies the noise or flow level, and $\boldsymbol{\xi}$ collects the external conditioning. The model $F_\theta$ produces the complete boundary output $\mathbf{Y}_k$, not an intermediate feature or a prediction of the next state. The deterministic adapter $G$ converts it into the solver-facing quantity $\mathbf{V}_k$, including any guidance or parameterization conversion, and $\Psi_k$ is the native numerical update. DARC changes only the source of $\mathbf{Y}_k$ and preserves $G$, $\Psi_k$ and the node sequence.

At node $k$, DARC selects a fresh evaluation ($a_k=1$) or a predicted complete output ($a_k=0$). With superscript $d$ denoting the DARC trajectory,
\begin{equation}
    \widetilde{\mathbf{Y}}_k
      =\begin{cases} F_\theta(\mathbf{x}^{d}_k,t_k;\boldsymbol{\xi}),&a_k=1,\\
        \widehat{\mathbf{Y}}_k,&a_k=0,
      \end{cases}
    \qquad
    \mathbf{s}^{d}_{k+1}
      =\Psi_k\!\left(\mathbf{s}^{d}_k,
        G(\widetilde{\mathbf{Y}}_k)\right),
    \qquad
    \mathbf{x}^{d}_k=\pi_x(\mathbf{s}^{d}_k),
    \label{eq:darc_update}
\end{equation}
where $\widehat{\mathbf{Y}}_k$ is built from stored fresh anchors and the current state. Both choices execute the same solver update. The decision $a_k$ uses only information available before the current model call, so the fresh-evaluation count $N_{\mathrm{fresh}}=\sum_{k}a_k$ depends on the input and the trajectory. The ideal routing signal would be the same-state field defect
\begin{equation}
    \delta_k=
    \left\|
      G\!\left(F_\theta(\mathbf{x}^{d}_k,t_k;\boldsymbol{\xi})\right)
      -G(\widehat{\mathbf{Y}}_k)
    \right\|_2,
    \label{eq:unobserved_defect}
\end{equation}
which is unavailable at decision time because evaluating it requires the very call being decided. DARC instead acts on a causal history of fresh anchors, lagged forecast defects and inexpensive geometry of the reached state. It performs no auxiliary neural probe at a transported node.

\noindent\textbf{Locality assumptions.} DARC assumes only short-range regularity: within an anchor segment, complete outputs vary regularly enough for a damped first-order model to be useful, the state signature retains informative local geometry, and the preferred damping and forecast difficulty persist long enough for one anchor measurement to inform the next segment. These assumptions are empirical, and the budget $\varepsilon$ is specific to the adapter and sampling schedule.

\subsection{State-conditioned complete-output transport}
\label{sec:anchor_memory}
DARC keeps the two most recent fresh anchors $j_0<j_1$. Each anchor stores
\begin{equation}
    \mathcal{A}_j=
    \bigl(j,t_j,\mathbf{z}_j,\mathbf{Y}_j\bigr),
    \qquad
    \mathbf{z}_j=P_x(\mathbf{x}^{d}_j),
    \label{eq:anchor_record}
\end{equation}
where the fixed signature map $P_x$ flattens each batch element, selects entries at a deterministic integer stride and truncates to at most $p$ values.

\noindent\textbf{State-time geometry.} For a candidate $k>j_1$, let $\mathbf{z}_k=P_x(\mathbf{x}^{d}_k)$, $\Delta\mathbf{z}_{01}=\mathbf{z}_{j_1}-\mathbf{z}_{j_0}$ and $\Delta\mathbf{z}_k=\mathbf{z}_k-\mathbf{z}_{j_1}$. For state-batch element $i\in\{1,\ldots,B_x\}$, let $D_{01}^{(i)}=\max(\|\Delta\mathbf{z}_{01}^{(i)}\|_2^2,\eta_x)$ and $D_k^{(i)}=\max(\|\Delta\mathbf{z}_k^{(i)}\|_2^2,\eta_x)$. Schedule progress and state progress beyond the latest anchor are
\begin{equation}
    \alpha_{t,k}
      =\operatorname{clip}_{[\alpha_{\min},\alpha_{\max}]}
        \frac{t_k-t_{j_1}}{t_{j_1}-t_{j_0}},
    \qquad
    \alpha_{x,k}^{(i)}
      =\operatorname{clip}_{[\alpha_{\min},\alpha_{\max}]}
        \frac{\langle\Delta\mathbf{z}_k^{(i)},
        \Delta\mathbf{z}_{01}^{(i)}\rangle}{D_{01}^{(i)}}.
    \label{eq:state_time_coordinates}
\end{equation}
If $|t_{j_1}-t_{j_0}|<\eta_t$, the unclipped time coordinate is set to zero. The two coordinates are combined with a regularized squared alignment score,
\begin{equation}
    \rho_k^{(i)}
      =\left[\operatorname{clip}_{[0,1]}
        \frac{|\langle\Delta\mathbf{z}_k^{(i)},
        \Delta\mathbf{z}_{01}^{(i)}\rangle|}
        {\sqrt{D_k^{(i)}D_{01}^{(i)}}}\right]^2,
    \qquad
    \alpha_k^{(i)}
      =\rho_k^{(i)}\alpha_{x,k}^{(i)}
        +(1-\rho_k^{(i)})\alpha_{t,k},
    \label{eq:transport_coordinate}
\end{equation}
so strong alignment favors state progress and weak alignment shifts weight towards schedule progress. The same geometry gives the chord residual used by the exposure score,
\begin{equation}
    r_{\mathrm{ch},k}^{(i)}=
    \frac{\|\Delta\mathbf{z}_k^{(i)}-
      \alpha_{x,k}^{(i)}\Delta\mathbf{z}_{01}^{(i)}\|_2}
    {\sqrt{D_k^{(i)}}}.
    \label{eq:chord_residual}
\end{equation}
When clipping and the floor are inactive, its numerator is the component of the displacement orthogonal to the anchor chord; otherwise it may also contain an along-chord component. We therefore treat it as a normalized trajectory-mismatch signal, not a curvature estimate.

\noindent\textbf{Complete-output prediction.} DARC forms a zero-order hold and a secant candidate,
\begin{equation}
    \mathbf{H}_{k\mid j_1}=\mathbf{Y}_{j_1},
    \qquad
    \mathbf{S}_{k\mid j_0,j_1}^{(i)}
      =\mathbf{Y}_{j_1}^{(i)}+
        \alpha_k^{(i)}
        \bigl(\mathbf{Y}_{j_1}^{(i)}-\mathbf{Y}_{j_0}^{(i)}\bigr),
    \label{eq:hold_secant}
\end{equation}
and predicts with the calibrated blend
\begin{equation}
    \widehat{\mathbf{Y}}_k
      =\mathbf{H}_{k\mid j_1}
       +\mathcal{E}_G(\boldsymbol{\beta}_{j_1})\odot
        \bigl(\mathbf{S}_{k\mid j_0,j_1}
        -\mathbf{H}_{k\mid j_1}\bigr),
    \qquad
    \boldsymbol{\beta}_{j_1}\in[0,1]^{B_G},
    \label{eq:transport_blend}
\end{equation}
where $B_G$ is the solver-view batch size, $\odot$ denotes elementwise multiplication, and $\mathcal{E}_G$ expands the solver-view coefficients to the corresponding adapter-output elements. The endpoints $\beta=0$ and $\beta=1$ recover the hold and the secant. For calibration in the solver view and transport before the adapter to agree, $\mathcal{E}_G$ must satisfy
\begin{equation}
    G\!\left(\mathbf{H}+\mathcal{E}_G(\boldsymbol{\beta})\odot
      (\mathbf{S}-\mathbf{H})\right)
      =G(\mathbf{H})+\boldsymbol{\beta}\odot
      \bigl(G(\mathbf{S})-G(\mathbf{H})\bigr).
    \label{eq:adapter_compatibility}
\end{equation}
This holds whenever $G$ is affine in $\mathbf{Y}$ within each solver-view sample and $\mathcal{E}_G$ copies $\beta^{(r)}$ to every element of $\mathbf{Y}$ that maps to sample $r$; Sec.~\ref{app:per-model} shows that all four of our adapters have this form.

\subsection{Fresh-anchor calibration and defect feedback}
\label{sec:anchor_feedback}
Before a fresh call at node $k$, the current anchors define $\mathbf{H}_{k\mid j_1}$, $\mathbf{S}_{k\mid j_0,j_1}$ and the pre-call forecast $\widehat{\mathbf{Y}}_{k,\mathrm{pre}}$. The fresh output $\mathbf{Y}_k=F_\theta(\mathbf{x}^{d}_k,t_k;\boldsymbol{\xi})$ then supports two measurements before the anchors are updated. At the first calibration node, the pre-call forecast is the hold ($\beta=0$), since no coefficient has been fitted yet.

\noindent\textbf{Solver-view calibration.} Let $\boldsymbol{\varphi}(\mathbf{Y})=P_y(G(\mathbf{Y}))$, where $P_y$ builds a compact output signature by deterministic flattening, strided sampling and truncation. For solver-view sample $r\in\{1,\ldots,B_G\}$, let $\mathbf{y}_k^{(r)}=\boldsymbol{\varphi}(\mathbf{Y}_k)^{(r)}$, $\mathbf{h}_k^{(r)}=\boldsymbol{\varphi}(\mathbf{H}_{k\mid j_1})^{(r)}$ and $\mathbf{g}_k^{(r)}=\boldsymbol{\varphi}(\mathbf{S}_{k\mid j_0,j_1})^{(r)}-\mathbf{h}_k^{(r)}$, the secant correction relative to the hold. DARC fits
\begin{equation}
    \beta_k^{(r)}=
    \operatorname{clip}_{[0,1]}
    \frac{\langle\mathbf{y}_k^{(r)}-\mathbf{h}_k^{(r)},
      \mathbf{g}_k^{(r)}\rangle}
    {\max(\|\mathbf{g}_k^{(r)}\|_2^2,\eta_y)},
    \label{eq:beta_calibration}
\end{equation}
the least-squares damping that best explains the fresh output in the sampled solver view.

\noindent\textbf{Forecast-defect feedback.} DARC also compares the saved pre-call forecast with the fresh output on the full solver-facing tensors. With $\operatorname{RelRMS}(\mathbf{u},\widehat{\mathbf{u}})=\operatorname{RMS}(\mathbf{u}-\widehat{\mathbf{u}})/\max(\operatorname{RMS}(\mathbf{u}),\eta_r)$ computed over the dimensions of each solver-view sample, the recorded forecast defect is
\begin{equation}
    d_k=\max_r
    \operatorname{RelRMS}\!\left(
      G(\mathbf{Y}_k)^{(r)},
      G(\widehat{\mathbf{Y}}_{k,\mathrm{pre}})^{(r)}
    \right).
    \label{eq:anchor_defect}
\end{equation}
Because the forecast was saved before the call, $d_k$ measures the predictor that was available when the routing decision was made, at the state DARC actually reached. DARC then advances the anchors, $(j_0,j_1)\leftarrow(j_1,k)$, and carries $\beta_k$ and $d_k$ into the new segment. The fresh output $\mathbf{Y}_k$ is the output supplied at node $k$.

\subsection{Defect-exposure control and adaptive reanchoring}
\label{sec:risk_rule}
Accumulation is motivated by error propagation. For a transported explicit-Euler step with coefficient $h_k$ and an $L$-Lipschitz solver-facing field, the difference $\mathbf{e}_k=\mathbf{x}^{d}_k-\mathbf{x}^{e}_k$ between the DARC and the fully evaluated discrete trajectories satisfies
\begin{equation}
    \|\mathbf{e}_{k+1}\|_2
      \leq(1+|h_k|L)\|\mathbf{e}_k\|_2+|h_k|\delta_k.
    \label{eq:euler_perturbation}
\end{equation}
Each update propagates existing error and adds a step-weighted local defect. Since $\delta_k$ is unobservable, DARC regulates transport with a causal surrogate.

\noindent\textbf{Exposure score.} For candidate $k>j_1$, let
\begin{equation}
    q_k=\max_i|\alpha_{x,k}^{(i)}-\alpha_{t,k}|,
    \qquad
    \bar q_k=\min(q_k,q_{\max}),
    \qquad
    r_{\mathrm{ch},k}=\max_i r_{\mathrm{ch},k}^{(i)},
    \label{eq:risk_geometry}
\end{equation}
let $\beta_{j_1}^{\max}=\max_r|\beta_{j_1}^{(r)}|$, and let $R_{\mathrm{seg}}$ be the exposure accumulated on transported nodes since the latest fresh evaluation. Before routing node $k$, DARC computes
\begin{equation}
\begin{aligned}
    \widetilde d_k&=\max\!\left(d_{j_1},\,w_{\beta q}\,\beta_{j_1}^{\max}q_k\right),
    \qquad
    I_k=1+w_{\mathrm{ch}}r_{\mathrm{ch},k}+w_q\bar q_k,
    \qquad
    \gamma_k=\frac{|t_k-t_{k-1}|}{T_{\mathrm{norm}}},\\
    \camready{\omega_k}&\camready{{}=\frac{1}{\max(1-\sigma_k,\,\eta_\sigma)},}\\
    R_k^{\mathrm{proj}}&=R_{\mathrm{seg}}+\widetilde d_k\,\gamma_k\,I_k\camready{\,\omega_k}.
\end{aligned}
\label{eq:projected_risk}
\end{equation}
The proxy $\widetilde d_k$ starts from the measured defect $d_{j_1}$ and is raised when state and schedule progress disagree while the secant component is active. The factor $I_k$ inflates exposure with the chord residual and the capped coordinate gap, and $\gamma_k$ weights it by the native timestep gap. \camready{The signal weight $\omega_k$ expresses the charge relative to the signal left in the state at the noise level $\sigma_k$ of node $k$: a flow-matching state carries the clean signal with weight $1-\sigma_k$, so a state error of size $\delta$ is an error of size $\delta/(1-\sigma_k)$ in the signal. SANA-WM, Cosmos-Predict2.5 and Astra use $\sigma_k=t_k/1000$; MiniWorld is described in Sec.~\ref{app:per-model}. The floor $\eta_\sigma$ keeps $\omega_k$ finite at $\sigma_k=1$.} Since all weights are non-negative, the geometry terms can only add fresh evaluations.

\noindent\textbf{Reanchoring rule.} DARC transports if and only if
\begin{equation}
    R_k^{\mathrm{proj}}<\varepsilon
    \qquad\text{and}\qquad
    k-j_1<m,
    \label{eq:event_rule}
\end{equation}
where $\varepsilon$ is the segment budget and $m$ the span cap. An accepted transport commits $R_{\mathrm{seg}}\leftarrow R_k^{\mathrm{proj}}$. Otherwise DARC evaluates the model, measures the forecast defect (Eq.~(\ref{eq:anchor_defect})), fits $\beta$ (Eq.~(\ref{eq:beta_calibration})), advances the anchors and resets $R_{\mathrm{seg}}\leftarrow0$. The reset starts a new predictor segment; it does not remove existing trajectory error. Eq.~(\ref{eq:euler_perturbation}) motivates the score but does not certify it: the implemented defect is relative and lagged, and $\gamma_k$ is a normalized schedule gap rather than the solver's integration coefficient, so $R_{\mathrm{seg}}$ is an empirical routing statistic, not a probability or an error bound.

\noindent\textbf{Protected calls and resets.} Four nodes of every trajectory are always evaluated fresh: the first two, which form the initial anchor pair; node 2, which measures the first forecast defect and fits the first $\beta$ (its pre-call forecast is the hold); and the terminal node, so that the final update always uses a measured output. A fresh evaluation is also forced whenever no defect has been measured yet or the anchor span reaches $m$, so at most $m-1$ consecutive nodes are transported. Controller state lives within one descending trajectory: a timestep increase larger than the reset tolerance (Table~\ref{tab:darc-hparams}) marks a new trajectory and clears the anchors, the calibration state and the segment score, and the stored anchors are released after the terminal node.

\noindent\textbf{Multistep solvers.} Eq.~(\ref{eq:euler_perturbation}) covers a single explicit step. Cosmos samples with FlowUniPC, whose predictor and corrector reuse model outputs from earlier nodes, so a transported output also enters the solver's history and influences the next few updates. DARC does not model this propagation. Two properties limit it: the span cap allows at most $m-1$ consecutive transported outputs in the history, and every fresh evaluation inserts a measured output. We give no error bound for this case; the Cosmos results in Tables~\ref{tab:h200-main-results} and~\ref{tab:cross-hardware-efficiency} are its empirical test.

\subsection{Per-model interface}
\label{app:per-model}
\noindent\textbf{Transported tensor and adapter.} On SANA-WM, DARC transports the conditional and unconditional outputs of the Stage-1 DiT as one tensor $\mathbf{Y}=[\mathbf{Y}^{c},\mathbf{Y}^{u}]$, and $G$ is the guidance combination $G(\mathbf{Y})=\mathbf{Y}^{u}+w(\mathbf{Y}^{c}-\mathbf{Y}^{u})$ with $w{=}5$. $\mathcal{E}_G$ copies each sample's coefficient $\beta^{(r)}$ to both branches of that sample, so Eq.~(\ref{eq:adapter_compatibility}) holds exactly because $G$ is linear. On Cosmos-Predict2.5 and MiniWorld-1B, the boundary is placed after guidance: $\mathbf{Y}$ is the already guided output ($w{=}7$ and $w{=}2$), and $G$ is the identity or the sampler's fixed per-sample affine conversion to its parameterization, with $\mathcal{E}_G$ broadcasting $\beta^{(r)}$ over sample $r$. Astra uses no guidance, and the same identity adapter applies. In every case, one fresh evaluation is one complete model call at a node, including both guidance branches where present.

\noindent\textbf{Timestep scalarization in MiniWorld.} Streaming diffusion forcing assigns each in-flight chunk its own noise level, so the timestep at an outer step is a vector. DARC scalarizes it by its maximum, the level of the noisiest chunk in the window. This scalar enters only the time coordinate $\alpha_{t,k}$, the gap weight $\gamma_k$ and the reset test; all other quantities are computed from complete window outputs and reduced by their maximum over batch elements (Eqs.~(\ref{eq:anchor_defect}) and~(\ref{eq:risk_geometry})). Each outer step therefore receives one routing decision for the whole window, so the decision follows its worst-case element. \camready{The signal weight $\omega_k$ uses the per-frame noise levels instead: it is the mean of $1/\max(1-\sigma,\eta_\sigma)$ over the frames of the window that are still noisy ($\sigma>0$).}

\noindent\textbf{Resets and boundary.} Each Astra window is an independent trajectory and starts from an empty controller state; MiniWorld's sliding window is handled as described in Sec.~\ref{app:limitations}. Decoding and any downstream refiner remain outside the controlled boundary.

\noindent\textbf{Overhead.} With $M$ the number of scalars in the boundary output and $p_{\rm eff}\le p$ the realized signature length, a transported node costs $O(M + B_x p_{\rm eff})$ elementwise work and no model call, and calibration at a fresh node adds $O(M + B_G p_{\rm eff})$. Persistent state is about $2M + 2B_x p_{\rm eff} + B_G$ scalars: two output anchors, two state signatures and one blend coefficient per solver-view sample.

\section{Additional Qualitative Results}
\label{app:qualitative}

\begin{figure}[hbtp]
    \centering
    \includegraphics[width=\linewidth]{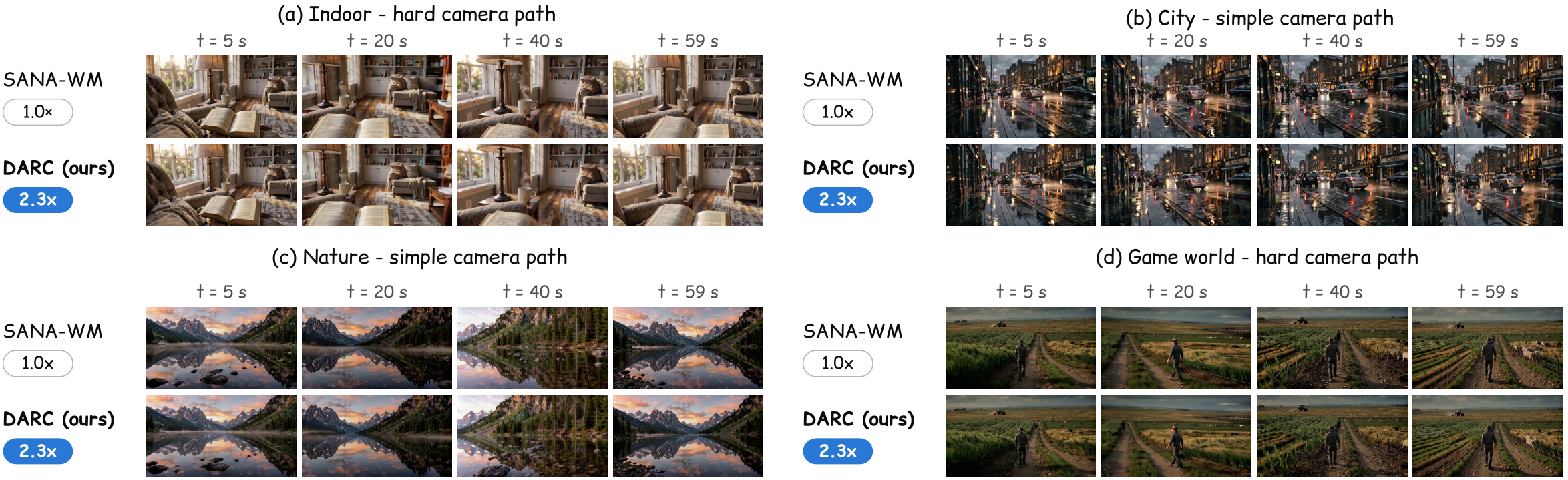}
    \caption{\textbf{Long-horizon rollouts on SANA-Bench.} Four 60-second scenes covering indoor, urban, natural and game-like environments under simple and hard camera paths, with frames at 5, 20, 40 and 59\,s. In each pair, the top row is the unaccelerated SANA-WM and the bottom row is DARC at the Table-1 operating point ($2.3\times$ end-to-end). DARC preserves scene content, layout and camera motion over the full minute, including on the hard camera paths in (a) and (d).}
    \label{fig:app-qual-sana}
\end{figure}

\begin{figure}[hbtp]
    \centering
    \includegraphics[width=\linewidth]{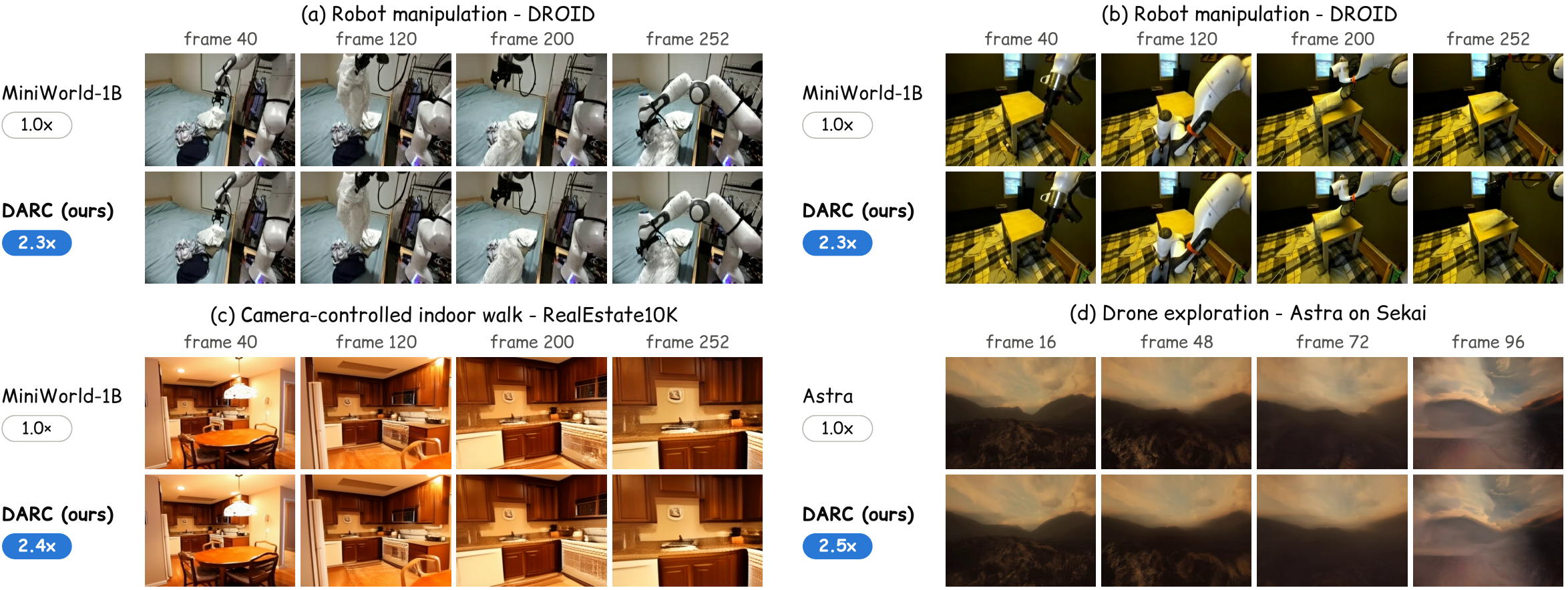}
    \caption{\textbf{Qualitative results on other world models.} MiniWorld-1B on robot manipulation from DROID-100 (a, b) and on camera-controlled indoor walkthroughs from RealEstate10K (c), and Astra on drone exploration from Sekai (d). Frames are sampled over the generated horizon (253 frames for MiniWorld-1B, 96 for Astra). In each pair, the top row is the unaccelerated model and the bottom row is DARC at its Table-1 operating point ($2.3$-$2.5\times$ end-to-end). DARC keeps the robot arm's motion and object interactions (a, b), the room layout under camera motion (c), and the terrain and sky structure (d) consistent with the reference.}
    \label{fig:app-qual-wm}
\end{figure}

\begin{figure}[hbtp]
    \centering
    \includegraphics[width=\linewidth]{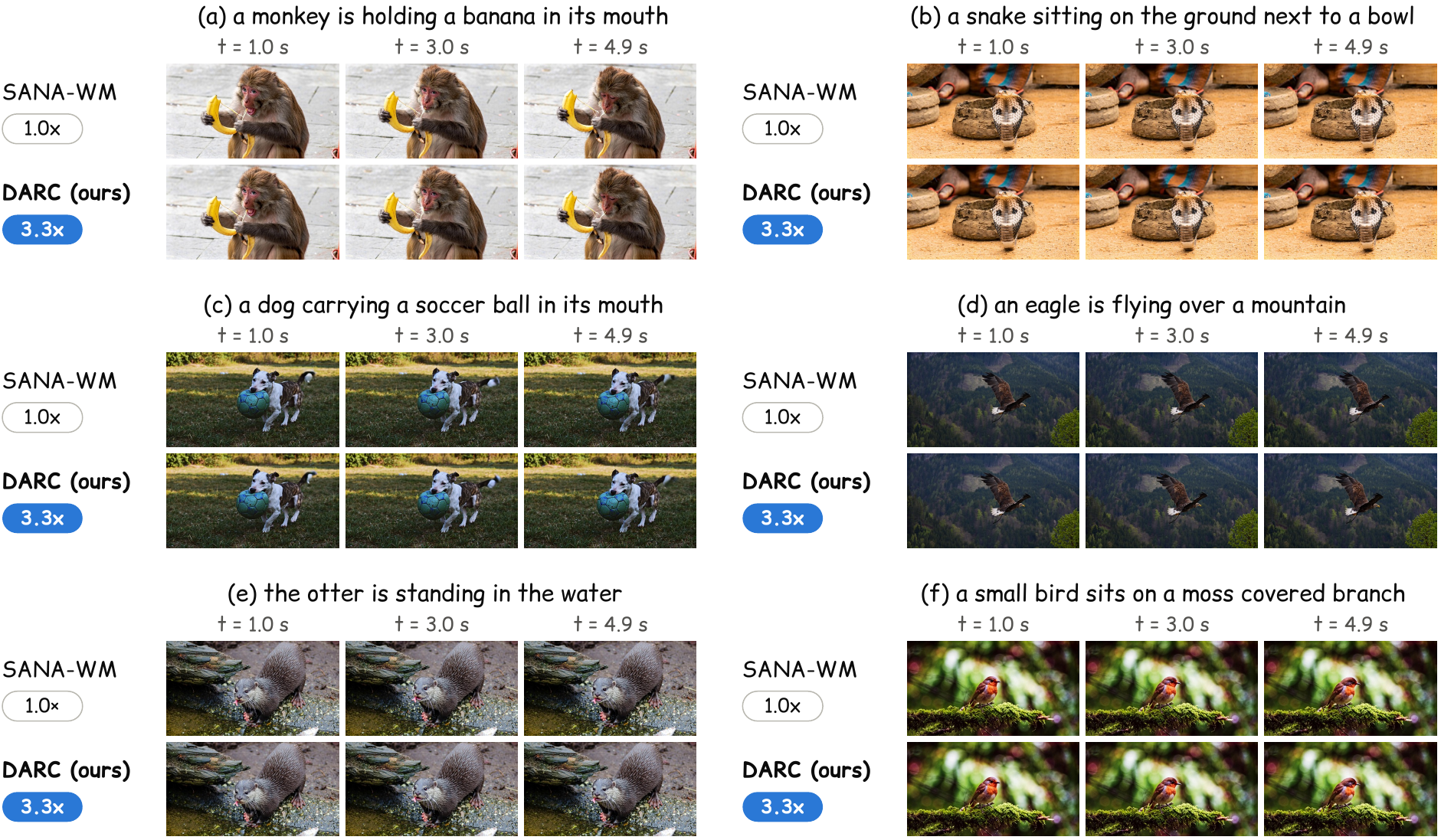}
    \caption{\textbf{Qualitative results on VBench-I2V.} Six image-to-video prompts, with frames at 1.0, 3.0 and 4.9\,s. In each pair, the top row is the unaccelerated SANA-WM and the bottom row is DARC. DARC preserves each subject, its appearance and its consistency with the conditioning image.}
    \label{fig:app-qual-i2v}
\end{figure}

\begin{figure}[hbtp]
    \centering
    \includegraphics[width=\linewidth]{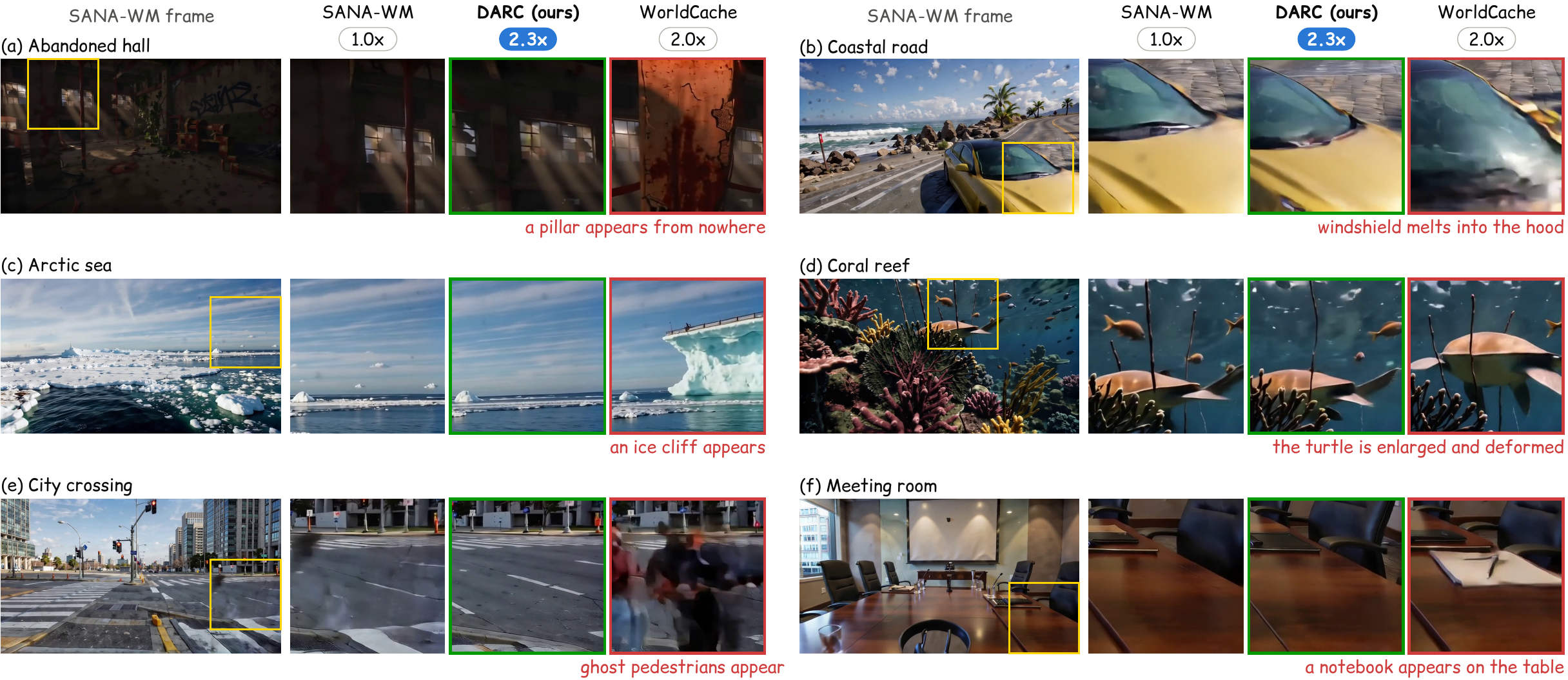}
    \caption{\textbf{A failure mode of the fastest prior cache on SANA-Bench.} Six SANA-WM scenes selected to illustrate this failure mode. For each scene, the left image is a full frame of the unaccelerated model with a region of interest (yellow box), and the three crops show this region for SANA-WM, DARC and WorldCache at the same time step. WorldCache (released threshold, $2.0\times$) inserts content that the reference never contains (a, c, e, f) or deforms existing objects (b, d), whereas DARC ($2.3\times$) introduces no such content in these scenes (green boxes). Best viewed zoomed in.}
    \label{fig:app-qual-cache}
\end{figure}

Figures~\ref{fig:app-qual-sana}, \ref{fig:app-qual-wm} and~\ref{fig:app-qual-i2v} compare each unaccelerated model with DARC at the operating point of Table~\ref{tab:h200-main-results}, and Fig.~\ref{fig:app-qual-cache} contrasts DARC with WorldCache. Frames are sampled across the full generated horizon, so drift that accumulates over a rollout would be visible in the later frames. These examples illustrate typical behavior and do not replace the averages of Tables~\ref{tab:h200-main-results} and~\ref{tab:pareto-sanabench}; per-scene paired fidelity varies widely.

\noindent\textbf{Long horizons on SANA-Bench.} Figure~\ref{fig:app-qual-sana} shows four 60-second SANA-WM rollouts that span indoor, urban, natural and game-like environments under simple and hard camera paths. Over the full minute, DARC preserves the scene content, layout and camera motion of the reference, including on hard camera paths where the camera changes direction and revisits parts of the scene.

\noindent\textbf{Other world models.} Figure~\ref{fig:app-qual-wm} shows MiniWorld-1B on robot manipulation (DROID-100) and on camera-controlled indoor walkthroughs (RealEstate10K), and Astra on drone exploration from Sekai. DARC keeps the robot arm's motion and its interaction with objects, the room layout under camera motion, and the terrain and sky structure consistent with the unaccelerated model, while running $2.3$-$2.5\times$ faster end-to-end.

\noindent\textbf{Image-to-video.} Figure~\ref{fig:app-qual-i2v} shows six VBench-I2V prompts. DARC preserves each subject, its appearance and its consistency with the conditioning image across the clip; visible differences from the reference are confined to fine texture and small details.

\noindent\textbf{A failure mode of WorldCache.} Figure~\ref{fig:app-qual-cache} contrasts DARC with WorldCache, the fastest prior cache on SANA-Bench, on six scenes selected to illustrate one characteristic failure. WorldCache inserts content that the unaccelerated model never generates, such as a pillar in an empty hall, an ice cliff on the open sea, ghost pedestrians on a crossing and a notebook on a meeting table, and it deforms existing objects, such as a car's windshield and a turtle. DARC, although faster ($2.3\times$ against $2.0\times$), introduces no such content in these scenes. These examples do not measure average fidelity, which Table~\ref{tab:matched-full} reports: at matched speed, DARC is closer to \textsc{Exact} than WorldCache on every benchmark. On the eight-scene subset of Table~\ref{tab:pareto-sanabench}, WorldCache at its slower released threshold was closer to \textsc{Exact} than DARC (paired LPIPS 0.193 against 0.242).
They matter because inserted objects are local changes of content, which frame-averaged metrics barely register, yet an object that appears from nowhere breaks the persistence that a user or agent relies on when returning to a place.

\begin{figure}[hbtp]
    \centering
    \includegraphics[width=\linewidth]{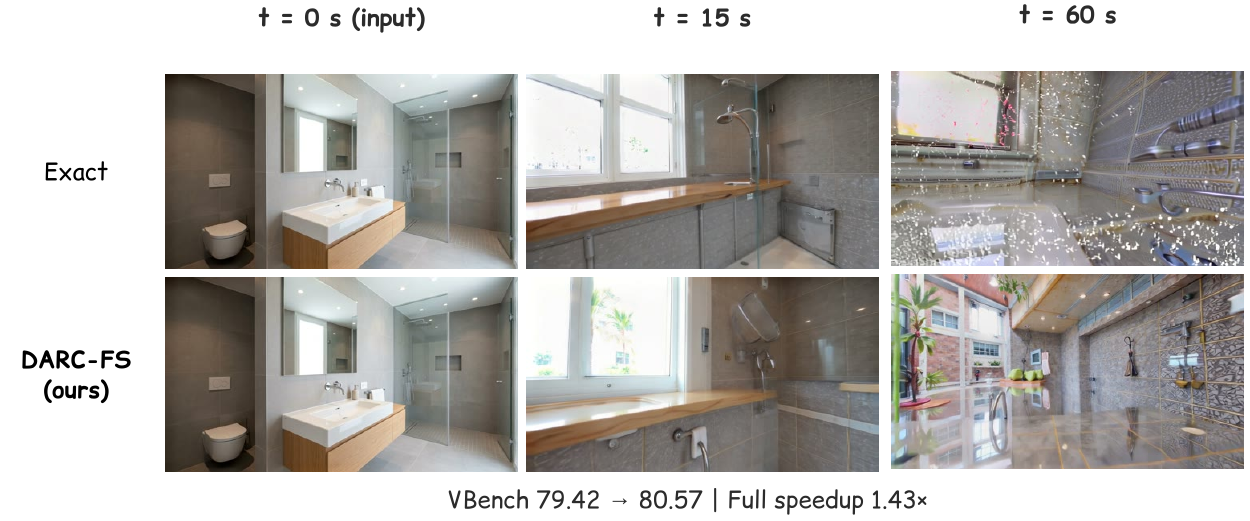}
    \caption{\textbf{\fewstep{} on distilled four-step SANA-WM (Jetson AGX Thor).} Frames at 0\,s (input), 15\,s and 60\,s for \textsc{Exact} (top) and \fewstep{} (bottom) on one bathroom scene. The two rollouts match closely at 15\,s. By 60\,s, the four-step \textsc{Exact} rollout has degraded into speckle artifacts, while \fewstep{} continues along a different but coherent trajectory. On this scene, \fewstep{} raises VBench from 79.42 to 80.57 at a $1.43\times$ end-to-end speedup.}
\label{fig:fewstep_qualitative}
\end{figure}

\noindent\textbf{Few-step generation.} Figure~\ref{fig:fewstep_qualitative} shows \fewstep{} on the distilled four-step SANA-WM. Over the first seconds, its rollout closely matches \textsc{Exact}, preserving the room's layout, materials, and lighting. Over the full minute, the two rollouts diverge, as expected for autoregressive generation: the four-step \textsc{Exact} rollout degrades into speckle artifacts, while \fewstep{} stays sharp and coherent, raising VBench from 79.42 to 80.57 at $1.43\times$ end-to-end.

\section{DARC Pseudo Algorithm}
\label{app:algorithm}

Algorithm~\ref{alg:darc} gives the complete execution order of DARC for one descending trajectory, combining the transport, calibration and exposure definitions above with the protected calls. Every routing decision uses only information available before the current model call, and both branches apply the same native update $\Psi_\ell$.

\begin{algorithm}[t]
\caption{DARC at the model-solver boundary}
\label{alg:darc}
\begin{algorithmic}[1]
\Require model $F_\theta$, native updates $\{\Psi_\ell\}_{\ell=0}^{N-1}$, adapter $G$, budget $\varepsilon$, maximum span $m$
\State initialize empty anchors, $\boldsymbol{\beta}\gets\mathbf{0}$ (hold forecast), no defect, $R_{\mathrm{seg}}\gets0$
\For{$\ell=0,\ldots,N-1$}
    \State obtain the current reached state $\mathbf{x}^{d}_\ell=\pi_x(\mathbf{s}^{d}_\ell)$
    \If{fewer than two anchors exist}
        \State $a_\ell\gets1$; no pre-call forecast is available
    \Else
        \State construct geometry and $\widehat{\mathbf{Y}}_{\ell,\mathrm{pre}}$ via Eqs.~(\ref{eq:transport_coordinate})-(\ref{eq:transport_blend})
        \If{$\ell=2$, $\ell=N-1$, or the previous defect is unavailable}
            \State $a_\ell\gets1$
        \Else
            \State compute $R_\ell^{\mathrm{proj}}$ using Eq.~(\ref{eq:projected_risk})
            \State $a_\ell\gets0$ iff Eq.~(\ref{eq:event_rule}) holds with $k=\ell$ and $j_1$ the latest anchor; otherwise $a_\ell\gets1$
        \EndIf
    \EndIf
    \If{$a_\ell=1$}
        \State $\widetilde{\mathbf{Y}}_\ell\gets F_\theta(\mathbf{x}^{d}_\ell,t_\ell;\boldsymbol{\xi})$
        \If{a pre-call forecast exists}
            \State measure $d_\ell$ (Eq.~(\ref{eq:anchor_defect})) and fit $\boldsymbol{\beta}_\ell$ (Eq.~(\ref{eq:beta_calibration}))
        \EndIf
        \State $(j_0,j_1)\gets(j_1,\ell)$ and $R_{\mathrm{seg}}\gets0$
    \Else
        \State $\widetilde{\mathbf{Y}}_\ell\gets\widehat{\mathbf{Y}}_{\ell,\mathrm{pre}}$ and $R_{\mathrm{seg}}\gets R_\ell^{\mathrm{proj}}$
    \EndIf
    \State $\mathbf{s}^{d}_{\ell+1}\gets\Psi_\ell(\mathbf{s}^{d}_\ell,G(\widetilde{\mathbf{Y}}_\ell))$
\EndFor
\end{algorithmic}
\end{algorithm}

\end{document}